\documentclass[journal]{IEEEtran}
\usepackage[T1]{fontenc}
\usepackage[utf8]{inputenc}

\usepackage{amsmath,amssymb,amsfonts}
\usepackage{bm}
\usepackage{booktabs}
\usepackage{graphicx}
\usepackage{xcolor}
\usepackage[numbers,sort&compress]{natbib}
\usepackage{url}
\usepackage{longtable}
\usepackage{array}
\usepackage[hidelinks]{hyperref}
\graphicspath{{figures/}}

\newif\ifdevmode
\devmodefalse \ifdevmode
  
\else
  
\fi

\providecommand{\BibLang}[2]{#1}
\newcommand{\codeurl}{\url{https://github.com/yangtaihong59/policykf}~\BibLang{（投稿后公开）}{(public after journal submission)}}

\newcommand{\T}{^{\top}}
\newcommand{\xh}{\hat{\bm x}}
\newcommand{\Pm}{\bm P}
\newcommand{\diag}{\operatorname{diag}}

\newsavebox{\tabnotebox}
\newlength{\tabnotewd}
\newenvironment{notetabular}{\begin{lrbox}{\tabnotebox}\begin{tabular}}{\end{tabular}\end{lrbox}\usebox{\tabnotebox}\global\tabnotewd=\wd\tabnotebox\relax}
\newenvironment{notetabular*}[1]{\begin{lrbox}{\tabnotebox}\begin{tabular*}{#1}}{\end{tabular*}\end{lrbox}\usebox{\tabnotebox}\global\tabnotewd=\wd\tabnotebox\relax}
\newcommand{\tabnote}[2][]{\par\vspace{2pt}\if\relax\detokenize{#1}\relax\else\global\tabnotewd=#1\relax\fi
  \ifdim\tabnotewd=0pt \global\tabnotewd=\linewidth\relax\fi
  \ifdim\tabnotewd>\linewidth \global\tabnotewd=\linewidth\relax\fi
  {\centering\parbox{\tabnotewd}{\footnotesize\raggedright #2\par}\par}\global\tabnotewd=0pt\relax}

\makeatletter
\newcommand{\TDdef}[3]{\expandafter\def\csname TD@#1@#2\endcsname{#3}}
\newcommand{\TD}[2]{\ifcsname TD@#1@#2\endcsname\expandafter\@firstoftwo\else\expandafter\@secondoftwo\fi
  {\csname TD@#1@#2\endcsname}{\PackageError{shared}{Undefined table data #1/#2}{}}}
\makeatother

\graphicspath{{figures/}}

\newcommand{\Lmm}{$^{\ast}$}
\newcommand{\LnominalKF}{Nominal KF}
\renewcommand{\BibLang}[2]{#2}

\TDdef{tab-main}{r01}{60.78 & 20.18 & \textbf{13.83} & 16.48 & 15.48 & 14.66 & 12.60 & 12.05 & 11.63}
\TDdef{tab-main}{r02}{40.29 & 15.00 & 13.20 & 11.21 & 10.97 & \textbf{10.80} & 10.67 & 10.52 & 10.41}
\TDdef{tab-main}{r03}{75.99 & 44.34 & 28.94 & 15.21 & 14.34 & \textbf{13.70} & 12.99 & 12.32 & 12.10}
\TDdef{tab-main}{r04}{27.19 & 13.95 & 12.70 & 13.08 & 12.79$^{\dagger}$ & \textbf{12.49} & 12.23 & 12.10 & 11.64}
\TDdef{tab-main}{r05}{26.14 & 14.09 & 11.95 & 12.26 & 11.66 & \textbf{11.40} & 11.17 & 11.05 & 11.01}
\TDdef{tab-main}{r06}{37.01 & 19.20 & 19.12 & 13.72 & 13.18 & \textbf{12.85} & 12.87\Lmm{} & -- & 11.78}
\TDdef{tab-main}{r07}{31.78 & 24.07 & 16.37 & 16.56$^{\dagger}$ & 15.17 & \textbf{14.76} & 18.86\Lmm{} & -- & 13.69}
\TDdef{tab-main}{r08}{5.00 & 2.63 & \textbf{2.52} & 3.90 & 3.83 & 3.80 & 3.80\Lmm{} & -- & 2.37}

\TDdef{tab-ladder}{r01}{20{,}490 & 20{,}397 & 11.4 & 16.369 & 11.037 & 14.627 & 12.848 & 11.884 & 13.371 & 15.119 & 3.812}
\TDdef{tab-ladder}{r02}{45{,}706 & 45{,}101 & 24.1$^{\S}$ & 14.656 & 10.803 & 13.705 & 12.495 & 11.402 & 12.854 & 14.757 & 3.804}
\TDdef{tab-ladder}{r03}{95{,}882 & 94{,}381 & 49.8 & 14.196 & 10.750 & 13.438 & 12.415 & 11.367 & 12.749 & 14.669 & 3.809}
\TDdef{tab-ladder}{r04}{95{,}370 & 94{,}125 & 49.3 & 14.509 & 10.803 & 13.570 & 12.495 & 11.398 & 12.846 & 14.603 & 3.819}
\TDdef{tab-ladder}{r05}{226{,}890 & 225{,}645 & 102 & 14.447 & 10.789 & 13.470 & 12.477 & 11.360 & 12.777 & 14.702 & 3.809}
\TDdef{tab-ladder}{r06}{622{,}666 & 619{,}373 & 270 & 13.819 & 10.742 & 13.096 & 12.228 & 12.476 & 13.008 & 14.552 & 3.787}
\TDdef{tab-ladder}{r07}{26{,}858 & 26{,}253 & 16.7 & 14.916 & 10.891 & 13.981 & 12.690 & 11.551 & 12.998 & 14.868 & 3.840}
\TDdef{tab-ladder}{r08}{3{,}450 & 3{,}645 & 2.63 & 16.533 & 11.323 & 16.087 & 13.136 & 12.340 & 13.982 & 17.420 & 3.763}
\TDdef{tab-ladder}{r09}{5{,}146 & 5{,}213 & 4.01$^{\S}$ & 16.482 & 11.213 & 15.206 & 13.084 & 12.265 & 13.715 & 16.555 & 3.896}
\TDdef{tab-ladder}{r10}{7{,}594 & 7{,}693 & 4.81 & 16.532 & 11.108 & 15.357 & 12.942 & 12.228 & 13.640 & 15.829 & 3.899}
\TDdef{tab-ladder}{r11}{14{,}058 & 13{,}901 & 8.90$^{\S}$ & 15.478 & 10.972 & 14.336 & 12.789 & 11.657 & 13.183 & 15.175 & 3.831}

\TDdef{tab-timing}{r01}{137--143\,ns & 345}
\TDdef{tab-timing}{r02}{2.92--5.49\,$\mu$s & 3{,}897--7{,}226}
\TDdef{tab-timing}{r03}{7.13--8.45\,$\mu$s & 11{,}156--13{,}216}
\TDdef{tab-timing}{r04}{7.52--9.16\,$\mu$s & 8{,}057--10{,}245}
\TDdef{tab-timing}{r05}{12.76--13.29\,$\mu$s & 22{,}439--23{,}475}
\TDdef{tab-timing}{r06}{13.37--15.75\,$\mu$s & 17{,}210--20{,}108}
\TDdef{tab-timing}{r07}{11.09--89.58\,$\mu$s & $2.46\times10^{4}$--$2.01\times10^{5}$}
\TDdef{tab-timing}{r08}{4.81--47.80\,ms & $1.02\times10^{7}$--$9.79\times10^{7}$}
\TDdef{tab-timing}{r10}{3.79--4.00\,$\mu$s & 5{,}213}
\TDdef{tab-timing}{r11}{8.36--8.96\,$\mu$s & 13{,}901}
\TDdef{tab-timing}{r12}{23.84--24.19\,$\mu$s & 45{,}101}
\TDdef{tab-timing}{t01}{0.137 & 345}
\TDdef{tab-timing}{t02}{1.50--3.84 & 3{,}181--7{,}504}
\TDdef{tab-timing}{t03}{4.51--15.50 & 5{,}345--23{,}232}
\TDdef{tab-timing}{t04}{0.141 / 0.596 & --}
\TDdef{tab-timing}{t05}{0.852 / 0.870 & --}
\TDdef{tab-timing}{t06}{4.23 & 5{,}213}
\TDdef{tab-timing}{t07}{4.01 [4.00, 4.02] & 5{,}213}
\TDdef{tab-timing}{t08}{8.90 [8.88, 8.91] & 13{,}901}
\TDdef{tab-timing}{t09}{24.12 [24.11, 24.13] & 45{,}101}
\TDdef{tab-timing}{t10}{11.09--89.58\,$\mu$s & $2.46\times10^{4}$--$2.01\times10^{5}$}
\TDdef{tab-timing}{t11}{4.81--47.80\,ms & $1.02\times10^{7}$--$9.79\times10^{7}$}

\TDdef{tab-opensource}{r01}{8/20/23 & 8/20/23 & 8/20/23}
\TDdef{tab-opensource}{r02}{8/20/23 & 8/20/23 & 8/20/24}
\TDdef{tab-opensource}{r03}{8/20/22 & 8/20/22 & 8/18/23}
\TDdef{tab-opensource}{r04}{8/20/23 & 8/20/22 & 8/19/22}
\TDdef{tab-opensource}{r05}{8/20/23 & 8/20/23 & 8/20/22}
\TDdef{tab-opensource}{r06}{1/47 & 1/50 & 2/54}
\TDdef{tab-opensource}{r07}{7/56 & 7/56 & 7/56}
\TDdef{tab-opensource}{r08}{0/46 & 0/49 & 1/54}
\TDdef{tab-opensource}{n01}{8/20/24 & 8/20/24 & 8/20/23}
\TDdef{tab-opensource}{n05}{8/20/24 & 8/20/24 & 8/20/22}
\TDdef{tab-opensource}{n03}{8/19/22 & 8/20/24 & 8/18/23}
\TDdef{tab-opensource}{n02}{8/20/24 & 8/20/24 & 8/20/24}
\TDdef{tab-opensource}{n04}{8/20/24 & 8/20/24 & 8/20/22}

\TDdef{tab-push}{r01}{0, 0 & 0, 0 & 0, 0 & 50.5, 50.4 & 191.5, 191.6 & -- & 0.22--0.41 & 70, 59 (72, 61)}
\TDdef{tab-push}{r02}{0, 5 & 0, 0 & 0, 0 & 50.4, 47.8 & 191.4, 187.7 & -- & 0.42--0.66 & 82, 72 (75, 69)}
\TDdef{tab-push}{r03}{43, 52 & 5, 31 & 0, 0 & 37.4, 35.4 & 158.9, 158.2 & -- & 0.84--0.87 & 80, 83 (76, 82)}
\TDdef{tab-push}{r04}{0, 0 & 0, 0 & 0, 0 & 50.5, 50.5 & 193.2, 192.2 & [+0.0, +5.4]\% & 0.14--0.45 & 80, 67 (77, 66)}
\TDdef{tab-push}{r05}{0, 0 & 0, 0 & 0, 0 & 50.5, 50.5 & 192.0, 190.9 & [$-3.8$, +0.2]\% & 0.39--0.67 & 86, 80 (79, 80)}
\TDdef{tab-push}{r06}{2, 3 & 0, 0 & 0, 0 & 38.4, 36.0 & 162.8, 159.8 & [$-0.3$, +0.5]\% & 0.82--0.86 & 90, 92 (85, 89)}
\TDdef{tab-push}{r07}{0, 0 & 0, 0 & 0, 0 & 50.5, 50.5 & 191.5, 190.5 & [$-1.8$, +4.5]\% & $-0.08$--0.35 & 81, 66 (76, 63)}
\TDdef{tab-push}{r08}{0, 0 & 0, 0 & 0, 0 & 50.5, 50.5 & 189.7, 191.0 & [$-2.9$, $-0.1$]\% & 0.39--0.58 & 72, 72 (71, 69)}
\TDdef{tab-push}{r09}{0, 0 & 0, 0 & 0, 0 & 50.3, 50.3 & 185.9, 186.5 & [$-0.7$, +0.6]\% & 0.74--0.85 & 81, 83 (80, 79)}
\TDdef{tab-push}{m01}{0 & 0 & 0 & 0--1 & 50.5 & 191.9--193.9 & [+0.0, +5.4]\% & 0.05--0.51 & 67--80 (66--77)}
\TDdef{tab-push}{m02}{0 & 0 & 0 & 0--1 & 50.5 & 190.9--192.4 & [$-3.8$, +0.2]\% & 0.28--0.69 & 80--86 (77--80)}
\TDdef{tab-push}{m03}{1--4 & 0--1 & 0 & 5--8 & 36.0--39.4 & 158.4--170.4 & [$-0.3$, +0.5]\% & 0.79--0.89 & 88--92 (85--89)}
\TDdef{tab-push}{b01}{0, 0 & 0, 0 & 0, 0 & 2, 1 & 50.5, 50.4 & 191.5, 191.6 & -- & 0.22--0.41 & 70, 59 (72, 61)}
\TDdef{tab-push}{b02}{0, 5 & 0, 0 & 0, 0 & 0, 8 & 50.4, 47.8 & 191.4, 187.7 & -- & 0.42--0.66 & 82, 72 (75, 69)}
\TDdef{tab-push}{b03}{43, 52 & 5, 31 & 0, 0 & 52, 86 & 37.4, 35.4 & 158.9, 158.2 & -- & 0.84--0.87 & 80, 83 (76, 82)}
\TDdef{tab-push}{k01}{0, 0 & 0, 0 & 0, 0 & -- & 50.5, 50.5 & 191.5, 190.5 & [$-1.8$, +4.5]\% & $-0.08$--0.35 & 81, 66 (76, 63)}
\TDdef{tab-push}{k02}{0, 0 & 0, 0 & 0, 0 & -- & 50.5, 50.5 & 189.7, 191.0 & [$-2.9$, $-0.1$]\% & 0.39--0.58 & 72, 72 (71, 69)}
\TDdef{tab-push}{k03}{0, 0 & 0, 0 & 0, 0 & -- & 50.3, 50.3 & 185.9, 186.5 & [$-0.7$, +0.6]\% & 0.74--0.85 & 81, 83 (80, 79)}

\TDdef{tab-prior}{F1}{RSTKF-a$^{\ddagger}$ & 9.34 & 9.13 & 8.96 & \textbf{8.89} & 0 & 1.66 & 0}
\TDdef{tab-prior}{F2}{mixSTKF$^{\ddagger}$ & 11.52 & 10.91 & 10.68 & \textbf{10.60} & 0 & 0.10 & 0}
\TDdef{tab-prior}{F3}{SWRKF$^{\ddagger}$ & 10.67 & 10.36 & 9.91 & \textbf{9.68} & 0 & 1.81 & 0}
\TDdef{tab-prior}{F4}{mixSTKF$^{\ddagger}$ & 28.22 & 18.49 & 17.35 & \textbf{16.67} & 0.59 & 8.20 & 0.10}
\TDdef{tab-prior}{F5}{SSMKF-S$^{\ddagger}$ & 33.65 & 33.63 & 33.60 & \textbf{30.20} & 0 & 0 & 0}
\TDdef{tab-prior}{F6}{RSTKF-a$^{\ddagger}$ & 41.46 & 22.03 & 19.33 & \textbf{17.92} & 2.44 & 18.46 & 0.02}
\TDdef{tab-prior}{F7}{SWRKF & 11.21 & 10.89 & 10.63 & \textbf{10.48} & 0 & 0 & 0}
\TDdef{tab-prior}{F8}{SWRKF$^{\ddagger}$ & 9.88 & 9.81 & 9.51 & \textbf{9.35} & 0 & 0 & 0}
\TDdef{tab-prior}{F9}{\LnominalKF{} & \textbf{7.95} & 8.01 & 7.99 & 8.03 & 0 & 0 & 0}
\TDdef{tab-prior}{F10}{mixSTKF$^{\ddagger}$ & 54.01 & 31.81 & 29.66 & \textbf{28.54} & 4.59 & 16.50 & 0.55}
\TDdef{tab-prior}{F11}{AORSE$^{\ddagger}$ & 11.91 & 9.34 & 9.18 & \textbf{9.14} & 0.10 & 0.78 & 0}
\TDdef{tab-prior}{F12}{SWRKF$^{\ddagger}$ & 26.88 & 24.53 & 23.87 & \textbf{23.28} & 0 & 2.64 & 0}
\TDdef{tab-prior}{F13}{MCKF$^{\ddagger}$ & 49.45 & 20.64 & 19.45 & \textbf{18.90} & 7.71 & 12.70 & 0.33}
\TDdef{tab-prior}{F14}{SWRKF$^{\ddagger}$ & 16.05 & 15.08 & 14.87 & \textbf{14.70} & 0 & 0 & 0}
\TDdef{tab-prior}{F10m}{mixSTKF$^{\ddagger}$ & 20.33 & 15.22 & 14.54 & \textbf{14.00} & 0.10 & 9.03 & 0}
\TDdef{tab-prior}{winsdef}{14 & 14 & 14}
\TDdef{tab-prior}{winsall}{14 & 14 & 14}
\TDdef{tab-prior}{medwins}{12 & 14 & 14}
\TDdef{tab-prior}{divtot}{9--12 & 5--6 & 3--4}
\TDdef{tab-prior}{F1pt}{9.42}
\TDdef{tab-prior}{F2pt}{13.26}
\TDdef{tab-prior}{F3pt}{10.69}
\TDdef{tab-prior}{F4pt}{19.90}
\TDdef{tab-prior}{F5pt}{33.63}
\TDdef{tab-prior}{F6pt}{49.54}
\TDdef{tab-prior}{F7pt}{11.16}
\TDdef{tab-prior}{F8pt}{9.95}
\TDdef{tab-prior}{F9pt}{\textbf{7.95}}
\TDdef{tab-prior}{F10pt}{53.55}
\TDdef{tab-prior}{F10mpt}{17.33}
\TDdef{tab-prior}{F11pt}{10.05}
\TDdef{tab-prior}{F12pt}{25.39}
\TDdef{tab-prior}{F13pt}{34.13}
\TDdef{tab-prior}{F14pt}{15.97}
\TDdef{tab-prior}{divmin}{173}

\TDdef{tab-actuator}{a01}{0.98 & 0.91 & 0.98}
\TDdef{tab-actuator}{a02}{$-1.27$ & 0.23 & 0.23}
\TDdef{tab-actuator}{a03}{0.78 & 0.48 & 0.41}
\TDdef{tab-actuator}{a04}{0.61 & 0.32 & $-0.07$}
\TDdef{tab-actuator}{a05}{$-0.12$ & $-0.22$ & $-0.15$}
\TDdef{tab-actuator}{a06}{0.70 & 0.74 & 1.00}
\TDdef{tab-actuator}{a07}{1.00 & 1.00 & 1.00}
\TDdef{tab-actuator}{a08}{1.00 & 0.99 & 0.99}
\TDdef{tab-actuator}{a09}{0.58 & 0.43 & 0.83}
\TDdef{tab-actuator}{a10}{$-4.01$ & 0.01 & 0.36}

\TDdef{tab-transfer}{v01}{125--126/126 & 267--269/270 & 3.09}
\TDdef{tab-transfer}{v02}{122--124/126 & 266--267/270 & 2.07}
\TDdef{tab-transfer}{lrkf}{-- & -- & 1.02/0.97/0.95}
\TDdef{tab-transfer}{n01}{8 & 20 & 23--24}
\TDdef{tab-transfer}{n05}{8 & 20 & 22--24}
\TDdef{tab-transfer}{n03}{8 & 18--20 & 22--24}
\TDdef{tab-transfer}{n02}{8 & 20 & 24}
\TDdef{tab-transfer}{n04}{8 & 20 & 22--24}
\TDdef{tab-transfer}{pt}{78--79/80 & 145--147/150 & --}
\TDdef{tab-transfer}{w32}{8 & 20 & 24}

\TDdef{tab-cost}{c01}{345 & 0.137}
\TDdef{tab-cost}{c02}{353 / 937 & 0.141 / 0.596}
\TDdef{tab-cost}{c03}{2{,}025 / 1{,}218 & 0.852 / 0.870}
\TDdef{tab-cost}{c04}{3{,}181--7{,}504 & 1.50--3.84}
\TDdef{tab-cost}{c05}{5{,}345--23{,}232 & 4.51--15.50}
\TDdef{tab-cost}{c05b}{1{,}156--103{,}859 & 0.84--59.75}
\TDdef{tab-cost}{c06}{5{,}213 & 4.01}
\TDdef{tab-cost}{c07}{13{,}901 & 8.90}
\TDdef{tab-cost}{c08}{45{,}101 & 24.12}
\TDdef{tab-cost}{c09}{$2.46\times10^{4}$--$2.01\times10^{5}$ & 11.09--89.58}
\TDdef{tab-cost}{c10}{$1.02\times10^{7}$--$9.79\times10^{7}$ & 4{,}810--47{,}800}

\allowdisplaybreaks

\begin{document}
\bstctlcite{IEEEexample:BSTcontrol}

\title{PolicyKF: Learning to Control a Kalman Filter}

\author{Taihong~Yang, Junmiao~Hu, Long~Zhuang, Shede~Liu, Bonan~Jin, Liang~Zhang, Yao~Li, Tao~Zhang, and~Yiqing~Yao\thanks{(Corresponding author: Yiqing Yao.)}\thanks{T.~Yang, J.~Hu, L.~Zhuang, B.~Jin, L.~Zhang, Y.~Li, T.~Zhang, and Y.~Yao are with the School of Instrument Science and Engineering, State Key Laboratory of Comprehensive PNT Network and Equipment Technology, and Key Laboratory of Micro-Inertial Instrument and Advanced Navigation Technology, Ministry of Education, Southeast University, Nanjing 210096, China (e-mail: \nolinkurl{taihong-yang@seu.edu.cn}; \nolinkurl{230249265@seu.edu.cn}; \nolinkurl{230249269@seu.edu.cn}; \nolinkurl{jinbonan@seu.edu.cn}; \nolinkurl{liangzhang@seu.edu.cn}; \nolinkurl{liyao@seu.edu.cn}; \nolinkurl{zhangtao22@seu.edu.cn}; \nolinkurl{yiqing-yao@seu.edu.cn}).}\thanks{S.~Liu is with the School of Automation, Southeast University, Nanjing 210096, China (e-mail: \nolinkurl{101300540@seu.edu.cn}).}}

\maketitle

\begin{abstract}
Kalman noted estimation--control duality; learned policies have since reshaped control by mapping sensory evidence to actions. Filtering has not followed: model-driven filters still infer noise under an assumed model family before updating, so reliability hinges on that family and mismatch often forces reselection or retuning. Inspired by legged locomotion, PolicyKF is an interpretable filter-control framework: a small recurrent policy uses dimensionless innovation statistics as sensors, bounded actions on an analytic Kalman filter as actuators, and filter error dynamics as the plant. Backpropagation through the filter uses only reference states in the main loss, without reinforcement learning, amortizing inference into training; runtime needs only nominal noise covariances, without noise-family models or online inference. On a common four-state robust-filtering benchmark, three sizes (widths 16/32/64) use fixed 5213, 13901, and 45101 multiply-accumulates per step, cheaper than 14, 4, and 0 of 20 default variational Bayes recursions; one parameter set beats the retrospective per-family best of 54 baseline configurations on 14 of 15 training families. Both larger sizes beat their per-scenario best on most of eight published benchmarks; beyond training families, PolicyKF beats the per-condition best on most within-trajectory mechanism combinations. For measurement outliers, learned single-step weights are closer to the Bayes reference than classical robust weights; under ambiguity, trade-offs follow the training distribution. Overall, PolicyKF covers more scenarios at similar cost, beats the best retrospective baseline on most composite-noise conditions with one parameter set, and is explainable and predictable via single-step weights and training distributions. Code: \codeurl.
\end{abstract}

\begin{IEEEkeywords}

Robust Kalman filtering, machine learning, policy learning, recurrent neural networks, domain randomization, amortized inference.
\end{IEEEkeywords}

\section{Introduction}
\label{sec:intro}

\IEEEPARstart{K}{alman} established estimation--control duality: the Kalman filter corresponds to the linear-quadratic regulator, and observability to controllability~\citep{kalman1960general,kalman1960}. Yet learning has reshaped control without similarly reshaping filtering. Legged-robot policies control an unchanged robot solely through actuators, training in simulation with privileged information and domain randomization before robustness tests on unseen terrain, long runs, and external disturbances~\citep{lee2020quadrupedal,hwangbo2019agile}. Existing learned filters follow two common approaches. One alters the filter equations, as in KalmanNet and variants~\citep{revach2022kalmannet,ni2024adaptivekalmannet}, which output gains from a network instead of analytically from a noise model and covariance; the other keeps the KF update but regresses noise covariances $Q$, $R$, or scale factors from dimensional data~\citep{brossard2020aiimu,or2022hybrid,cohen2024akit}. Three issues follow. Learning quantities the KF can compute analytically raises cost. Learning scenario-specific physical scales hinders generalization. Directly learned gains without an explicit noise model resist model-based prediction and interpretation. The KalmanNet and Split-KalmanNet authors discuss these limits~\citep{revach2022kalmannet,choi2023splitkalmannet}.

\begin{figure}[!t]
\centering
\includegraphics[width=\columnwidth]{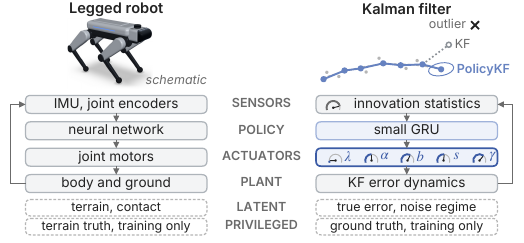}
\caption{Controlling a Kalman filter the way a legged robot is controlled. Rows correspond across the two sides; solid boxes form each control loop, and dashed boxes hold information hidden from the policy or used only in training.}
\label{fig:concept}
\end{figure}

Model-driven robust filters (e.g., variational Bayes, VB) and multi-model Bayesian filters (GPB, IMM) both follow an ``infer, then decide'' scheme. They infer noise parameters or hypothesis posteriors online under an assumed model, so reliability depends on that family and mismatch usually requires re-selecting models or re-tuning (Section~\ref{sec:related}).

Between learning- and model-driven filters, recent works learn policies to configure model-driven filters (Section~\ref{sec:related}). Those works adjust estimator configurations while the estimator retains its own noise model or inference; the robust update itself (per-step measurement down-weighting and prior-covariance relaxation) still comes from a noise model.

Previous works learn filter configuration; here, the policy outputs the robust update itself. Robust filtering becomes a control problem akin to legged locomotion control (Fig.~\ref{fig:concept}): innovation statistics are sensors, bounded actions are actuators, KF error dynamics are the plant, and reference states are training-only privileged information. At each step, the policy outputs bounded actions with fixed meanings on an analytic KF: per-channel measurement weights $\lambda$, prior-covariance inflation $\alpha$, bias correction $b$, slow noise scales $s$, and reported covariance calibration $\gamma$. The four actions besides $\bm\gamma$ are those model-driven robust filters derive via approximate inference from a noise model, robust costs, or innovation statistics (Table~\ref{tab:knobs}). Here, the policy produces them from innovation evidence without a noise-family model or online inference. We call this filter-control framework the policy-driven KF (PolicyKF), using ``policy'' in the control sense of a map from innovation evidence to actions.

Two implications follow. First, robot policy training transfers here: privileged supervision, domain randomization, and perturbation samples. On legged robots, such policies beat model-based controllers in velocity tracking~\citep{hwangbo2019agile}, traversal on specified difficult terrain, and cost of transport on some terrains~\citep{lee2020quadrupedal}. Filtering omits reinforcement learning (RL) and reward design: the filter plant is known and differentiable and actions leave true states and measurements unchanged, enabling direct supervision. Learning is thus amortized inference under a noise-mechanism prior~\citep{gershman2014amortized}. Within analytic KFs with bounded actions, training approximates that prior's posterior mean (Section~\ref{sec:method-supervision}); the analytic KF supplies an inductive bias. Second, all three concerns are addressed. Analytic fusion leaves only decisions to the policy, so a small model suffices. Normalization by nominal noise avoids learning scenario-specific scales. The policy outputs clipped accumulated bias increments $b$ for measurements and adjusts noise scales and prior covariance; the KF computes gains analytically while $\gamma$ calibrates only reported covariance, giving an explicit noise model each step (Section~\ref{sec:method-actuators}).

\textbf{Contributions.}
1)~We bring learning-based control to robust filtering via PolicyKF. Classical robust filtering supplies its sensors (normalized innovation statistics) and actuators (bounded KF actions). Like model-driven baselines, PolicyKF needs only the nominal model at run time, without knowing the true noise family.
2)~We adapt three robot policy tools: state references for privileged supervision in the main loss, domain randomization over a 15-family training prior built from published robust filters' noise models, and estimate perturbation samples to shape attribution along an unobservable direction.
3)~To test predictability and interpretability, we adapt robot policy tests to out-of-family noise (unseen terrain), long runs, and perturbation-recovery tests with sudden estimate offsets (external disturbances). Three patterns emerge: for measurement outliers, learned single-step measurement weights lie closer to the Bayes reference than Huber and Student-$t$ weights at half weight and large innovations, while closed-loop responses after consecutive outliers differ from the Bayes reference filter; under insufficient evidence, unobservable-direction trade-offs vary with the training distribution; and decodable information need not alter estimates—e.g., retraining W64-L2 without bias correction $b$ leaves bias decodable from hidden states, yet raises post-bias-step position error (Section~\ref{sec:q3}).
4)~For computation and generalization, one parameter set covers all 15 families, beating the retrospective per-family best of 54 baseline configurations on 14 and the median on all 15, with far fewer divergences. The three model sizes (two layers, widths 16, 32, 64) run faster per step than 14, 4, and 0 of 20 default VB recursions (Section~\ref{sec:q1}). On benchmarks, both larger models beat the per-scenario best of the 54 configurations on most scenarios, and all three sizes beat open-source learned filters trained on the same training prior on every scenario (Section~\ref{sec:q2}); when mechanisms combine within trajectories, one parameter set beats the retrospective per-condition best on most test conditions (Section~\ref{sec:q2-composite}).

Section~\ref{sec:related} reviews related work, Section~\ref{sec:method} presents the method, and Section~\ref{sec:setup} describes the experimental setup. Section~\ref{sec:results} examines computation, generalization, and predictability and interpretability in turn, and Section~\ref{sec:conclusion} concludes.

\section{Related Work}
\label{sec:related}

\begin{figure*}[!t]
\centering
\includegraphics[width=\textwidth]{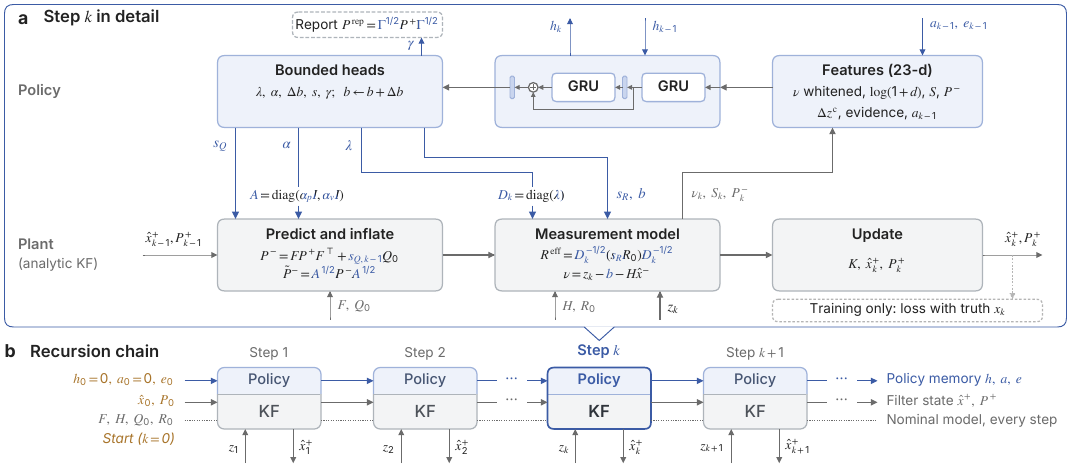}
\caption{Single-step structure and recursion of PolicyKF. (a)~Feedback loop at step $k$: the KF (plant) predicts, inflates the prior covariance, and updates; innovation statistics (sensors) pass through a two-layer GRU (policy) and bounded heads that output the actions (actuators, blue); $h_k$ stacks the hidden states of both layers. (b)~Unrolled recursion: the policy memory $(h,a,e)$ (GRU state, previous action, evidence statistics) and the filter state $(\hat x^+,P^+)$ pass between steps.}
\label{fig:arch}
\end{figure*}

\subsubsection{Model-driven robust filtering}
These filters derive updates from assumed noise models and fall into four classes by what the designer specifies in advance. First, heavy-tailed likelihoods or robust costs: Student-$t$ filtering~\citep{roth2013student} replaces fixed Gaussians with heavy-tailed likelihoods and closed-form approximate updates; VB methods~\citep{agamennoni2012,sarkka2009vb} model heavy-tailed likelihoods or adaptive covariances and infer latent noise variables online via variational inference, NUV-OIKF~\citep{truzman2023oikf} likewise estimates outlier variance online (all needing tuning), while Huber M-estimators~\citep{huber1964} and maximum correntropy KF (MCKF)~\citep{chen2017mckf} use piecewise quadratic--linear or correntropy costs. The VB and statistical-similarity filters of Huang et al.~\citep{huang2017rstkf,huang2018novel,huang2021similarity,huang2019gsm,huang2019kld,bai2021htm,huang2022morkf,bai2022aorse,zhu2022swrkf} and their benchmarks are our main baselines, alongside NUV-OIKF and MCKF. Second, noise structure: classical adaptive filters estimate noise or covariances from innovation statistics~\citep{sagehusa1969,mehra1970identification,zhou1996strong} (e.g., Mehra requires a known form of $Q$). PolicyKF draws inputs from such statistics (Table~\ref{tab:feat}) and keeps nominal $\bm Q_0,\bm R_0$ shapes, adjusting two scalar scales. Third, hypothesis sets: for fixed modes containing the true model, multimodel filters give exact mixture posteriors; under switching modes, hypothesis histories grow and GPB/IMM~\citep{ackerson1970,blom1988imm,barshalom2001} merge them into approximate posteriors at cost growing with hypothesis count; we use them as references. Fourth, uncertainty sets: Wasserstein distributionally robust KF~\citep{shafieezadeh2018wdrkf} solves a minimax problem over a chosen-radius ball around a nominal Gaussian. PolicyKF outputs similar corrections (Table~\ref{tab:knobs}) from innovations without per-step model inference, fixed hypothesis sets, or radii.

\subsubsection{Learning-driven filtering}
Trained networks here learn gains, noise, or filter parameters, whereas PolicyKF learns a policy modulating the robust update. First, gain/covariance learners: KalmanNet~\citep{revach2022kalmannet} and its adaptive and Bayesian variants~\citep{ni2024adaptivekalmannet,dahan2025bayesiankalmannet} output gains directly rather than analytically via the KF; Split-KalmanNet~\citep{choi2023splitkalmannet} and DANSE~\citep{ghosh2024danse} replace covariances or priors while keeping gain assembly. Second, noise learners: Backprop KF~\citep{haarnoja2016backprop} learns observations and noise covariances end to end through an analytic KF, while others keep the KF update and output or scale noise covariances~\citep{brossard2020aiimu,or2022hybrid,cohen2024akit}. Unscented KalmanNet~\citep{ko2026unscentedkalmannet} outputs bounded multiplicative corrections yet adds a learned gain residual; RKFNet~\citep{hao2024rkfnet} outputs the VB mixing function and scale matrix of one Gaussian scale-mixture robust KF. Third, tuning policies set off-the-shelf filter parameters, e.g., steady-state gains via duality~\citep{talebi2022duality} or per-step UKF scaling and sigma-point weights~\citep{straka2026adaptiveparam,majewski2026maukf}. NDR-SHKF~\citep{majewski2026ndrshkf} reads whitened innovations with a recurrent network like PolicyKF, but only replaces Sage--Husa's scalar forgetting factor with per-dimension decay rates. PolicyKF targets the quantities of classes two and three, with three differences: it jointly outputs four bounded recursion action groups and one reported covariance calibration group from dimensionless evidence (vs.\ RKFNet's single scale-mixture outputs and NDR-SHKF's forgetting rates); it adds no gain residual, so $\bm K$ and $\Pm$ stem from one adjusted noise model and zero output recovers the nominal KF; and it needs no family label at run time, covering multiple families with one policy.

\subsubsection{Learning-based control and amortized inference}
PolicyKF draws on learning-based control and amortized inference. In learning-based control, simulated legged policies train a teacher with privileged information and distill to a proprioceptive student~\citep{lee2020quadrupedal}; domain randomization covers unmodeled dynamics and environments~\citep{tobin2017domain,hwangbo2019agile}; and adaptation modules infer latent environmental variables online from state--action history without explicit identification~\citep{kumar2021rma}. PolicyKF transfers these training methods and control loop to filtering without recasting estimation as optimal control~\citep{todorov2008duality}. In amortized inference, inference cost shifts to training~\citep{gershman2014amortized,le2017inference}, incurring an amortization gap~\citep{cremer2018inference}. Prior-data fitted networks~\citep{muller2022pfn} and in-context estimators~\citep{busetto2023incontext} replace all inference; PolicyKF amortizes only action selection, keeping the analytic KF intact.

\section{Method}
\label{sec:method}

PolicyKF is organized as the control loop described in the Introduction (Figs.~\ref{fig:concept} and~\ref{fig:arch}(a)): the analytic KF is the plant, its equations remain unchanged, and the policy does not directly output state estimates or gains. The sensors, actuators, and policy follow in Sections~\ref{sec:method-sensors}--\ref{sec:method-policy}.

\subsection{Problem setup}
\label{sec:method-problem}
We study robust filtering on a four-state constant-velocity target tracking model with state $\bm x_k=[p_x,p_y,v_x,v_y]\T$, position measurements, sampling period $\Delta t=1\,\mathrm{s}$, and nominal covariances $\bm Q_0$ and $\bm R_0=\sigma_R^2\bm I$:
\begin{equation*}
\bm x_k=\bm F\bm x_{k-1}+\bm w_k,\qquad \bm z_k=\bm H\bm x_k+\bm v_k,\qquad \bm H=[\bm I\;\bm 0].
\end{equation*}
This model is the benchmark shared by most of the main competing VB and statistical-similarity filters~\citep{huang2017rstkf,huang2019gsm,huang2019kld,bai2021htm,huang2021similarity,huang2022morkf,bai2022aorse,zhu2022swrkf}. The filter knows $\bm F,\bm H,\bm Q_0,\bm R_0$ and the initial estimate, does not know the actual distributions of $\bm w_k,\bm v_k$ (possibly mixtures, heavy-tailed, time-varying, correlated, or biased), and must remain causal. The control objective is filter health: accurate estimates, a consistent reported covariance, no divergence, and recovery after disturbances (metrics in Section~\ref{sec:setup-principles}).

\subsection{Sensors}
\label{sec:method-sensors}
The policy senses only filter-accessible quantities derived from the uncorrected innovation, feature covariance, and prior covariance reference in \eqref{eq:nu0}--\eqref{eq:pref},
\begin{align}
\bm\nu^0_k&=\bm z_k-\bm H\xh^-_k,\label{eq:nu0}\\*
\bm S^{\mathrm{feat}}_k&=\bm H\Pm^-_k\bm H\T+s_{R,k-1}\bm R_0=\bm L_k\bm L_k\T,\label{eq:sfeat}\\*
\Pm_{\mathrm{ref,eff}}&=\sigma_R^2\diag(100,100,1,1).\label{eq:pref}
\end{align}
Three design principles let one policy span amplitudes and durations.
\emph{Dimensionless inputs.} Nominal noise sets the scale. Scaling states, measurements, biases, initial conditions, and noise together and covariances quadratically preserves policy inputs and actions and scales estimates proportionally (supplementary Proposition~{3}). Training need not cover such conversions. Scaling measurement noise alone changes its ratio to process noise. We normalize prior covariance by \eqref{eq:pref}, with reference position and velocity standard deviations $10\sigma_R$ and $\sigma_R/\Delta t$. The subscript eff denotes the actual reference after scaling with nominal $\bm R_0$, which preserves the normalized covariance under global scaling.
\emph{Magnitude preservation.} Innovation magnitude signals outliers. We compress it with asinh, avoiding the per-sample L2 normalization in open-source KalmanNet~\citep{revach2022kalmannet}.
\emph{Stationarity.} The raw difference $\bm z_k-\bm z_{k-1}$ includes target velocity and can drift unboundedly. The velocity-compensated difference in \eqref{eq:dzc} cancels nominal predicted displacement and constant bias,
\begin{equation}
\Delta\bm z^{\mathrm c}_k=\bm\nu^0_k-\bm\varepsilon_{k-1},\qquad \bm\varepsilon_{k-1}=\bm z_{k-1}-\bm H\xh^+_{k-1}.
\label{eq:dzc}
\end{equation}
Table~\ref{tab:feat} lists the resulting 23 inputs.

\begin{table*}[!t]
\centering
\caption{The 23-dimensional policy input and its counterparts in classical adaptive and robust filters}
\label{tab:feat}
\footnotesize
\setlength{\tabcolsep}{3pt}
\begin{tabular}{@{}lc>{\raggedright\arraybackslash}p{0.26\textwidth}>{\raggedright\arraybackslash}p{0.455\textwidth}@{}}
\toprule
Feature & Dim & Meaning & Prior counterpart / literature\\
\midrule
$\operatorname{asinh}(\bm L_k^{-1}\bm\nu^0_k)$ & 2 & Whitened innovation & Whiteness test~\citep{mehra1970identification}; NDR-SHKF~\citep{majewski2026ndrshkf}; KalmanNet innovation difference~\citep{revach2022kalmannet}\\
$\log(1+d_k)$, $d_k=\|\bm L_k^{-1}\bm\nu^0_k\|^2$ & 1 & Normalized innovation squared (NIS) & $\chi^2$ gating (NIS threshold) test~\citep{barshalom2001}; Student-$t$/VB weight~\citep{huang2017rstkf}\\
$\log(\diag\bm S^{\mathrm{feat}}_k/\diag\bm R_0)$ & 2 & Innovation covariance relative to nominal & Innovation covariance matching~\citep{mehra1972approaches}\\
$\log(\diag\Pm^-_k/\diag\Pm_{\mathrm{ref,eff}})$ & 4 & Prior covariance relative to reference & Strong-tracking fading factor~\citep{zhou1996strong}; VB prior-side weight~\citep{huang2017rstkf}; VB predicted-covariance estimate~\citep{huang2018novel}\\
$[\log\bm\lambda^{\mathrm{act}},\log\bm\alpha,\bm b/\sigma_R,\log\bm s]_{k-1}$ & 8 & Action executed at the previous step & Previous estimate in adaptive recursions~\citep{sagehusa1969,huang2020lspbias}\\
$\Delta\bm z^{\mathrm c}_k/\sigma_R$, Eq.~\eqref{eq:dzc} & 2 & Detecting jumps and bias & KalmanNet observation difference minus nominal predicted displacement~\citep{revach2022kalmannet}\\
Evidence statistics & 4 & Two EMAs of $d_k$ (50, 200 steps), EMA exceedance rate (100 steps), steps since last exceedance & Innovation outer-product noise recursion~\citep{sagehusa1969}; forgetting-factor innovation covariance~\citep{zhou1996strong}; time-averaged/fading-memory NIS~\citep{barshalom2001}; GLR change detection (analogy)~\citep{willsky1976glr}\\
\bottomrule
\end{tabular}
\end{table*}

Each input group serves one check. Single-step anomaly: whitened innovation and $d_k$ ($d_k\sim\chi^2_2$ nominally), where $d_k$ is used in $\chi^2$ gating~\citep{barshalom2001} and plays a role akin to the $\bm R$-normalized posterior expected squared residual in Student-$t$/VB weights~\citep{huang2017rstkf}. Filter state: the two covariance ratios compare prediction and measurement uncertainty as in covariance matching and strong tracking~\citep{mehra1972approaches,zhou1996strong}; the previous action gives current actuator values. Bias onset: a bias jump leaves one spike in $\Delta\bm z^{\mathrm c}_k$, an isolated outlier two opposite-sign spikes. Temporal structure: evidence statistics accumulate $d_k$ like fading-memory average NIS~\citep{barshalom2001} on two time scales to separate sporadic, persistent, and switching contamination. These dimensionless inputs cover the main robust-filtering statistics (supplementary Section~{S1.1}).

\begin{table*}[!t]
\centering
\caption{Actions of PolicyKF and their counterparts in model-driven robust filters}
\label{tab:knobs}
\footnotesize
\setlength{\tabcolsep}{3pt}
\begin{notetabular}{@{}lcc>{\raggedright\arraybackslash}p{0.14\textwidth}>{\raggedright\arraybackslash}p{0.687\textwidth}@{}}
\toprule
Action & Dim & Acts on & Range & Counterpart\\
\midrule
$\bm\lambda$ & 2 & $\bm R$ & $(10^{-3},1.048)$\textsuperscript{a} & Student-$t$/VB measurement weight $(\nu+m)/(\nu+\bar d)$ ($\bar d$: expected squared residual normalized by $\bm R$)~\citep{huang2017rstkf}, per-channel~\citep{huang2022morkf}; Huber/IRLS weight $\min(1,c_{\mathrm H}/|r|)$\textsuperscript{d}~\citep{huber1964}\\
$\bm\alpha$ & 2 & $\Pm^-$ & $[1,10^3]$ & Fading factor $\max(1,\cdot)$~\citep{zhou1996strong}; VB prior-side weight~\citep{huang2017rstkf}, statistical-similarity prior-side weight~\citep{huang2021similarity}, and VB $\Pm^-$ estimate~\citep{huang2018novel}\\
$\Delta\bm b$ & 2 & $\bm z$ & $|\bm b|\le50\sigma_R$\textsuperscript{b} & Residual increment in bias-robust KF~\citep{huang2020lspbias}\\
$s_Q,s_R$ & 2 & $\bm Q_0,\bm R_0$ & $[e^{-3},e^{3}]$\textsuperscript{c} & Sage--Husa estimation~\citep{sagehusa1969}; VB inverse-Gamma / inverse-Wishart estimation~\citep{sarkka2009vb,huang2018novel}\\
$\bm\gamma$ & 2 & $\Pm^{\mathrm{rep}}$ & $[e^{-3},e^{3}]$ & Absent in the compared filters; NEES consistency~\citep{barshalom2001}\\
\bottomrule
\end{notetabular}
\tabnote{\textsuperscript{a}\,Endpoints are not attained; the inference-time guardrail (Section~\ref{sec:method-actuators}) can lower the applied value below the floor. \textsuperscript{b}\,Clipped after accumulation. \textsuperscript{c}\,20-step EMA. \textsuperscript{d}\,Derived by differentiating the Huber cost with respect to the residual and dividing by the residual.}
\end{table*}

\subsection{Actuators}
\label{sec:method-actuators}
The actuators are the five action groups of Table~\ref{tab:knobs} (actuators in the control analogy, actions in equations and tables), each acting on one KF quantity (table entries correspond in function, not value). Eq.~\eqref{eq:step} defines one step of PolicyKF: prediction~\eqref{eq:pred}, policy output~\eqref{eq:policy}, actuation~\eqref{eq:act}, KF update~\eqref{eq:upd}, and reporting~\eqref{eq:rep}, with boxes marking changes to the standard KF. Setting the boxed quantities to their identity values ($s=\lambda=\alpha=\gamma=1$, $\bm b=\bm0$) recovers the standard KF; subscripts $p$ and $v$ denote the position and velocity blocks, and $\lambda_i$ acts on measurement channel $i$.
{\setlength{\fboxsep}{1pt}\begin{subequations}\label{eq:step}
\begin{align}
\xh^-_k&=\bm F\xh^+_{k-1},\qquad \Pm^-_k=\bm F\Pm^+_{k-1}\bm F\T+\boxed{s_{Q,k-1}}\,\bm Q_0,\label{eq:pred}\\
&\boxed{(\bm\lambda_k,\bm\alpha_k,\Delta\tilde{\bm b}_k,\tilde{\bm s}_k,\bm\gamma_k),\ \bm h_k=\pi_\theta(\bm\phi_k,\bm h_{k-1})},\label{eq:policy}\\
&\boxed{\log\bm s_k=\mathrm{EMA}_{20}(\log\tilde{\bm s}_k)},\ \boxed{\bm b_k=\mathrm{clip}(\bm b_{k-1}+\sigma_R\Delta\tilde{\bm b}_k)},\nonumber\\
&\boxed{\bm A_k=\diag(\alpha_p\bm I,\alpha_v\bm I)},\qquad \boxed{\bm D_k=\diag(\bm\lambda_k)},\nonumber\\
\tilde\Pm^-_k&=\boxed{\bm A_k^{1/2}}\Pm^-_k\boxed{\bm A_k^{1/2}},\quad \bm R^{\mathrm{eff}}_k=\boxed{\bm D_k^{-1/2}s_{R,k}}\bm R_0\boxed{\bm D_k^{-1/2}},\nonumber\\
\bm\nu^b_k&=\bm z_k-\boxed{\bm b_k}-\bm H\xh^-_k,\label{eq:act}\\
\bm S^{\mathrm{upd}}_k&=\bm H\tilde\Pm^-_k\bm H\T+\bm R^{\mathrm{eff}}_k,\qquad \bm K_k=\tilde\Pm^-_k\bm H\T(\bm S^{\mathrm{upd}}_k)^{-1},\nonumber\\
\xh^+_k&=\xh^-_k+\bm K_k\bm\nu^b_k,\qquad \Pm^+_k=\tilde\Pm^-_k-\bm K_k\bm S^{\mathrm{upd}}_k\bm K_k\T,\label{eq:upd}\\
&\boxed{\bm\Gamma_k=\diag(\gamma_p\bm I,\gamma_v\bm I)},\quad \boxed{\Pm^{\mathrm{rep}}_k=\bm\Gamma_k^{1/2}\Pm^+_k\bm\Gamma_k^{1/2}}.\label{eq:rep}
\end{align}
\end{subequations}}Here $\bm\phi_k$ is the input from Table~\ref{tab:feat} and $\log\bm s_0=\bm 0$. Prediction uses $s_{Q,k-1}$, so $s_Q$ first affects the next prediction. Other actions apply at this step, and $\bm\gamma$ is not fed back. The bias enters the update as $\bm z-\bm b$ without augmenting the state.

\textbf{Inference-time guardrail.}
Since measurement weight $\lambda\ge10^{-3}$, huge innovations still grow single-step corrections even at the minimum weight. At inference, if a channel's innovation standardized at $\lambda_i=1$ exceeds $c=100$, its measurement variance is inflated so the standardized update innovation stays within $c$. The applied weight $\bm\lambda^{\mathrm{act}}$ feeds back as the previous action (supplementary Eq.~\textup{(S18)}).

Each actuator targets one noise type from a classical method (Table~\ref{tab:knobs}): $\bm\lambda$ measurement outliers/heavy tails (Student-$t$/VB, Huber), $\bm\alpha$ process shocks/maneuvers (fading factors, VB prior), $s_Q,s_R$ scale mismatch (Sage--Husa, VB), $\bm b$ measurement bias, and $\bm\gamma$ reported covariance consistency (NEES). Computing gain and covariance in one KF under the adjusted noise model ensures consistency~\citep{barshalom2001} and positive definiteness given positive-definite $\bm Q_0$ and initial covariance (supplementary Proposition~{1}). Bias may take either sign; recursive covariance stays bounded when applied measurement weights (post-guardrail), noise scales, prior inflation, and calibration factors share uniform positive lower and finite upper bounds (supplementary Proposition~{2}). Combining actions within one update handles concurrent and sequential mechanisms in a trajectory (supplementary Section~{S1.2}).

\subsection{Policy}
\label{sec:method-policy}
The policy $\pi_\theta$ is a stacked GRU~\citep{cho2014gru} of width $H$ and $L$ layers followed by bounded action heads. Its input $\bm\phi_k$ is already dimensionless and compressed, so no input-normalization layer is used. Eq.~\eqref{eq:gru} gives the stack for $L\ge2$, with pre-LayerNorm~\citep{ba2016layernorm} residual layers after the first,
\begin{equation}
\begin{aligned}
\bm o_1&=\mathrm{GRU}_1(\bm\phi_k),\qquad \bm y_k=\mathrm{LN}(\bm o_L),\\
\bm o_l&=\bm o_{l-1}+\mathrm{GRU}_l(\mathrm{LN}(\bm o_{l-1})),\quad l=2,\dots,L.
\end{aligned}
\label{eq:gru}
\end{equation}
Four linear heads map $\bm y_k$ to the pre-activations $\bm a$ of $\bm\lambda$, $\bm\alpha$, $\Delta\tilde{\bm b}$, and $\tilde{\bm s}$ (2 dimensions each). The calibration head outputs the calibration factor $\bm\gamma$ of the reported covariance. It is a two-layer perceptron with 32 hidden units that reads stop-gradient copies of $\bm y_k$ and $\bm\phi_k$ and is trained only by the Gaussian NLL of the reported covariance (Section~\ref{sec:method-supervision}). The bounded maps of Eq.~\eqref{eq:heads} send the pre-activations into the ranges of Table~\ref{tab:knobs},
\begin{equation}
\begin{aligned}
\log\lambda&=\log(10^{-3})\,u(a), &\qquad \Delta\tilde b&=\tanh a,\\
\log\alpha&=\max\{0,\log(10^{3})\,u(a)\}, & \log\tilde s&=3\tanh a,\\
u(a)&=(1-e^{-a})\,\sigma(a-5), & \log\gamma&=3\tanh a,
\end{aligned}
\label{eq:heads}
\end{equation}
where $\sigma(x)=1/(1+e^{-x})$, $u(0)=0$, and $u'(0)\neq0$. The final layers of all five heads are zero-initialized, so the initial policy equals the nominal KF when the guardrail does not trigger. The three PolicyKF model sizes W16-L2, W32-L2, and W64-L2 ($H=16,32,64$, $L=2$) have 5{,}146, 14{,}058, and 45{,}706 parameters (including the calibration head). The network runs in FP32 and the KF in FP64 (structure in Fig.~\ref{fig:arch}(a)).

\subsection{Training}
\label{sec:method-training}

\subsubsection{Training prior by domain randomization}
The training prior consists of 15 noise families. Each family starts from the noise model of a published robust filter and relaxes its fixed parameters into ranges, so the training prior covers the mechanisms already addressed in the literature, following domain randomization in legged-robot training~\citep{tobin2017domain,hwangbo2019agile}. The families form three groups: mechanisms targeted individually by published filters, their temporal unfoldings or superpositions, and clean noise (sources in Table~\ref{tab:data}, details in supplementary Table~{S2}). Each trajectory samples a family by weight and then samples its parameters. The weights tilt toward nominal noise (18\%) and toward the two families whose contamination rate varies in time (13.5\% each), keeping the policy at the nominal KF without evidence of anomalies and making it down-weight by current evidence instead of a fixed contamination rate.

\begin{table*}[!t]
\centering
\caption{Datasets, from near to far, and the concerns they address}
\label{tab:data}
\scriptsize
\setlength{\tabcolsep}{5pt}
\begin{notetabular}{@{}>{\raggedright\arraybackslash}p{0.14\linewidth}>{\raggedright\arraybackslash}p{0.40\linewidth}>{\raggedright\arraybackslash}p{0.15\linewidth}>{\raggedright\arraybackslash}p{0.085\linewidth}rr@{}}
\toprule
Dataset & Type & Purpose & Concern & Size & $T$\\
\midrule
Training prior & Fifteen families built from published robust filters' noise models \citep{huang2017rstkf,huang2019kld,huang2021similarity,huang2022morkf,bai2022aorse,huang2019gstm,huang2020lspbias,huang2017colored,huang2018novel,bai2022nsm}, temporal unfoldings/superpositions, and nominal Gaussian & Training & -- & 6400 batches & 400\\
\addlinespace[3pt]
Training-prior families & Training prior split by family, one evaluation unit per family & Coverage, timing, probes & Computation, interpretability & 15$\times$1024 & 400\\
\addlinespace[3pt]
Benchmark tuning set & Eight scenarios published with VB/statistical-similarity filters \citep{huang2019gsm,huang2017rstkf,huang2019kld,bai2021htm,huang2022morkf,bai2022aorse,zhu2022swrkf,huang2021similarity}, using authors' code & Baseline tuning, fine-tuning & Computation, generalization & 8$\times$1000 & 100--5000\\
\addlinespace[3pt]
Benchmark evaluation set & Same eight scenarios and generators redrawn with seeds disjoint from tuning set & ARMSE, model sizes, ablations & All three & 8$\times$1000 & 100--5000\\
\addlinespace[3pt]
Temporal structure set & Training mechanisms in unseen temporal structures/combinations (e.g., persistent bursts, colored noise with outliers~\citep{huang2017colored}) & Unseen combinations & Generalization & 20$\times$1000 & 200, 1000\\
\addlinespace[3pt]
Out-of-family set & Mechanisms outside training families: Student-$t$~\citep{roth2013student}, correlated noise, coordinated turns~\citep{barshalom2001}, multipath ghosts & Beyond training families & Generalization & 24$\times$1000 & 200, 1000\\
\addlinespace[3pt]
Composite noise set & 2--6 training/out-of-family mechanisms combined sequentially, simultaneously, or by random switching per trajectory & Multiple mechanisms & Generalization & 28$\times$1000 & 200, 1000\\
\addlinespace[3pt]
Long horizon & Four training-prior families (two outlier, two time-varying rate) run far beyond training horizon & Long-run stability & Generalization & 8$\times$64 & $10^4$, $10^5$\\
\addlinespace[3pt]
Perturbation recovery and bias step & Runs paired with unperturbed twins under mid-run state shocks or estimate perturbations, plus persistent bias steps~\citep{huang2020lspbias} & Recovery, attribution & Interpretability & 15$\times$256 & 200\\
\bottomrule
\end{notetabular}
\tabnote{Size: units $\times$ trajectories/unit (different horizons of one condition count separately); training prior lists update batches; last row's 15 units count perturbation recovery only. Benchmark evaluation, temporal structure, and out-of-family sets form the sealed evaluation suite (fresh seeds, frozen designs/baselines, run once; supplementary Section~{S2}).}
\end{table*}

\subsubsection{Privileged supervision and optimization}
\label{sec:method-supervision}
State error dominates the loss, with reference states as training-only privileged information~\citep{lee2020quadrupedal}. The main loss sums Student-$t$ negative log-likelihood of $\bm x_k-\xh^+_k$ under $\Pm^+_k$ and MSE. Simulated noise labels supply three auxiliary losses (contamination cross-entropy, clean-step nonidentity penalty, scale supervision), plus Gaussian NLL training only the calibration head (supplementary Section~{S1.5}). Training W32-L2 on state references alone shifts benchmark and 15-family ARMSE by $-2.6\%$ to $+1.9\%$, leaving unit wins, divergence counts, and perturbation recovery essentially unchanged~\citep{policykf2026ext}; auxiliary losses keep clean-step actions at identity for interpretability. Since actions leave data unchanged, gradients backpropagate through the KF without exploration using truncated BPTT and AdamW~\citep{loshchilov2019adamw} for 6400 updates.

Training amortizes Bayesian inference over the noise prior into the policy~\citep{gershman2014amortized,le2017inference,muller2022pfn}. Unlike the compared online-iterative VB and statistical-similarity filters, PolicyKF runs one forward pass per step at fixed cost. For MSE alone, the posterior mean sets the population lower bound for the same prior and information set (supplementary Proposition~{4}); PolicyKF's excess MSE sums the approximation gap (KF-plus-bounded-action form and finite capacity) and within-class excess MSE from finite data, optimization, and other loss terms, analogous to the amortization gap~\citep{cremer2018inference}. That prior is the weighted 15-family training distribution, which sets trade-offs under ambiguity (Section~\ref{sec:q3}).

\subsubsection{Training with perturbation samples}
The 15 families vary only noise—including measurement bias but no estimate perturbations (sudden estimate offsets at unchanged true states)—so a bias-only policy may absorb perturbations as bias and never recover (Section~\ref{sec:q3-prior}). Perturbation-sample training adds such events like random pushes on the plant, probabilistically injecting posterior position offsets (estimate perturbations) or abrupt measurement biases (bias steps) per trajectory. PolicyKF trains with estimate perturbation samples only (3\% per trajectory); two ablations add bias steps or omit all perturbation samples (Section~\ref{sec:q3-prior}).

\section{Experimental Setup}
\label{sec:setup}

Experiments test the Introduction's three concerns in turn (Table~\ref{tab:data}): Q1 (computation), whether a small policy covers all training families and where its per-step cost falls among VB filters (Section~\ref{sec:q1}); Q2 (generalization), whether one parameter set spans scenarios, noise mechanisms, and horizons (Section~\ref{sec:q2}); and Q3 (predictability and interpretability), whether evidence, training distribution, and actuators predict behavior (Section~\ref{sec:q3}). All three use the linear four-state model shared by representative cited works~\citep{huang2017rstkf,huang2019kld,huang2021similarity,huang2022morkf} for direct comparison. Linearity isolates noise handling and enables a finite-lookback Gaussian-sum approximation for R-gen (known generator parameters, Section~\ref{sec:setup-baselines}).

\subsection{Comparison Protocols}
\label{sec:setup-principles}

\subsubsection{Parameters}
Comparisons follow three settings. First, one parameter set each: PolicyKF and each baseline cover all scenarios with one setting, baselines using published defaults or parameters tuned on one benchmark or across the 15 training-prior families (15-family tuning, supplementary Section~{S2.5d}). Second, only baselines tune per scenario. Third, both adapt per scenario, with PolicyKF also fine-tuned. Benchmark VB tuning (TPE, up to 600 trials) and PolicyKF fine-tuning share tuning sets, then freeze parameters. Equal-horizon runs of one scenario, family, or condition form an evaluation unit (unit; Table~\ref{tab:data}), and pairing PolicyKF with one baseline configuration on one unit forms a comparison. Each method runs once on the evaluation set. Per-comparison summaries retain all comparisons (non-finite as infinity); per-unit summaries include only the configurations among the 54 frozen ones (Section~\ref{sec:setup-baselines}) with finite results on that unit—called qualifying configurations—taking their minimum and median ARMSE (supplementary Sections~{S2.4} and~{S2.5}). Retrospective minimum selection favors baselines. Benchmarks also report the best per-scenario tuned VB among filters published with each scenario.

\subsubsection{Cost}
All filters are reimplemented uniformly in C99, preserving VB iteration limits, thresholds, and failure handling and timing actual iterations. The three PolicyKF model sizes and default baselines run interleaved in one single-threaded batch over the 15 families (\texttt{gcc -O2}, AMD Threadripper 7970X), averaged per step (supplementary Section~{S3.1a}). Iterative costs depend on parameters: tuning often cuts iteration limits, and on six of eight scenarios tuned NUV-OIKF and MCKF match the nominal KF numerically. Table~\ref{tab:cost} thus separates published defaults (20 distinct recursions) from scenario-tuned parameters, timed separately under the same protocol.

\subsubsection{Evaluation}
We measure position ARMSE (time-averaged cross-trajectory RMSE), reported covariance NEES, divergence counts, and recovery time after estimate perturbations. We also report position MSE and trajectory RMSE quantiles. Divergence means nonfinite states or position RMSE above 100\,m over the last 50 steps. Averages retain divergent runs, assigning infinite error to nonfinite runs. On identical measurements, PolicyKF wins if its seed-mean position ARMSE is lower. We assess significance by paired trajectory bootstrap and report means and ranges over five training seeds per size.

\subsection{Datasets}
\label{sec:setup-data}

\subsubsection{Benchmark scenarios}
Benchmarks B1--B8 (Table~\ref{tab:data}; supplementary Table~{S3}) comprise all runnable scenarios in the collected authors' code published with VB or statistical-similarity filters, using a four-state constant-velocity model with 2-D linear measurements, and dominated by Gaussian-mixture outliers. Each keeps the authors' code and parameters to test direct transfer of one parameter set. Every main mechanism in B1--B7 has a training-family counterpart; F8 uses skewed noise only for sporadic measurement outliers, whereas B8 draws skewed measurement noise every step (mean +1.9\,m).

\subsubsection{Unseen combinations, out-of-family and composite noise}
Two sets progressively depart from the training prior. The temporal structure set tests generalization among familiar mechanisms (contamination, colored noise, scale changes) by varying only timing and combinations. The out-of-family set varies noise shape, correlation, dynamics, or measurement model beyond the training families, with ghost multipath as a boundary case (supplementary Section~{S2.1}).

The composite noise set combines multiple mechanisms per trajectory to test one parameter set against all at once. The first five conditions combine 2 to 3 mechanisms sequentially or simultaneously; the last three randomly draw 4 to 6 per trajectory for random sequencing, continuous superposition, or random switching (at most 4 active). Three mechanism libraries are used: S (8 training-family mechanisms), A (plus 5 out-of-family mechanisms), and O (8 out-of-family mechanisms only; supplementary Section~{S2.2}).

\subsubsection{Long runs, perturbation recovery, and bias steps}
We test stability far beyond the training horizon on four training prior families. Perturbation-recovery tests inject midrun true-state shocks or estimate perturbations under nominal or contaminated noise. Bias steps introduce persistent 50 or 200\,m measurement biases at a fixed time. The 15 training prior families include measurement biases up to $5\sigma_R$ (50\,m). Only perturbation samples (Section~\ref{sec:method-training}) introduce estimate perturbations during training. To test whether the policy distinguishes the two, we assess recovery within 100 steps against unperturbed runs sharing random draws and score post-step position error (supplementary Section~{S2.6}).

\subsection{Baselines and Model Sizes}
\label{sec:setup-baselines}

\subsubsection{Baselines requiring no noise-family information}
Four baseline classes need no noise-family knowledge. First, nominal KF and Huber-KF~\citep{huber1964,karlgaard2007huber}. Second, 18 published VB and statistical-similarity filters~\citep{huang2017rstkf,huang2018novel,huang2019gsm,huang2019kld,bai2021htm,huang2021similarity,huang2022morkf,bai2022aorse,zhu2022swrkf} (hereafter VB filters), reporting best default and tuned results separately per scenario (supplementary Section~{S2.5}). Third, NUV-OIKF~\citep{truzman2023oikf} and MCKF~\citep{chen2017mckf}, tuned only in iteration count or kernel width (supplementary Section~{S2.5c}), with the better noted in supplementary Table~{S5}. All evaluation sets share published defaults and eight-benchmark tunings of these three classes (54 configurations; supplementary Section~{S3.1}). Fourth, KalmanNet~\citep{revach2022kalmannet}, Adaptive KalmanNet~\citep{ni2024adaptivekalmannet}, Recursive KalmanNet~\citep{mortada2025rkn}, and closed-form WoLF~\citep{duran2024wolf}; the three learned baselines keep their authors' input encodings and share our training prior and 6400-update limit (supplementary Section~{S2.5e}).

\subsubsection{Bayes references}
Bayes references provide accuracy benchmarks using noise-family knowledge. All three are generalized pseudo-Bayesian (GPB) Gaussian-sum filters~\citep{barshalom2001} retaining component combinations over the last $\ell$ steps and merging earlier ones, using the same causal measurements as PolicyKF. They are ordered by increasing noise knowledge (R for reference). GPB2 and R-prior assume our training prior's stationary i.i.d.\ Gaussian-mixture subclass,
\begin{equation}
\bm v_k\sim(1-p)\,\mathcal N(\bm 0,\bm R_0)+p\,\mathcal N(\bm 0,\kappa\bm R_0),
\label{eq:mix}
\end{equation}
and similarly for $\bm w_k$ with $\bm Q_0$ (contamination rate $p$, variance multiplier $\kappa$). GPB2 uses $\ell=1$ and a $3\times3$ grid over $(p,\kappa)$, needing only this family specified in advance. R-prior uses a $5\times5$ grid with $\ell=4$ ($\ell=3$ on B5) and knows the subclass's training prior. R-gen knows each generator's parameters (supplementary Section~{S1.6}).

\subsubsection{Model sizes}
To study accuracy vs.\ size, we train models with $H\in\{16,32,64,256\}$ and $L\in\{1,2,4\}$ (Sections~\ref{sec:method-policy} and~\ref{sec:method-training}), plus W64-L4-plain (no residuals or layer normalization). The three PolicyKF model sizes W16-L2, W32-L2, and W64-L2 train with perturbation samples (5 seeds each); other sizes and W64-L4-plain train without them (two seeds each). Section~\ref{sec:q3} attribution and ablations add the three sizes without perturbation samples, models retrained without $b$ (two seeds each, supplementary Table~{S10}), and a W64-L4 ablation with bias-step samples. Each run takes 6400 updates (batch size 2048) on one GPU: wall time (excluding evaluation) is 0.85--0.96\,h on RTX 4090/5090 and 1.4\,h on RTX 3090, varying little across the three sizes. Per-step inference MACs come from C counts including KF and features.

\section{Results}
\label{sec:results}

\subsection{Computation}
\label{sec:q1}

We test coverage of all 15 training families with one parameter set, report per-step multiply-accumulates and runtime, examine accuracy versus cost, and explain why small models suffice.

\subsubsection{Coverage and per-step cost}
\begin{figure}[!t]
\centering
\includegraphics[width=\columnwidth]{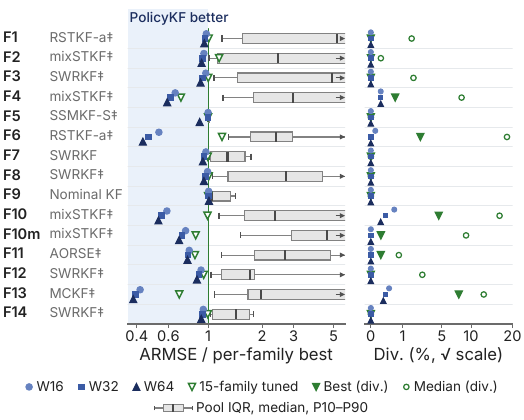}
\caption{Position ARMSE and divergence on 15 training families. Left: normalized by the per-family best of 54 configurations ($^{\ddagger}$: benchmark tuning). Boxes show qualifying configurations' IQR, center lines median, whiskers 10th--90th percentiles, right arrows $>5.8$; open inverted triangles mark best 15-family-tuned baseline. Right: divergence rates of per-family best, 54-configuration median, and three PolicyKF model sizes (square-root scale). PolicyKF averages five seeds.}
\label{fig:prior}
\end{figure}

PolicyKF beats the per-family median of 54 configurations on all 15 training families and the per-family best on 14, trailing slightly only on clean noise (Fig.~\ref{fig:prior}, supplementary Section~{S3.1}). Across all 15 families, each seed at each size incurs at most 12 divergences vs.\ at least 173 for any single baseline configuration (supplementary Table~{S4}). Per-step multiply-accumulates (MACs, matrix operations only) depend only on width and depth (closed form in supplementary Section~{S3.1a}) and match instrumented C counts for all three sizes. Per step, the three sizes run faster than 14, 4, and 0 of 20 default VB recursions, on the same order of magnitude as the timed VB recursions (Table~\ref{tab:cost}); R-prior is two to four orders of magnitude slower. Fig.~\ref{fig:ladder}(b) relates accuracy to runtime.

\begin{table}[!t]
\centering
\caption{Per-step computational cost of each method}
\label{tab:cost}
\scriptsize
\setlength{\tabcolsep}{3pt}
\begin{notetabular*}{\columnwidth}{@{\extracolsep{\fill}}lrr@{}}
\toprule
Method & MAC/step & Time/step ($\mu$s)\\
\midrule
Nominal KF & \TD{tab-cost}{c01}\\
NUV-OIKF / MCKF, tuned & \TD{tab-cost}{c02}\\
NUV-OIKF / MCKF, default & \TD{tab-cost}{c03}\\
Default VB, 6 faster than W16-L2 & \TD{tab-cost}{c04}\\
Default VB, remaining 14 & \TD{tab-cost}{c05}\\
VB, tuned (18) & \TD{tab-cost}{c05b}\\
PolicyKF W16-L2 & \TD{tab-cost}{c06}\\
PolicyKF W32-L2 & \TD{tab-cost}{c07}\\
PolicyKF W64-L2 & \TD{tab-cost}{c08}\\
GPB2 (ref.) & \TD{tab-cost}{c09}\\
R-prior (ref.) & \TD{tab-cost}{c10}\\
\bottomrule
\end{notetabular*}
\tabnote{C99, FP64, \texttt{gcc -O2}, single thread, 15-family median (Section~{S3.1a}). Tuned VB ran separately under the same protocol. Bayes references span four benchmarks.}
\end{table}

\subsubsection{Accuracy versus cost}
\begin{figure*}[!t]
\centering
\includegraphics[width=\textwidth]{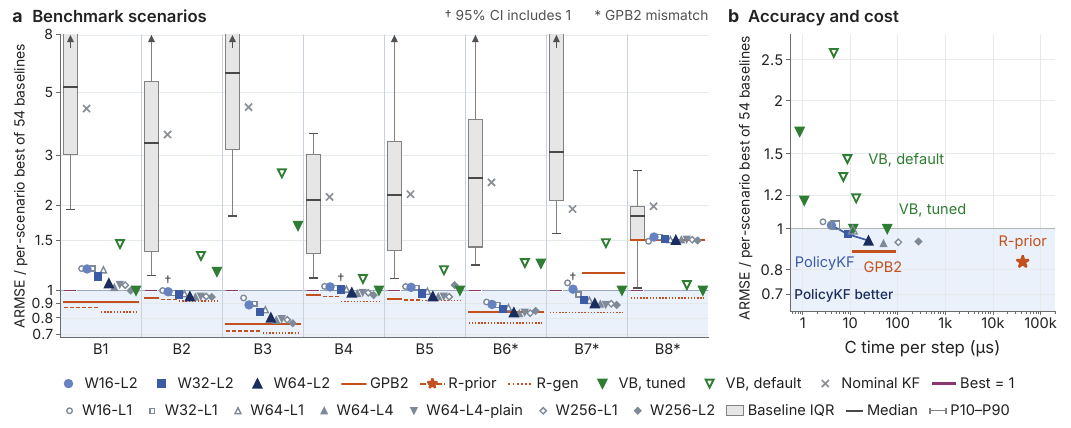}
\caption{Model size, accuracy, and cost, normalized by the per-scenario lowest ARMSE among 54 configurations. Blue: five-seed means for the three PolicyKF model sizes; other PolicyKF variants: two-seed means (W64-L4-plain omits residuals and layer normalization). (a)~Magenta dashes: per-scenario best; boxes: qualifying configurations' IQR; lines: median; whiskers: 10th--90th percentiles; arrows: $>8$. $\dagger$: 95\% interval contains 1; *: GPB2 mismatch and undefined R-prior (supplementary Table~{S5}). (b)~Green inverted triangles: per-scenario VB (open: defaults; filled: best tuned). Other points: geometric means over B1, B2, B3, B5 (excluding B5 for R-prior); bars span per-step runtimes (supplementary Section~{S3.1a}).}
\label{fig:ladder}
\end{figure*}

Even the smallest W16-L1 beats the per-scenario median of 54 configurations on all eight benchmarks and the per-scenario best on three; W64-L2 reaches six wins (Fig.~\ref{fig:ladder}). With two layers, widening from 16 to 32 and 64 lowers ARMSE monotonically on all eight scenarios. W32-L2 and W64-L1 show a depth--width trade-off: W32-L2 uses 0.68$\times$ the MACs yet wins six of eight scenarios.

Against the Bayes references where defined (Section~\ref{sec:setup-baselines}, supplementary Table~{S5}), no size beats R-prior or R-gen; on four of five GPB2-matched benchmarks, W64-L2 lies between the per-scenario best and the more accurate GPB2, with the gap narrowing as width grows. On the 15 training-prior families without R-prior, W32-L2 closely matches a label-free multiple-model bank~\citep{policykf2026ext} on most families and beats it under superimposed mechanisms (supplementary Section~{S3.2a}).

\subsubsection{Why small models suffice}
PolicyKF matches or beats iterative VB filters at comparable cost primarily because training amortizes inference offline (Section~\ref{sec:method-supervision}) and the analytic KF handles fusion, so the network needs only to output bounded actions. Switching to gain learning degrades every scenario (Section~\ref{sec:q3-ablation}), and learned filters with far more parameters also trail all three sizes on all eight benchmark scenarios (supplementary Section~{S3.1b}).

\subsection{Generalization}
\label{sec:q2}

Section~\ref{sec:q1}'s breadth comes from data: any simulatable noise mechanism can enter the training prior. Generalization tests one parameter set beyond that prior. We compare baselines under Section~\ref{sec:setup-principles}'s three settings—frozen transfer (one set each), retrospective per-scenario best (baselines tuned), and fine-tuning (both adapted)—then test unseen combinations, out-of-family noise, and long horizons.

\subsubsection{One parameter set across scenarios}
Against 10 baselines tuned on the 15 families (eight best per-scenario tuned VB filters, NUV-OIKF, MCKF), PolicyKF wins 78--79 of 80 benchmark and 145--147 of 150 family comparisons (Table~\ref{tab:transfer}, 15-family tuning markers in Fig.~\ref{fig:prior}, supplementary Section~{S2.5d}). Transferring default or source-tuned parameters of 18 published VB filters unchanged to the other seven benchmarks and 15 families (126 benchmark and 270 family comparisons each; supplementary Section~{S3.3a}), PolicyKF wins nearly all comparisons, trailing only on clean noise and a few benchmark comparisons; normalized by the lowest per-scenario ARMSE of 54 configurations, PolicyKF's median ratio is near 1 while both transfers exceed 2.

The final group of Table~\ref{tab:transfer} compares learned and closed-form baselines: three KalmanNet variants trained with the same training prior and 6400-update budget limit, plus closed-form WoLF with scenario-tuned thresholds. As shown in the last row, W32-L2 beats all four on all 8 benchmark, 20 temporal structure, and 24 out-of-family units, with all benchmark wins significant (supplementary Table~{S7}).

\subsubsection{Per-scenario best selection and fine-tuning}
Without fine-tuning, W32-L2 and W64-L2 beat the per-scenario best of 54 configurations on 5 and 6 of 8 scenarios, and all three sizes beat the median on all 8 (Fig.~\ref{fig:ladder}); all 6 W64-L2 wins are significant (paired bootstrap, supplementary Table~{S5}), and accuracy rises with cost (Table~\ref{tab:cost}). W64-L2 trails only on B1 and B8: B1's outliers lie inside the training prior and fine-tuning closes the gap (next paragraph), whereas B8's per-step skewed measurement mixture (mean about +1.9\,m) lies outside the prior and its dedicated GSM-type VB filter approaches R-gen (supplementary Section~{S3.2a}). PolicyKF never diverges across all eight scenarios; the per-scenario best diverges once (B3), nominal KF 32, 1, and 103 times (B1--B3).

After scenario-specific fine-tuning on the VB tuning sets, all three PolicyKF model sizes significantly beat the best per-scenario tuned VB on all eight benchmarks, including B1 and B8 (supplementary Section~{S3.3c}).

\begin{table}[!t]
\centering
\caption{PolicyKF cross-scenario comparison wins, unit wins, and normalized ARMSE}
\label{tab:opensource}\label{tab:transfer}
\scriptsize
\setlength{\tabcolsep}{2pt}
\begin{notetabular}{@{}lccc@{}}
\toprule
\emph{Model-based transfer} & Bench. & 15 fam. & Norm. ARMSE $\downarrow$\\
\midrule
\quad Published defaults (18 VB) & 125--126/126 & 267--269/270 & 3.09\\
\quad Source-tuned (18 VB) & 122--124/126 & 266--267/270 & 2.07\\
\quad 15-family-tuned (10 base.) & \TD{tab-transfer}{pt}\\
\quad PolicyKF & -- & -- & 1.02/0.97/0.95\\
\midrule
\emph{Per-unit comparison} & Bench. (8) & Temporal (20) & Outside (24)\\
\midrule
\quad Beats per-unit best & 3/5/6 & 12/13/13 & 10/11/11\\
\quad Beats median & 8/8/8 & 20/20/20 & 24/24/23\\
\midrule
\multicolumn{4}{@{}l}{\emph{Learned filters and closed-form baseline}}\\
\midrule
\quad KalmanNet & \TD{tab-transfer}{n01}\\
\quad Adaptive KalmanNet & \TD{tab-transfer}{n05}\\
\quad Recursive KalmanNet & \TD{tab-transfer}{n03}\\
\quad WoLF (threshold per scenario) & \TD{tab-transfer}{n04}\\
\quad W32-L2 vs.\ each above & \TD{tab-transfer}{w32}\\
\bottomrule
\end{notetabular}
\tabnote{First three rows: PolicyKF comparison wins/totals by parameter source. Last two groups: unit wins (second group vs.\ per-unit best or median of 54 configurations). PolicyKF wins by lower five-seed mean ARMSE. Ranges: min--max over three sizes; triples: widths 16, 32, 64. Transfer keeps all comparisons (non-finite as $\infty$); per-unit stats use finite-result configurations only. Norm.\ ARMSE divides by the target's lowest ARMSE among 54 configurations (median over 126 comparisons for transfers, 8 scenarios for PolicyKF).}
\end{table}

\subsubsection{Unseen combinations within the training prior and beyond}
\begin{figure*}[!t]
\centering
\includegraphics[width=\textwidth]{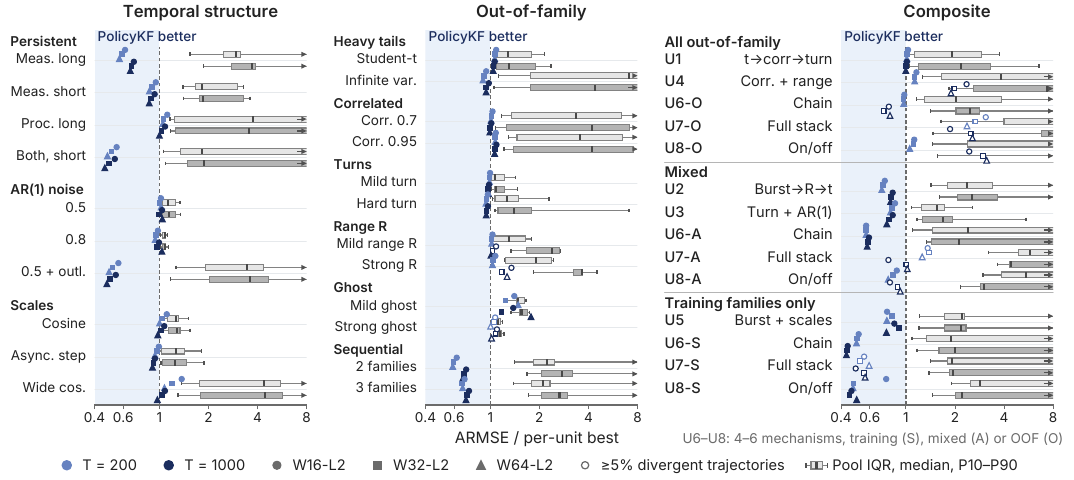}
\caption{ARMSE ratios on temporal structure set (left), out-of-family set (center), and composite noise set (right). PolicyKF beats the per-unit best on most composite units, trailing mainly on U4 (correlated contamination + range-dependent $R$) and all-OOF U7-O, U8-O. Dashed line: per-unit best of 54 configurations (ratio 1). Light/dark boxes: $T=200$/$1000$ qualifying configurations' IQR, median, 10th--90th whiskers, arrows $>8$. Points average five seeds. Right: U6--U8 draw 4--6 mechanisms per run from library S (training), A (+OOF), or O (OOF only). Long/short bursts average 20/5 steps.}
\label{fig:heatmap}
\end{figure*}

PolicyKF beats the median of 54 configurations on all 20 temporal structure set units and the per-unit best on most (Fig.~\ref{fig:heatmap}, supplementary Table~{S8}), notably on persistent measurement or joint contamination, AR noise with outliers, and asynchronous steps, while trailing on long process bursts, AR(1) coefficient 0.5, and both cosine scales (ratio $\le1.37$). On the out-of-family set, it leads on coordinated turns and infinite-variance Student-$t$ noise; W32-L2 beats the median on all 24 units with geometric-mean ratio about 0.96 vs.\ best.

Baselines lead where VB assumptions hold (finite-variance Student-$t$ measurements with 3 degrees of freedom, strong correlation, and range-dependent $R$) and on weak multipath ghosts. Ghosts shift measurements for an interval, potentially creating multimodal posteriors beyond a single Gaussian KF. This explains the weak-ghost deficit and why all methods fail on strong ghosts (300\,m offset for 20 steps) despite larger networks (supplementary Section~{S3.4}). A multiple-hypothesis or Gaussian-sum structure could address this KF boundary.

\subsubsection{Unseen multi-mechanism combinations}
\label{sec:q2-composite}
On most multi-mechanism combinations, one PolicyKF parameter set beats the retrospective per-unit best baseline. The three sizes significantly beat that best on 16--18 of 28 composite noise set units and the 54-configuration median on all units, winning even more vs.\ default VB and GPB2 (Fig.~\ref{fig:heatmap}, right; supplementary Table~{S8}). Per-unit bests span 12 configurations unpickable beforehand. Deficits concentrate in two classes: first, correlated contamination plus range-dependent $R$—U4 superposes both throughout (best: sliding-window full-$\bm R$ SWRKF), and library-A runs drawing both also trail on long U7-A (supplementary Table~{S9}); second, all-OOF library-O U7-O and U8-O, where Student-$t$ RSTKF wins three of four units. Per-channel $\bm R$ scaling omits cross-channel correlation, and library-O mechanisms are unseen; as on VB-matched OOF rows, matching VB models win, marking PolicyKF's applicability boundary. In the simpler special case of out-of-family sequential switching (seen mechanisms in sequence), PolicyKF cuts ARMSE by roughly one-third on all 4 units without diverging (Fig.~\ref{fig:heatmap}, center).

\subsubsection{Runs far beyond training length}
Trained for 400 steps, PolicyKF remains stable through $10^5$ steps on measurement outliers, process outliers, switching contamination rates, and persistent bursts. Across three sizes, ARMSE ratios at $10^5$ versus $10^4$ steps span 0.98--1.05. A model trained on raw measurement differences drifts on process outliers at $T=10^5$. Substituting \eqref{eq:dzc} at inference alone eliminates drift and divergence (supplementary Section~{S3.4b}), supporting input stationarity for long runs.

\subsubsection{Within and beyond training coverage}
\label{sec:q2-cover}
KF updates are defined for any input. Network inference depends on training coverage (Section~\ref{sec:method-supervision}). Within coverage, gains come from matching the training prior to the generator class and from amortized inference. Beyond coverage, three factors matter. First, dimensionless stationary inputs map global scaling and longer runs to familiar settings. A common unit conversion preserves inputs and actions (supplementary Proposition~{3}), and runs remain stable through $10^5$ steps. KalmanNet's sample-normalized differences hurt accuracy substantially, but nominal scaling closes most of the gap (Table~\ref{tab:ablation}). Second, the KF structure ensures deterministic updates and bounded actions for any input. Learning gains directly degrades all 8 benchmarks (Table~\ref{tab:ablation}). Third, near training coverage the network interpolates unseen combinations, as on the temporal structure set and under composite noise with unfamiliar mechanisms (Section~\ref{sec:q2-composite}). Divergence rates rise with the fraction of steps whose policy inputs fall outside coverage (rank correlation 0.77, supplementary Section~{S3.4a}).

\subsection{Predictability and Interpretability}
\label{sec:q3}

We ask whether evidence, training distribution, and actuator structure predict and explain behavior. We examine measurement weights under clear evidence, attribution under ambiguity, actuator ablations, and interpretability.

\subsubsection{Measurement weights under clear evidence}
\label{sec:q3-gate}
\begin{figure*}[!t]
\centering
\includegraphics[width=\textwidth]{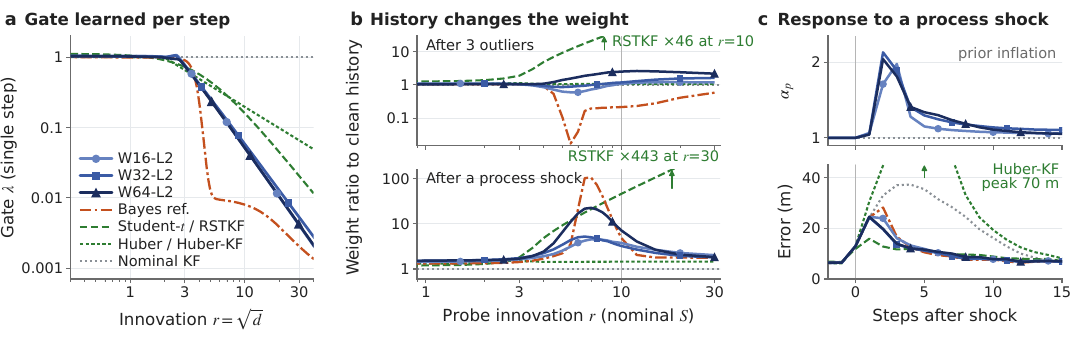}
\caption{Learned behavior. (a)~Effective gate $\lambda(r)$ (five-seed mean) and best-fit Student-$t$ and Huber weights. We normalize $r=\sqrt{d_k}$ by the current innovation covariance (Table~\ref{tab:feat}). (b)~Closed-loop effective weight after three consecutive measurement outliers (top) or one process shock (bottom). The correction for a probe with innovation $r$ is relative to the nominal KF and normalized to 1 for a clean history (supplementary Section~{S3.5a}). Here $r$ uses the nominal KF's steady-state innovation covariance. (c)~Median $\alpha_p$ and position error after one $\kappa=1000$ process shock. Bayes references use the single-step weight marginalized over the training prior's measurement-outlier family in (a) and GPB2 in (b) and (c). Classical methods use defaults.}
\label{fig:influence}
\end{figure*}

We fit the policy's measurement weight $\lambda$ as a function of normalized innovation $r$ ($r^2=d_k$), the effective gate. Gates for all three sizes nearly coincide (Fig.~\ref{fig:influence}(a)). Beyond the knee they fall faster than best-fit Student-$t$ and Huber weights, treating ordinary measurements like the nominal KF and nearly rejecting extreme innovations. Our single-step Bayes reference marginalizes over the measurement-outlier family of the training prior. The gate approaches this reference more closely than classical Huber and Student-$t$ KF weights with either standard or best-fit parameters, both in the half-weight point ($r$ where $\lambda$ reaches 0.5) and in weights at large innovations. Its transition is more gradual (supplementary Section~{S3.5}).

Despite similar single-step weights to the Bayes reference, two closed-loop history effects stand out. After three consecutive measurement outliers, GPB2 downweights large innovations while PolicyKF raises weights for $r$ above about 8 (Fig.~\ref{fig:influence}(b), top). A measurement outlier and a process shock are indistinguishable at onset. PolicyKF separates them from the next step. After a shock, $\alpha_p$ briefly rises (Fig.~\ref{fig:influence}(c)), giving shock-compatible innovations the highest weight. Weights fall for larger innovations the shock cannot explain (Fig.~\ref{fig:influence}(b), bottom).

\subsubsection{Attribution under ambiguous evidence}
\label{sec:q3-prior}
In perturbation-recovery tests, the policy uses its training distribution to resolve ambiguity between two explanations. The nominal KF, R-prior, and VB filters recover. Where defined, GPB2 recovers from true-state shocks in a few steps. Without perturbation-sample training, W16-L2 and single-layer models up to width 64 recover, but larger models (e.g., W64-L2 and W256-L1) sometimes fail to recover from a 50\,m estimate perturbation in the clean background (supplementary Section~{S3.5b}).

Recovery from an estimate perturbation hinges on attributing a persistent residual. On unrecovered 50\,m runs of W64-L2 without perturbation samples, 66\%--78\% of the perturbation is absorbed as sensor bias 100 steps later (supplementary Fig.~{S3}). With one absolute position sensor, measurements fix only $\bm p+\bm\beta$, so at steady state no estimator separates a perturbed estimate from sensor bias; attribution must come from priors. Our nominal KF, GPB references, and VB baselines omit bias ($\bm\beta\equiv0$), forcing persistent residuals into state error, while PolicyKF follows its training event mix. Because the training prior has biases but no estimate perturbations, W64-L2 and larger models attribute post-convergence residuals to bias, whereas W16-L2 and W32-L2 barely use $b$.

Only onset separates an estimate perturbation from true bias: abrupt bias spikes the compensated difference, whereas a perturbation does not. Adding estimate perturbation samples markedly reduces unrecovered runs: for W64-L2 after a 50\,m perturbation under clean noise, failures drop from 43--52 to 1--4 with little change in benchmark accuracy or large-bias-step error (supplementary Table~{S10}). Adding bias-step samples too (W64-L4 ablation only) enables large-bias tracking at the cost of higher errors on some benchmarks and one seed's long-run error~\citep{policykf2026ext}. PolicyKF's attribution along the unobservable direction thus varies with training data and can be modified and tested.

\begin{table}[!t]
\centering
\caption{Structural ablations}
\label{tab:ablation}
\scriptsize
\setlength{\tabcolsep}{2pt}
\begin{notetabular*}{\columnwidth}{@{\extracolsep{\fill}}lll>{\raggedright\arraybackslash}p{2.7cm}@{}}
\toprule
Ablation & Change & Accuracy & Other main results\\
\midrule
\multicolumn{4}{@{}l}{\emph{Retrained W32-L2, five seeds, eight-scenario mean ARMSE}}\\
Full model & -- & 12.18\,m & ANEES/2 $\le$ 2.72\\
KalmanNet & sample norm. & +63.2\% & all 8 scenarios worse\\
\quad + nominal & nominal scale & +3.1\% & recovers 95.2\% of the gap above\\
Learned gain & direct, no $\bm\gamma$ & +6.4\% & all 8 worse, ANEES/2 $\le$ 22.5\\
\midrule
\multicolumn{4}{@{}l}{\emph{Three sizes retrained, two seeds, no perturbation samples, eight-scenario ARMSE}}\\
No $b$ & no bias action & $[-2.9, +4.5]$\% & W64-L2, 50\,m bias step: 35.4--37.4\,$\to$\,50.3\,m\\
\midrule
\multicolumn{4}{@{}l}{\emph{Identity at inference, three sizes, five seeds, benchmark $\rho$, 15 families at right}}\\
No $\lambda$ & $\lambda\equiv1$ & $[-0.24, -0.16]$ & $[-0.24, -0.20]$\\
Gate only & others identity & $[-1.35, -1.10]$ & $[-2.75, -2.26]$\\
\bottomrule
\end{notetabular*}
\tabnote{Accuracy is relative to the full model (same width with $b$ for the $b$ ablation). Notes to supplementary Tables~{S11} and~{S10} explain brackets, ``worse,'' and ANEES/2. For ARMSE, $\rho$ is the median of $(\mathrm{KF}-X)/(\mathrm{KF}-\text{full})$ across units. Where the full model beats the nominal KF (all benchmarks and all 15 families except nominal Gaussian), 1 retains all gains, 0 matches the nominal KF, and negative values indicate losses (supplementary Fig.~{S4}).}
\end{table}

\subsubsection{Actuator ablations}
\label{sec:q3-ablation}
Three ablations (Table~\ref{tab:ablation}) trace accuracy to jointly learned bounded actions rather than direct gain learning. First, learning gains directly as in KalmanNet-like methods without covariance calibration $\bm\gamma$ degrades all 8 scenarios (ANEES/2 up to 22.5); since $\bm\gamma$ enters only~\eqref{eq:rep}, gain learning causes the entire accuracy loss. Second, decodable information needs an actuator to affect estimates: after retraining W64-L2 without $b$, bias stays decodable (Section~\ref{sec:q3-interp}), yet 50\,m bias-step position error rises from 35.4--37.4\,m to 50.3\,m, and perturbations are no longer mistaken for bias (Section~\ref{sec:q3-prior}). Third, splitting jointly learned actuators hurts accuracy sharply: removing $\lambda$ or keeping only the effective gate at inference yields negative median retention on benchmarks and 15 families, underperforming nominal KF on 7 and 5 of 8 benchmarks. Without $\lambda$, remaining actions still assume active $\lambda$; the gate alone fares worse (especially on 15 families) by nearly rejecting large innovations (Fig.~\ref{fig:influence}(a)), so without $\alpha$ inflating prior covariance after shocks or perturbations (Fig.~\ref{fig:influence}(c)), rejection persists and errors never recover.

\subsubsection{Action, mechanism, and representation interpretability}
\label{sec:q3-interp}
The actions are interpretable because every step is a KF update with ``$\bm R$ scaled by $1/\lambda$ and $\Pm^-$ inflated by $\alpha$,'' so reading the actions tells what each step did. Actions are equivalent decision quantities, not noise identification (e.g., $\alpha$ in the shock response is not a shock probability). The mechanism is interpretable because anomalous behavior can be localized along action and input-statistic traces: estimate perturbations absorbed as bias (Section~\ref{sec:q3-prior}) show in the bias action, and long-horizon drift from raw differences (Section~\ref{sec:q2}) in the input statistics. The representation, the recurrent state, has no physical meaning in itself, but probes can read out the information it holds: for example, W64-L2 retrained without $b$ still encodes bias linearly in its hidden state ($R^2$ of 0.74--0.85; supplementary Table~{S10}). After an estimate perturbation, however, probes read only the error magnitude, not its direction ($R^2<0.09$ in all cases; supplementary Section~{S3.5d}), consistent with the indistinguishability in Section~\ref{sec:q3-prior}.

\section{Conclusion}
\label{sec:conclusion}

Inspired by legged locomotion control, PolicyKF frames robust Kalman filtering as policy learning: a policy maps innovation evidence to per-step robust-update quantities for an analytic KF. Its per-step runtime is on the same order of magnitude as the timed VB recursions; one parameter set covers diverse scenarios without per-scenario selection or tuning on most benchmarks, and fine-tuning on the VB tuning sets makes all three sizes beat the best per-scenario tuned VB on all eight benchmarks. It covers conditions between training regimes, extends via dimensionless inputs to common-unit rescaling of states, measurements, and noise, and via stationary inputs to longer runs; when multiple mechanisms combine within trajectories, one parameter set beats the retrospective best baseline on most combinations without per-case filter selection, while trailing dedicated VB filters on cross-channel correlated measurement noise and unmapped mechanisms outside the training prior. The KF still computes gains analytically; learned single-step weights for measurement outliers lie closer to the Bayes reference than classical robust KF weights, and trade-offs along the unobservable direction vary with the training distribution and can be altered via training data.

Kalman showed that estimation and control are dual, and learning has since reshaped control, but not filtering. PolicyKF shows that the two also share a closed-loop structure: the policy amortizes noise inference in training and only decides each step, whereas the Kalman filter, sensor and actuator design, and training prior still come from domain knowledge.

\textbf{Limitations and outlook.} Our conclusions come from simulations on a linear four-state model with isotropic nominal $\bm R_0$ and fixed sampling period. Changing state or measurement models requires rederiving input dimensions and retraining; mechanisms outside the training prior require broader coverage or out-of-distribution detection; per-channel $\bm R$ scaling cannot represent cross-channel correlated measurement noise; multiple-hypothesis structures could be explored for multimodal posteriors beyond a single Gaussian KF; and closed-loop stability evidence is currently empirical. Next, we will extend this framework to general higher-dimensional state estimation such as integrated navigation, test on real data, and seek stability guarantees via contractive recurrent models~\citep{miller2019stable}.

\bibliographystyle{IEEEtranN}
\bibliography{refs}

\end{document}


\bstctlcite{IEEEexample:BSTcontrol}

\begin{center}
{\large\bfseries Supplementary Material for\\ ``PolicyKF: Learning to Control a Kalman Filter''}\\[0.5em]
Taihong Yang, Junmiao Hu, Long Zhuang, Shede Liu, Bonan Jin, Liang Zhang, Yao Li, Tao Zhang, and Yiqing Yao
\end{center}

This supplementary material has three parts. Section~\ref{supp:sec-method} gives the method details and complete proofs, corresponding to Section~{III} of the main text; Section~\ref{supp:sec-setup} gives the evaluation protocol, corresponding to Section~{IV}; Section~\ref{supp:sec-impl} gives supplementary experiments and mechanism analyses, corresponding to Sections~{V} and~{\mbox  {V-C}}. Code is available at \codeurl.

\section{Method Principles: Sources of the Inputs and Actuators}
\label{supp:sec-method}
This section explains where the inputs (sensors) and outputs (actuators) of Section~{III} of the main text come from. Both are taken from existing methods: Sections~\ref{supp:sec-inputs} and~\ref{supp:sec-actuators} give, item by item, the source, the assumptions of the original work, the main steps by which it derives the item from the KF, and what the item adjusts in PolicyKF; Section~\ref{supp:sec-goal} states the aim of combining these methods; Section~\ref{supp:sec-theory} gives the properties these results have when applied to our structure, first two that follow classical derivations, then three derived in this work. Notation follows the main text: $m=2$, $n=4$, nominal model $\bm F,\bm H,\bm Q_0,\bm R_0=\sigma_R^2\bm I$; superscripts $-$ and $+$ denote pre- and post-update quantities, and tildes denote action-adjusted quantities.

\subsection{Input Features}
\label{supp:sec-inputs}

This subsection gives the term-by-term computation of the 23 inputs in Table~{I} of the main text. The computation relies on two scale constants: the nominal measurement noise $\bm R_0=\sigma_R^2\bm I$ and the effective prior-covariance reference $\Pm_{\mathrm{ref,eff}}=\sigma_R^2\diag(100,100,1,1)$, which sets the reference standard deviation to $10\sigma_R$ for position and $\sigma_R/\Delta t$ ($\Delta t=1$\,s) for velocity; it scales the training reference $\Pm_{\mathrm{ref,train}}=\diag(10^4,10^4,100,100)$ by $\sigma_R^2/\sigma_{R,\mathrm{train}}^2$ with $\sigma_{R,\mathrm{train}}=10$\,m (Eq.~\textup{(3)} of the main text). Below, $\log$, $\operatorname{asinh}$, vector division, and ratios of $\diag$ are evaluated elementwise. At the start of step $k$, before the current action is produced, the filter holds the following quantities:
\begin{suppitems}
\item[$\bullet$] the raw measurements $\bm z_k$ and $\bm z_{k-1}$, neither with bias subtracted;
\item[$\bullet$] the previous posterior $\xh^+_{k-1}$ and $\Pm^+_{k-1}$, produced at step $k-1$ by updating with $\bm z_{k-1}-\bm b_{k-1}$, $\tilde\Pm^-_{k-1}$, and $\bm R^{\mathrm{eff}}_{k-1}$ (the bias is subtracted from the measurement only and does not enter the state);
\item[$\bullet$] the previous executed action $(\bm\lambda^{\mathrm{act}},\bm\alpha,\bm b,\bm s)_{k-1}$, where $\bm b_{k-1}$ is the accumulated, clipped bias and $\bm s_{k-1}=(s_Q,s_R)_{k-1}$ contains the smoothed noise scales;
\item[$\bullet$] the evidence state $(e^{(50)},e^{(200)},f,n)_{k-1}$.
\end{suppitems}
At the initial step $k=1$, $\xh^+_0$ and $\Pm^+_0$ take their initial values, the previous action is set to the identity ($\bm\lambda^{\mathrm{act}}=\bm\alpha=\bm s=\bm 1$, $\bm b=\bm 0$), and the evidence state takes its nominal expectation $(m,m,0.01,0)$. From these quantities, the filter computes the following in sequence:
\begin{suppitems}
\item[(1)] Prediction: using the previous $s_Q$, before applying the current $\bm\alpha_k$, so $\Pm^-_k$ is the uninflated prior covariance,
\begin{equation*}
\xh^-_k=\bm F\xh^+_{k-1},\qquad \Pm^-_k=\bm F\Pm^+_{k-1}\bm F\T+s_{Q,k-1}\bm Q_0 .
\end{equation*}
\item[(2)] Pre-bias innovation: since the current $\bm b_k$ has not yet been produced, $\bm\nu^0_k=\bm z_k-\bm H\xh^-_k$.
\item[(3)] Feature innovation covariance: using the previous $s_R$ and excluding the current $\bm\lambda_k$,
\begin{equation*}
\bm S^{\mathrm{feat}}_k=\bm H\Pm^-_k\bm H\T+s_{R,k-1}\bm R_0 .
\end{equation*}
\item[(4)] Whitening: compute the Cholesky factorization $\bm S^{\mathrm{feat}}_k=\bm L_k\bm L_k\T$, where $\bm L_k$ is lower-triangular with positive diagonal, and solve by forward substitution for the whitened innovation $\bm\nu^{\mathrm w}_k=\bm L_k^{-1}\bm\nu^0_k$.
\item[(5)] NIS and exceedance indicator: $d_k=\|\bm\nu^{\mathrm w}_k\|^2$ and $o_k=\mathbb 1[d_k>\chi^2_{m,0.99}]$.
\item[(6)] Evidence-state update and encoding: using the current $d_k$ and $o_k$,
\begin{equation}
\begin{aligned}
e^{(\tau)}_k&=e^{(\tau)}_{k-1}+\frac{d_k-e^{(\tau)}_{k-1}}{\tau},\qquad \tau\in\{50,200\},\\
f_k&=f_{k-1}+\frac{o_k-f_{k-1}}{100},\\
n_k&=(1-o_k)(n_{k-1}+1),\\
\bm\phi^{\mathrm{ev}}_k&=\Bigl[\log\bigl(1+e^{(50)}_k\bigr),\ \log\bigl(1+e^{(200)}_k\bigr),\\
&\qquad\ f_k,\ \frac{\log(1+n_k)}{\log401}\Bigr].
\end{aligned}
\label{supp:eq-ev}
\end{equation}
\item[(7)] Previous posterior residual: using the raw $\bm z_{k-1}$ and the updated posterior $\xh^+_{k-1}$ from step $k-1$, $\bm\varepsilon_{k-1}=\bm z_{k-1}-\bm H\xh^+_{k-1}$.
\item[(8)] Compensated difference (Eq.~\textup{(4)} of the main text): $\Delta\bm z^{\mathrm c}_k=\bm\nu^0_k-\bm\varepsilon_{k-1}$, with $\Delta\bm z^{\mathrm c}_1=\bm 0$ at the first step because $\bm z_0$ is unavailable.
\item[(9)] Concatenation: stack the blocks vertically in order to form the 23-dimensional input,
\begin{equation}
\begin{aligned}
\bm\phi_k=\Bigl[\,&\operatorname{asinh}\bm\nu^{\mathrm w}_k;\ \log(1+d_k);\ \log\frac{\diag\bm S^{\mathrm{feat}}_k}{\diag\bm R_0};\\
&\log\frac{\diag\Pm^-_k}{\diag\Pm_{\mathrm{ref,eff}}};\ \log\bm\lambda^{\mathrm{act}}_{k-1};\ \log\bm\alpha_{k-1};\\
&\bm b_{k-1}/\sigma_R;\ \log\bm s_{k-1};\ \Delta\bm z^{\mathrm c}_k/\sigma_R;\ \bm\phi^{\mathrm{ev}}_k\,\Bigr].
\end{aligned}
\label{supp:eq-phi}
\end{equation}
The block dimensions are 2, 1, 2, 4, 2, 2, 2, 2, 2, and 4, totaling 23: entries 1--2 hold the whitened innovation, entry 3 holds the NIS, entries 4--5 hold the innovation covariance ratio, entries 6--9 hold the prior covariance ratio (two position entries followed by two velocity entries), entries 10--17 hold the previous action, entries 18--19 hold the compensated difference, and entries 20--23 hold the evidence statistics.
\end{suppitems}
Only after $\bm\phi_k$ enters the policy does the policy produce the current action $(\bm\lambda_k,\bm\alpha_k,\Delta\tilde{\bm b}_k,\tilde{\bm s}_k,\bm\gamma_k)$; the updated evidence state $(e^{(50)},e^{(200)},f,n)_k$ and the executed action then carry over to step $k+1$.

Consider a correctly specified linear Gaussian KF with identity actions and matched initialization. The filter model matches the data generator, and the initial estimation error has the assumed covariance. Equations~\eqref{supp:eq-nomdist} and~\eqref{supp:eq-ratio} give the whitened innovation and NIS distributions and component $i$ of the innovation covariance ratio,
\begin{gather}
\bm\nu^{\mathrm w}_k\sim\mathcal N(\bm 0,\bm I),\qquad d_k\sim\chi^2_m,\label{supp:eq-nomdist}\\
\log\frac{(\bm S^{\mathrm{feat}}_k)_{ii}}{(\bm R_0)_{ii}}=\log(s_{R,k-1}+a_i),\quad a_i=\frac{(\bm H\Pm^-_k\bm H\T)_{ii}}{(\bm R_0)_{ii}}.\label{supp:eq-ratio}
\end{gather}
Substituting $\bm\nu^0_k$ from step (2) and $\bm\varepsilon_{k-1}$ from step (7) into \textup{(4)} of the main text gives
\begin{equation}
\begin{aligned}
\Delta\bm z^{\mathrm c}_k&=\bigl(\bm z_k-\bm H\bm F\xh^+_{k-1}\bigr)-\bigl(\bm z_{k-1}-\bm H\xh^+_{k-1}\bigr)\\
&=(\bm z_k-\bm z_{k-1})-\bm H(\bm F-\bm I)\xh^+_{k-1}.
\end{aligned}
\label{supp:eq-dzc-sub}
\end{equation}
With measurement bias $\bm\beta_k$, write $\bm z_k=\bm H\bm x_k+\bm\beta_k+\bm v_k$ and substitute $\bm x_k=\bm F\bm x_{k-1}+\bm w_k$ to obtain
\begin{equation}
\begin{aligned}
\Delta\bm z^{\mathrm c}_k&=\bm H\bm w_k+\bm H(\bm F-\bm I)(\bm x_{k-1}-\xh^+_{k-1})\\
&\quad+(\bm\beta_k-\bm\beta_{k-1})+(\bm v_k-\bm v_{k-1}).
\end{aligned}
\label{supp:eq-dzc}
\end{equation}
The compensated difference cancels the explicit velocity term $\bm H(\bm F-\bm I)\bm x_{k-1}$ and constant bias. Four terms remain, namely process noise, previous estimation error, bias change, and differenced measurement noise. Under the matched KF and identity actions above, the difference is zero-mean Gaussian. A bias jump $\Delta\bm\beta$ at step $k$ produces a spike of $\Delta\bm\beta$ in $\Delta\bm z^{\mathrm c}$ only at that step, leaving $\bm\nu^0$ shifted thereafter. An isolated outlier $\bm o$ produces opposite spikes of $+\bm o$ and approximately $-\bm o$.

\paragraph{Sources of the input groups}
Every input group is a statistic already used by classical filters:
\begin{suppitems}
\item[$\bullet$] Whitened innovation and NIS. For a correct linear-Gaussian model, the KF innovation sequence is zero-mean white with covariance $\bm S$~\citep{kalman1960,mehra1971innovations}\citep[Eq.~(5.2.6-1)]{barshalom2001}, so the whitened innovation is $\mathcal N(\bm0,\bm I)$ and $d_k\sim\chi^2_m$ (Eq.~\eqref{supp:eq-nomdist}). Mehra detects model mismatch and faults by departures from whiteness~\citep{mehra1971innovations}, and innovation gating and outlier detection typically use a high quantile of $\chi^2_m$ as threshold, such as 95\% or 99\%~\citep{barshalom2001,chang2014mahalanobis}; we use $\chi^2_{m,0.99}$. Student-$t$/VB and Huber weights are likewise functions of squared standardized residuals (Section~\ref{supp:sec-actuators}).
\item[$\bullet$] Two covariance ratios. Innovation covariance matching equates the sample innovation covariance with its theoretical value $\bm H\Pm^-\bm H\T+\bm R$, giving $\hat{\bm R}=\hat{\bm C}_\nu-\bm H\Pm^-\bm H\T$~\citep{mehra1972approaches,mohamed1999adaptive}; strong-tracking fading factors inflate the propagated term in the predicted covariance~\citep{zhou1996strong}, and VB prior-side weights adjust the predicted covariance~\citep{huang2017rstkf}; both act on the predicted covariance. At equal $d_k$, the ratio of prediction to measurement uncertainty sets how much to down-weight; the velocity block does not enter $\bm S$ through $\bm H$ and is visible only in the prior-covariance ratio.
\item[$\bullet$] Previous executed action. Adaptive recursions carry their previous estimates, such as $\hat{\bm R}_{k-1}$ in Sage--Husa~\citep{sagehusa1969} and $\hat{\bm\beta}_{k-1}$ in bias filters~\citep{huang2020lspbias}; $\bm b$ and $\log\bm s$ accumulate step by step, and the policy needs their current values.
\item[$\bullet$] Compensated difference. It takes KalmanNet's observation-difference feature $\bm z_k-\bm z_{k-1}$~\citep{revach2022kalmannet} and subtracts the nominal predicted displacement, canceling the explicit velocity and constant bias terms (Eq.~\eqref{supp:eq-dzc}); two-stage bias filters likewise drive bias estimation from residuals~\citep{friedland1969bias}.
\item[$\bullet$] Evidence statistics. When $\bm S$ varies slowly, an EMA of $d_k$ approximates $\operatorname{tr}(\bm S^{-1}\hat{\bm C}_\nu)$, i.e., the trace of the sample innovation covariance $\hat{\bm C}_\nu$ weighted by $\bm S^{-1}$; the strong-tracking filter updates the matrix $\hat{\bm C}_\nu$ itself with a forgetting factor~\citep[Eq.~(32)]{zhou1996strong}, whereas the Sage--Husa estimate weights all steps equally~\citep{sagehusa1969} and sliding-window estimates use the last $N$ steps~\citep{myers1976adaptive,mohamed1999adaptive}. The exceedance frequency is an EMA of the exceedance indicator $o_k$, whereas time-averaged or fading-memory NIS tests average the values of $d_k$~\citep{barshalom2001}; the two are distinct statistics that both test filter consistency using innovations over a window. The steps since the last exceedance borrow the idea of change detection: CUSUM accumulates deviations to detect a change~\citep{page1954cusum}, and GLR further estimates the jump time and magnitude~\citep{willsky1976glr}; here we keep only how long ago the last anomaly occurred, without performing a likelihood test. Recursive and sliding-window estimators each choose a single forgetting factor or window length, whereas our EMA of $d_k$ uses two time constants of 50 and 200 steps to separate sporadic, persistent, and rate-switching contamination.
\end{suppitems}

\subsection{Actuators: Sources, Endpoints, and Guardrail}
\label{supp:sec-actuators}\label{supp:sec-policy}\label{supp:sec-guard}

This subsection supplements Sections~{\mbox  {III-C}} and~{\mbox  {III-D}} of the main text with the endpoint properties of the action heads, the bias and noise-scale actuators, the calibration of the reported covariance, and the inference-time guardrail.
\paragraph{Bounded action heads and endpoint properties}
The gating function in Section~{\mbox  {III-D}} of the main text,
\begin{gather*}
u(a)=(1-e^{-a})\sigma(a-5),\\
u(0)=0,\qquad u'(0)=\sigma(-5)>0,
\end{gather*}
is strictly increasing with open range $(-e^{-5},1)$. Hence
\begin{equation*}
\lambda\in(10^{-3},\bar\lambda),\qquad \bar\lambda=\exp(e^{-5}\ln 1000)\approx1.0476;
\end{equation*}
endpoints are approached only as $|\bm a|\to\infty$, keeping $\bm R^{\mathrm{eff}}$ finite and positive definite, while zero-initializing the final head layers ($a=0$ interior with nonzero gradient) recovers the nominal KF when the guardrail is inactive. Likewise $|\Delta\tilde b|<1$ and $\log\tilde s,\log\gamma\in(-3,3)$, whereas clamping $\bm\alpha$ at $u\le0$ makes $\alpha=1$ attainable and restricts $\bm\alpha$ to inflation; symmetric congruence $\tilde\Pm^-_k=\bm A_k^{1/2}\Pm^-_k\bm A_k^{1/2}$ preserves positive definiteness and nondecreasing marginal variances.

\paragraph{Measurement weights $\bm\lambda$}
$\bm\lambda$ divides measurement variance $i$ by $\lambda_i$. Two classes of robust filters motivate this action. Student-$t$/VB filters~\citep{piche2012recursive,huang2017rstkf} express Student-$t$ measurement noise as a Gamma scale mixture~\citep[Eq.~(29)]{huang2017rstkf}
\begin{equation}
p(\bm z\mid\bm x)=\int\mathcal N(\bm z;\bm H\bm x,\bm R/\xi)\,\mathcal G\bigl(\xi;\tfrac{\nu}{2},\tfrac{\nu}{2}\bigr)\,\mathrm d\xi .
\label{supp:eq-tmix}
\end{equation}
Under the mean-field approximation $q(\bm x)q(\xi)$ of Pich\'e et al.~\citep[Eqs.~(2)--(4)]{piche2012recursive}, fixing $q(\bm x)=\mathcal N(\xh^+,\Pm^+)$ gives
\begin{equation}
\begin{aligned}
q(\xi)&=\mathcal G\Bigl(\xi;\ \frac{\nu+m}{2},\ \frac{\nu+\bar d}{2}\Bigr),\\
\bar d&=(\bm z-\bm H\xh^+)\T\bm R^{-1}(\bm z-\bm H\xh^+)\\
&\quad+\operatorname{tr}(\bm H\Pm^+\bm H\T\bm R^{-1}),
\end{aligned}
\label{supp:eq-qxi}
\end{equation}
where $\bar d$ is the expected squared residual under $q(\bm x)$. Fixing $q(\xi)$ then gives $\log q(\bm x)$ corresponding to the KF posterior with measurement covariance $\bm R/w$,
\begin{equation}
w=E[\xi]=\frac{\nu+m}{\nu+\bar d}.
\label{supp:eq-tw}
\end{equation}
The original algorithm alternates these steps to convergence. RSTKF also estimates the prior scale matrix with an inverse-Wishart distribution and obtains the same measurement weight~\citep[Eqs.~(48), (56)]{huang2017rstkf}. Agamennoni et al.\ derive a similar VB update from an inverse-Wishart covariance mixture~\citep{agamennoni2012}. Roth et al.\ use approximations to keep each density in Student-$t$ form, yielding closed-form time and measurement updates without iteration; the scale parameter in the approximation can be chosen by moment matching or similar criteria~\citep{roth2013student}. The multiple-outlier robust KF uses a channelwise Student-$t$ statistical similarity function to obtain $w_i=(\nu+1)/(\nu+\bar d_i)$~\citep[Th.~1, Table~4]{huang2022morkf}. Huber filters~\citep{huber1964,durovic1999robust,karlgaard2007huber} combine prior and measurement in a linear regression $\bm y=\bm M\bm x+\bm\epsilon$ whitened by $\diag(\Pm^-,\bm R)$ and minimize $\sum_i\rho_{c_{\mathrm H}}(\epsilon_i)$. Each iteratively reweighted least squares (IRLS) step solves the normal equations
\begin{equation}
\bm M\T\bm\Psi\bm M\bm x=\bm M\T\bm\Psi\bm y,\qquad \bm\Psi=\diag\bigl(\min(1,c_{\mathrm H}/|\epsilon_i|)\bigr)
\label{supp:eq-irls}
\end{equation}
\citep[Eqs.~(27)--(36)]{karlgaard2007huber}. Karlgaard et al.\ use the matrix inversion lemma to split $\bm\Psi$ into prior and measurement blocks~\citep[Eqs.~(37)--(41)]{karlgaard2007huber}; it follows from this partitioning that when the prior block weight is the identity and only measurement rows are down-weighted, the normal-equation solution is the KF update with measurement covariance $\bm R^{1/2}\bm\Psi_z^{-1}\bm R^{\mathrm T/2}$. Both methods thus divide variance $i$ by $w_i$ before a KF update. PolicyKF implements this substep with $s_R=1$, $\bm\alpha=\bm1$, $\bm b=\bm0$, and $\lambda_i=w_i$. The policy supplies $\bm\lambda$ directly without iteration, within the range above. Each original iteration updates from the original predicted prior to avoid counting the same measurement repeatedly. One PolicyKF step corresponds to one such update at given weights. Converged weights yield the final result. Reproduction requires the same predicted prior, compatible variance structure (only diagonal measurement variances are down-weighted), and weights within the $\bm\lambda$ range $(10^{-3},\bar\lambda)$. Both methods can fall below $10^{-3}$ for large residuals. Huber weights never exceed 1. Student-$t$/VB weights exceed 1 for small residuals ($\bar d<m$), and values above $\bar\lambda\approx1.0476$ cannot be reproduced.

\paragraph{Prior-covariance inflation $\bm\alpha$}
$\bm\alpha$ enlarges prediction uncertainty through $\tilde\Pm^-=\bm A^{1/2}\Pm^-\bm A^{1/2}$ and comes from three classes of methods. Fading-memory filtering~\citep[Th.~2.2]{sorenson1971fading} multiplies the propagated covariance by a constant factor so that old data are forgotten exponentially. The strong tracking filter~\citep{zhou1991suboptimal,zhou1996strong} writes $\Pm^-_k=\bm\Lambda_k\bm F\Pm^+_{k-1}\bm F\T+\bm Q$ with diagonal $\bm\Lambda_k\succeq\bm I$. It chooses $\bm\Lambda_k$ by the orthogonality principle. Thus under model mismatch the residual sequence must remain mutually orthogonal, $E[\bm\nu_k\T\bm\nu_{k+j}]=0$ ($j\ge1$)~\citep[Eqs.~(9), (10)]{zhou1991suboptimal}. Its suboptimal solution borrows innovation covariance matching: the sample innovation covariance is recursed with forgetting factor $\rho$ and the factor is chosen by its trace ratio to the theoretical value; for a single factor bounded below by 1~\citep[Eqs.~(27)--(33)]{zhou1996strong},
\begin{equation}
\begin{aligned}
\bm V_k&=\frac{\rho\bm V_{k-1}+\bm\nu_k\bm\nu_k\T}{1+\rho},\qquad
\lambda_k=\max\Bigl(1,\frac{\operatorname{tr}\bm N_k}{\operatorname{tr}\bm M_k}\Bigr),\\
\bm N_k&=\bm V_k-\bm H\bm Q\bm H\T-\beta\bm R,\\
\bm M_k&=\bm H\bm F\Pm^+_{k-1}\bm F\T\bm H\T,
\end{aligned}
\label{supp:eq-stf}
\end{equation}
where $\beta\ge1$ is a softening factor. VB and statistical-similarity filters likewise down-weight the prior, giving $\tilde\Pm^-=\Pm^-/w_x$. With a Student-$t$-type similarity function, the statistical-similarity filter gives~\citep[Th.~3, Remark~3]{huang2021similarity} $w_x=(\nu+n)/(\nu+t_x)$ with
\begin{equation}
t_x=\operatorname{tr}\Bigl[\bigl((\xh^+-\xh^-)(\xh^+-\xh^-)\T+\Pm^+\bigr)(\Pm^-)^{-1}\Bigr];
\label{supp:eq-wx}
\end{equation}
larger posterior corrections relative to $\Pm^-$ give smaller $w_x$ and stronger inflation. RSTKF places a Gamma scale mixture $\mathcal N(\bm x;\xh^-,\bm\Sigma/\xi_x)$ on the prior and, by the derivation of Eq.~\eqref{supp:eq-tw}, obtains a weight of the same form, with $(\Pm^-)^{-1}$ replaced by $E[\bm\Sigma^{-1}]$ estimated under an inverse-Wishart distribution~\citep[Eqs.~(43), (56)]{huang2017rstkf}. VBAKF estimates $\Pm^-$ with an inverse-Wishart distribution, with the outer product of the correction entering the distribution parameters~\citep[Eqs.~(25)--(28)]{huang2018novel}. For $w_x\le1$, PolicyKF reproduces the prior substep with $\alpha_p=\alpha_v=1/w_x$. For $w_x>1$, $1/w_x<1$ falls below the lower bound 1 on $\bm\alpha$, precluding reproduction. Two block scalars for position and velocity may also fail to represent general matrix updates to prior covariance such as VBAKF's. Fading-memory and strong tracking filters inflate only the propagated term; when $\bm A=\alpha\bm I$ and $s_Q=1$, they differ from $\bm\alpha$ by $(\alpha-1)\bm Q_0$; the two act similarly but are not the same step. The symmetric congruence keeps $\tilde\Pm^-$ positive definite.
\paragraph{Measurement bias $\bm b$}
The bias actuator comes from bias estimation. Let $\bm z_k=\bm H\bm x_k+\bm\beta_k+\bm v_k$. The direct approach augments $\bm\beta$ into the state; for a constant bias, Friedland decomposes the augmented filter into a bias-free filter and a bias filter: the state estimate is the bias-free estimate plus a coupling matrix times the bias estimate, and the bias estimate is driven by the residuals of the bias-free filter~\citep[Eq.~(1)]{friedland1969bias}; later work gives an alternative derivation and the optimal two-stage form for random bias~\citep{ignagni1981alternate,keller1997twostage}. Huang et al.\ keep the bias mean in the prediction step and enlarge its scale by a forgetting factor (acting like a random walk), and under a VB mean-field approximation treat the bias as a variational factor separate from the state, updated with a residual gain~\citep[Eqs.~(6), (18), (19)]{huang2020lspbias},
\begin{equation}
\hat{\bm\beta}_k=\hat{\bm\beta}_{k-1}+\bm W_k\bigl(\bm z_k-\bm H\xh^+_k-\hat{\bm\beta}_{k-1}\bigr).
\label{supp:eq-bias}
\end{equation}
PolicyKF keeps this non-augmented residual-increment form, replaces $\bm W_k(\cdot)$ by a bounded increment from the policy, and corrects the innovation as $\bm\nu^b_k=\bm z_k-\bm b_k-\bm H\xh^-_k$:
\begin{equation}
\bm b_k=\mathrm{clip}\bigl(\bm b_{k-1}+\sigma_R\Delta\tilde{\bm b}_k,\ \pm50\sigma_R\bigr),\qquad |\Delta\tilde{\bm b}_k|<1.
\label{supp:eq-ours-b}
\end{equation}
This keeps $\bm F,\bm H$ identical to the nominal KF, limits the per-step bias change to below $\sigma_R$, and requires no bias covariance; since $\bm F[\bm\delta;\bm0]=[\bm\delta;\bm0]$, adding a constant position offset $\bm\delta$ to the state and subtracting $\bm\delta$ from the bias leaves the measurements unchanged, so the two are unidentifiable and their split is set by the training prior (Section~{\mbox  {V-C}2} of the main text).

\paragraph{Global noise scales $s_Q,s_R$}
The noise scales come from online noise estimation. Sage--Husa estimation treats noise statistics as unknown constants and recurses on innovation outer products~\citep[Eqs.~(129), (130)]{sagehusa1969},
\begin{equation}
\hat{\bm R}_k=\Bigl(1-\frac1k\Bigr)\hat{\bm R}_{k-1}+\frac1k\bigl(\bm\nu_k\bm\nu_k\T-\bm H\Pm^-_k\bm H\T\bigr),
\label{supp:eq-sh}
\end{equation}
and analogously for $\hat{\bm Q}$ (the original indices start from $k-1$). The original weights all steps equally; replacing $1/k$ by a fixed weight $1-b$ gives exponential weighting, which unrolls into an EMA with time constant $1/(1-b)$. Sliding-window estimates replace the exponential weights by an $N$-step sample innovation covariance~\citep{myers1976adaptive,mohamed1999adaptive}; VB estimates $\bm R$ under inverse-gamma or inverse-Wishart priors and widens the distribution in the prediction step with a forgetting factor $\rho$: both parameters of the inverse-gamma are multiplied directly by $\rho$~\citep[Eq.~(8)]{sarkka2009vb}; for the inverse-Wishart, the scale matrix is multiplied by $\rho$ while the degrees of freedom $u$ first subtract $m+1$, multiply by $\rho$, and add $m+1$ back, i.e., $u\leftarrow\rho(u-m-1)+m+1$~\citep[Eqs.~(14), (15)]{huang2018novel}. Unrolling this recursion expresses the distribution parameters as a weighted sum of past evidence decaying as $\rho^j$, acting similarly to an EMA with time constant $1/(1-\rho)$. All three combine instantaneous evidence with exponential or windowed smoothing. PolicyKF estimates only two scalars, keeping the shapes of $\bm Q_0,\bm R_0$: the policy proposes $\tilde{\bm s}$, which is smoothed componentwise by a 20-step EMA in the log domain; prediction uses $s_{Q,k-1}$ and the update uses the current $s_{R,k}$:
\begin{equation}
\log\bm s_k=0.95\log\bm s_{k-1}+0.05\log\tilde{\bm s}_k.
\label{supp:eq-ours-s}
\end{equation}
The policy adjusts only two scales, fixing nominal covariance shapes. The current proposal receives just 5\% weight in the log domain, spreading the effect of a single outlier on $\bm s$ over about 20 steps.

\paragraph{Reported-covariance calibration $\bm\gamma$}
$\bm\gamma$ comes from NEES consistency~\citep{barshalom2001} and from temperature scaling of classifiers~\citep{guo2017calibration}, which fits one scalar by NLL to adjust confidence without changing predictions. For the Gaussian negative log-likelihood with the reported covariance $\gamma\Pm$ (error $\bm e=\bm x-\xh^+$),
\begin{equation}
\begin{gathered}
\ell(\gamma)=\frac12\bm e\T(\gamma\Pm)^{-1}\bm e+\frac n2\log\gamma+\mathrm{const},\\
\gamma^*=\frac{E[\bm e\T\Pm^{-1}\bm e]}{n},
\end{gathered}
\label{supp:eq-gamma}
\end{equation}
the optimal unconstrained shared scalar makes mean NEES exactly $n$, as expected for a consistent filter. This derivation motivates the design. PolicyKF uses two bounded, input-dependent coefficients $\bm\gamma$ for position and velocity, with $\Pm^{\mathrm{rep}}=\bm\Gamma^{1/2}\Pm\bm\Gamma^{1/2}$. Training uses stop-gradient copies (\eqref{supp:eq-lcal}). Calibration leaves the policy, estimate, and $\Pm^+$ unchanged, so mean NEES need not equal $n$. Table~\ref{supp:tab-structure} gives ANEES for reported and internal covariances.
\paragraph{Inference-time guardrail}

The guardrail is used only at inference and acts on the measurement variance of each channel before the measurement update. For channel $i$, define
\begin{equation*}
\begin{aligned}
a_i&=(\bm H\tilde\Pm^-_k\bm H\T)_{ii}, & R_i&=(s_{R,k}\bm R_0)_{ii},\\
u_i&=(\bm\nu^b_k)_i, & d_i&=\frac{u_i^2}{a_i+R_i},
\end{aligned}
\end{equation*}
and let $R_{\mathrm{net},i}=R_i/\lambda_i$ be the measurement variance given by the policy. With threshold $c=100$, the guarded measurement variance is
\begin{equation}
R_{\mathrm{g},i}=\begin{cases}\max\Bigl\{R_{\mathrm{net},i},\ \dfrac{u_i^2}{c^2}-a_i\Bigr\}, & d_i>c^2,\\[1.5ex] R_{\mathrm{net},i}, & d_i\le c^2,\end{cases}
\label{supp:eq-guard}
\end{equation}
and the executed weight $\lambda^{\mathrm{act}}_i=R_i/R_{\mathrm{g},i}$ replaces $\lambda_i$. Here $d_i$ is standardized per channel by the variance after $\bm\alpha$ and $s_{R,k}$ are applied, unlike the input $d_k$.

Because the two axes are decoupled, the following properties hold per channel:
\begin{suppitems}
\item[(a)] The guardrail never triggers on the eight benchmark scenarios (Section~\ref{supp:sec-bench}).
\item[(b)] When triggered, the standardized innovation used in the update, $|u_i|/\sqrt{a_i+R_{\mathrm g,i}}$, does not exceed $c$; when untriggered with $\lambda_i\le1$, it does not exceed $\sqrt{d_i}\le c$.
\item[(c)] When triggered, the channel gain is at most $a_ic^2/u_i^2$ and the measurement correction is at most $a_ic^2/|u_i|$, decaying as $|u_i|^{-1}$; for comparison, when the same channel's prior and measurement variances are fixed and $|u_i|\to\infty$, the correction under Huber weights tends to a constant.
\item[(d)] $\lambda^{\mathrm{act}}_i$ can drop below $10^{-3}$ and is fed back to the policy as part of the previous action.
\end{suppitems}

\subsection{Synthesis: A Stable Way to Adjust the KF}
\label{supp:sec-goal}

Each of the five actuator groups draws on a class of existing methods: $\bm\lambda$ from Student-$t$/VB and Huber measurement down-weighting, $\bm\alpha$ from fading memory, strong tracking, and VB prior inflation, $\bm b$ from two-stage bias estimation and bias-robust KFs, $s_Q,s_R$ from Sage--Husa and VB noise estimation, and $\bm\gamma$ borrowing the calibration idea of NEES consistency testing and temperature scaling. Each method covers its assumed noise class. PolicyKF combines them in one stable interface. Actions change only the KF noise model and measurements. The same KF computes gain and posterior covariance under the adjusted model, so classical results apply with fixed actions. The updated estimate and $\Pm^+_k$ are the conditional mean and covariance under an auxiliary Gaussian model, and all covariances are symmetric positive definite (Proposition~\ref{supp:prop-consistency}). With uniformly positive executed measurement weights and bounded remaining actions, covariance bounds are independent of the action sequence (Proposition~\ref{supp:prop-bounded}). Fixed weights reproduce the original substeps as detailed above. The policy learns when and how much to adjust from the inputs. Section~\ref{supp:sec-ours} derives three properties of the combined system.

\subsection{Properties}
\label{supp:sec-theory}

Five propositions on policy control of an analytic KF address the covariance interpretation after actuation, covariance bounds, generalization across noise amplitudes, the lower bound attainable under MSE training, and whether single-step measurement weights can represent the Bayes-optimal update. Table~\ref{supp:tab-props} links each to the relevant inputs or actuators and the main text. Propositions~\ref{supp:prop-consistency} and~\ref{supp:prop-bounded} apply classical results (Section~\ref{supp:sec-classical}). Their proofs follow the original derivations, citing equations or theorems and detailing the steps specific to PolicyKF. Propositions~\ref{supp:prop-scale}--\ref{supp:prop-lamstar} concern the complete PolicyKF architecture (Section~\ref{supp:sec-ours}). Motivation and intuition precede each statement, which opens with its assumptions. A proof sketch and detailed steps follow.

\begin{table}[!t]
\caption{Five propositions in Section~\ref{supp:sec-theory}}
\label{supp:tab-props}
\centering
\renewcommand{\arraystretch}{1.15}
\begin{tabular}{@{}>{\raggedright\arraybackslash}p{1.45cm}>{\raggedright\arraybackslash}p{2.5cm}>{\raggedright\arraybackslash}p{2.1cm}>{\raggedright\arraybackslash}p{1.55cm}@{}}
\toprule
Proposition & Question & Actuator or input & Main text \\
\midrule
\ref{supp:prop-consistency}\ Gain and covariance & What covariance does $\Pm^+_k$ represent after actuation? & All actions & Sec.~{\mbox  {III-C}} \\
\ref{supp:prop-bounded}\ Bounds & Can covariance vanish or diverge? & Lower bound on $\bm\lambda^{\mathrm{act}}$, other action bounds, guardrail & Sec.~{\mbox  {III-C}} \\
\ref{supp:prop-scale}\ Scale equivariance & Why does global noise scaling require no training coverage? & Dimensionless inputs, bias in units of $\sigma_R$, guardrail & Sec.~{\mbox  {III-B}} \\
\ref{supp:prop-bayes}\ MSE bound & How low can MSE training go? & Entire policy & Sec.~{\mbox  {III-E}2} \\
\ref{supp:prop-lamstar}\ Optimal measurement weight & Can single-step $\bm\lambda$ realize the Bayes update? & $\bm\lambda$ and guardrail & Sec.~{\mbox  {V-C}1} via Sec.~\ref{supp:sec-bayesref} \\
\bottomrule
\end{tabular}
\end{table}

\textbf{Notation and conventions.} The \emph{executed actions} at step $k$ are $(s_{Q,k-1},s_{R,k},\bm\lambda^{\mathrm{act}}_k,\bm\alpha_k,\bm b_k,\bm\gamma_k)$. The policy outputs nominal measurement weights $\bm\lambda_k$ in $(10^{-3},\bar\lambda)$ (Section~\ref{supp:sec-actuators}). The guardrail in \eqref{supp:eq-guard} yields executed weights $\bm\lambda^{\mathrm{act}}_k$. Training omits the guardrail, so $\bm\lambda^{\mathrm{act}}_k=\bm\lambda_k$. At inference it can only reduce weights, $\bm\lambda^{\mathrm{act}}_k\le\bm\lambda_k$, possibly below $10^{-3}$. \emph{Identity actions} mean $s_Q=s_R=1$, $\bm\lambda^{\mathrm{act}}=\bm\alpha=\bm\gamma=\bm1$, and $\bm b=\bm0$. All KF quantities below use executed actions.

\paragraph{Classical results applied to PolicyKF}
\label{supp:sec-classical}

\textbf{Motivation.} In Section~{\mbox  {III-C}} of the main text, actions modify only the noise model and measurements, leaving the KF to compute both gain and covariance. Yet actions depend on the current measurement and need not match the true noise. What covariance does $\Pm^+_k$ then represent? Proposition~\ref{supp:prop-consistency} answers this question and underlies Proposition~\ref{supp:prop-bounded}. From \textup{(5a)} and \textup{(5c)} of the main text the executed actions give effective measurement and adjusted predicted covariances
\begin{equation}
\begin{aligned}
\bm R^{\mathrm{eff}}_k&=s_{R,k}\sigma_R^2\diag(\bm\lambda^{\mathrm{act}}_k)^{-1},\\
\tilde\Pm^-_k&=\tilde{\bm F}_k\Pm^+_{k-1}\tilde{\bm F}_k\T+\tilde{\bm Q}_k,\\
\tilde{\bm F}_k&=\bm A_k^{1/2}\bm F,\qquad
\tilde{\bm Q}_k=s_{Q,k-1}\bm A_k^{1/2}\bm Q_0\bm A_k^{1/2}.
\end{aligned}
\label{supp:eq-adj}
\end{equation}
The mean prediction remains $\xh^-_k=\bm F\xh^+_{k-1}$. Only the covariance recursion uses $\tilde{\bm F}_k$.

A motor delivers the commanded torque under unchanged physical laws. Likewise, actions change the assumed noise model, and the KF computes the corresponding gain and covariance as usual.

\begin{suppprop}{Gain and covariance consistency}
\label{supp:prop-consistency}
Assume $\bm Q_0\succ0$, $\Pm^+_0\succ0$, and $\sigma_R>0$. All components of the executed scales $s_Q,s_R$, weights $\bm\lambda^{\mathrm{act}}$, inflation $\bm\alpha$, and calibration $\bm\gamma$ are positive. Bias $\bm b_k$ may have either sign. Fix the actions executed at step $k$ and previous outputs $\xh^+_{k-1}$ and $\Pm^+_{k-1}$. Define the \emph{auxiliary Gaussian model}
\begin{equation}
\begin{aligned}
\bm x&\sim\mathcal N(\xh^-_k,\tilde\Pm^-_k),\qquad \bm v\sim\mathcal N(\bm0,\bm R^{\mathrm{eff}}_k),\\
\bm z&=\bm H\bm x+\bm b_k+\bm v,
\end{aligned}
\label{supp:eq-aux}
\end{equation}
with independent $\bm v$ and $\bm x$. Write $E_a$ for expectation under this model and $\bm\nu^b=\bm z-\bm b_k-\bm H\xh^-_k$. The updated estimate $\xh^+_k$ and $\Pm^+_k$ are the conditional mean and covariance of $\bm x$ given $\bm z$. The gain $\bm K_k$ uses the same prior $\tilde\Pm^-_k$ and measurement model $(\bm H,\bm R^{\mathrm{eff}}_k)$.
\begin{suppitems}
\item[(i)] Equation~\textup{(5d)} of the main text gives $\xh^+_k=E_a[\bm x\mid\bm z]$ and $\Pm^+_k=\operatorname{Cov}_a(\bm x\mid\bm z)$. For any $4\times2$ gain $\bm K$ independent of $\bm z$,
\begin{equation}
\begin{aligned}
&E_a\|\bm x-\xh^-_k-\bm K\bm\nu^b\|^2\\
&\quad=\operatorname{tr}\Pm^+_k+\bigl\|(\bm K-\bm K_k)(\bm S^{\mathrm{upd}}_k)^{1/2}\bigr\|_F^2 ;
\end{aligned}
\label{supp:eq-ja}
\end{equation}
\item[(ii)] $\tilde\Pm^-_k$, $\bm R^{\mathrm{eff}}_k$, $\Pm^+_k$, and $\Pm^{\mathrm{rep}}_k$ are symmetric positive definite.
\item[(iii)] For any executed action sequence, $\{\tilde\Pm^-_k,\Pm^+_k\}$ follows exactly the KF covariance (Riccati) recursion for the time-varying linear model $(\tilde{\bm F}_k,\tilde{\bm Q}_k,\bm H,\bm R^{\mathrm{eff}}_k)$.
\item[(iv)] Identity actions at every step recover nominal KF prediction, update, and reporting equation by equation.
\end{suppitems}
\end{suppprop}

\textbf{Proof sketch.} Replace $\bm F,\bm Q,\bm R$ in the KF derivation of Bar-Shalom et al.~\citep{barshalom2001} by the adjusted quantities in \eqref{supp:eq-adj} and subtract $\bm b_k$ from the measurement. The classical results then apply, leaving only positive definiteness specific to our construction. The four steps correspond to (i)--(iv), with equation numbers from the original derivation.
\begin{IEEEproof}
\par\noindent\textbf{Step~1.} For (i), $(\bm x,\bm z)$ is jointly Gaussian in the auxiliary model. The conditional mean minimizes MSE (original Section 5.2.1, also~\citep[Th.~2]{kalman1960}). Substituting prior covariance $\tilde\Pm^-_k$ and measurement covariance $\bm R^{\mathrm{eff}}_k$ into (5.2.3-12)--(5.2.3-15) yields \textup{(5d)} of the main text. For a gain $\bm K$ independent of $\bm z$, the error $(\bm I-\bm K\bm H)(\bm x-\xh^-_k)-\bm K\bm v$ has Joseph-form covariance (5.2.3-18). Completing the square in $\bm K$ using $\bm K_k\bm S^{\mathrm{upd}}_k=\tilde\Pm^-_k\bm H\T$ gives
\begin{equation}
\begin{aligned}
&(\bm I-\bm K\bm H)\tilde\Pm^-_k(\bm I-\bm K\bm H)\T+\bm K\bm R^{\mathrm{eff}}_k\bm K\T\\
&\quad=\Pm^+_k+(\bm K-\bm K_k)\bm S^{\mathrm{upd}}_k(\bm K-\bm K_k)\T ,
\end{aligned}
\label{supp:eq-joseph}
\end{equation}
whose trace yields \eqref{supp:eq-ja}.
\par\noindent\textbf{Step~2.} For (ii), the step specific to PolicyKF, assume $\Pm^+_{k-1}\succ0$ (given for $k=1$). By \eqref{supp:eq-adj}, $\tilde\Pm^-_k=\bm A_k^{1/2}(\bm F\Pm^+_{k-1}\bm F\T+s_{Q,k-1}\bm Q_0)\bm A_k^{1/2}$. The second term in parentheses is positive definite, and congruence by the invertible $\bm A_k^{1/2}$ preserves positive definiteness. Thus $\tilde\Pm^-_k\succ0$. Positive scales and weights give $\bm R^{\mathrm{eff}}_k\succ0$. The information form $(\Pm^+_k)^{-1}=(\tilde\Pm^-_k)^{-1}+\bm H\T(\bm R^{\mathrm{eff}}_k)^{-1}\bm H$ in (5.2.3-16) gives $\Pm^+_k\succ0$, proving the result for all $k$ by induction on $k$. The same argument applies to $\Pm^{\mathrm{rep}}_k=\bm\Gamma_k^{1/2}\Pm^+_k\bm\Gamma_k^{1/2}$. Symmetry follows directly. Positive definiteness does not apply to the $4\times2$ gain $\bm K_k$.
\par\noindent\textbf{Step~3.} For (iii), $\bm A_k^{1/2}\bm F\Pm\bm F\T\bm A_k^{1/2}=\tilde{\bm F}_k\Pm\tilde{\bm F}_k\T$. Thus prediction and update in Step 1 follow the Riccati recursion (5.2.5-1) with $(\tilde{\bm F}_k,\tilde{\bm Q}_k,\bm H,\bm R^{\mathrm{eff}}_k)$. The recursion omits the mean, so predicting it with $\bm F$ in place of $\tilde{\bm F}_k$ has no effect.
\par\noindent\textbf{Step~4.} For (iv), identity actions give $\bm A_k=\bm\Gamma_k=\bm I$, $\bm R^{\mathrm{eff}}_k=\bm R_0$, and $\bm\nu^b_k=\bm\nu_k$, recovering every nominal KF equation in \textup{(5)} of the main text.\hspace*{\fill}\nobreakspace\IEEEQEDhere
\end{IEEEproof}
These results concern the auxiliary Gaussian model. A sufficient condition for $\Pm^+_k$ to equal the true conditional error covariance is that the actual prediction error and measurement noise also follow \eqref{supp:eq-aux} with actions fixed. In general, selecting actions from the current measurement affects its distribution conditional on the actions. The discrepancy between $\Pm^+_k$ and actual errors depends on the policy's choices. We assess it through the training likelihood and NEES evaluation.

\textbf{Motivation.} Stepwise consistency in Proposition~\ref{supp:prop-consistency} leaves open whether a sequence of actions can drive covariance to zero or infinity. Proposition~\ref{supp:prop-bounded} supports the boundedness claim in Section~{\mbox  {III-C}} of the main text. Just as joint limits constrain motion even under extreme commands, admissible executed actions, particularly measurement weights bounded away from zero, confine internal and reported covariances between constants regardless of policy decisions. We assess estimation error itself experimentally.

\begin{suppprop}{Covariance bounds}
\label{supp:prop-bounded}
Consider our constant-velocity model with position and velocity blocks, $\bm F=\bigl[\begin{smallmatrix}\bm I&\Delta t\bm I\\ \bm0&\bm I\end{smallmatrix}\bigr]$, $\bm H=[\bm I\ \bm0]$, and sampling period $\Delta t>0$. Assume the following.
\begin{suppitems}
\item[(a)] The nominal model and initialization satisfy $q_{\min}\bm I\preceq\bm Q_0\preceq q_{\max}\bm I$ with $q_{\min}>0$, $\sigma_R>0$, and $\Pm^+_0\succ0$.
\item[(b)] For all $k$, executed actions satisfy
\begin{equation*}
\begin{gathered}
s_Q,s_R\in[\underline s,\bar s],\qquad \bm\alpha\in[1,\bar\alpha],\\
\bm\gamma\in[\underline\gamma,\bar\gamma],\qquad \bm\lambda^{\mathrm{act}}\in[\underline\lambda,\bar\lambda],
\end{gathered}
\end{equation*}
with positive lower bounds and finite upper bounds.
\end{suppitems}
Here $\underline\lambda$ uniformly bounds executed weights away from zero. During training, $\bm\lambda^{\mathrm{act}}=\bm\lambda>10^{-3}$ allows $\underline\lambda=10^{-3}$. At inference the guardrail can reduce weights below $10^{-3}$ (Section~\ref{supp:sec-guard}(d)), so (b) applies after the guardrail, independently of the network output floor. Then constants $0<p_1\le p_2<\infty$ depending only on these bounds, $\Delta t$, and $\Pm^+_0$, independently of the action sequence, satisfy for all $k\ge0$
\begin{equation}
p_1\bm I\preceq\Pm^+_k\preceq p_2\bm I,\qquad \underline\gamma p_1\bm I\preceq\Pm^{\mathrm{rep}}_k\preceq\bar\gamma p_2\bm I .
\label{supp:eq-pbound}
\end{equation}
\end{suppprop}

\textbf{Proof sketch.} Positive floors on process and measurement noise bound posterior information from above, giving the covariance lower bound. For the upper bound, using fewer data cannot improve estimation. In the auxiliary linear model with fixed actions, KF posterior covariance cannot exceed the error covariance of a state estimate reconstructed from only the last two measurements. Noise upper bounds and the smallest singular value of their observability matrix $\bm O_k$ control this covariance. This follows the approach of Deyst and Price under uniform complete observability and controllability~\citep{deyst1968conditions}. We derive explicit constants for our model and relate them to their theorem after the proof.
\begin{IEEEproof}
\par\noindent\textbf{Step~1.} Fix a linear Gaussian model. By Proposition~\ref{supp:prop-consistency}(iii), for any executed sequence satisfying (b), $\{\tilde\Pm^-_k,\Pm^+_k\}$ follows the Riccati recursion of the auxiliary model
\begin{equation}
\begin{aligned}
\bm x_j&=\tilde{\bm F}_j\bm x_{j-1}+\bm w_j,\qquad \bm w_j\sim\mathcal N(\bm0,\tilde{\bm Q}_j),\\
\bm y_j&=\bm H\bm x_j+\bm v_j,\qquad\ \ \bm v_j\sim\mathcal N(\bm0,\bm R^{\mathrm{eff}}_j)
\end{aligned}
\label{supp:eq-auxlin}
\end{equation}
where $\bm x_0\sim\mathcal N(\cdot,\Pm^+_0)$, the noises are mutually independent, and $\bm y_j$ represents the debiased measurement. Thus $\Pm^+_k$ is the posterior covariance of $\bm x_k$ given $\bm y_1,\ldots,\bm y_k$. We use this model only for covariance calculations, fixing any admissible sequence and deriving sequence-independent constants.
\par\noindent\textbf{Step~2.} Bound noise and transition matrices. By (a), (b), and $\bm I\preceq\bm A_k\preceq\bar\alpha\bm I$,
\begin{equation}
\begin{aligned}
q_-\bm I&\preceq\tilde{\bm Q}_k\preceq q_+\bm I, & q_-&=\underline s\,q_{\min},\ \ q_+=\bar s\bar\alpha q_{\max},\\
r_-\bm I&\preceq\bm R^{\mathrm{eff}}_k\preceq r_+\bm I, & r_-&=\frac{\underline s\sigma_R^2}{\bar\lambda},\ \ r_+=\frac{\bar s\sigma_R^2}{\underline\lambda},
\end{aligned}
\label{supp:eq-noisebounds}
\end{equation}
and $\|\tilde{\bm F}_k\|\le\sqrt{\bar\alpha}\,\|\bm F\|$, $\|\tilde{\bm F}_k^{-1}\|=\|\bm F^{-1}\bm A_k^{-1/2}\|\le\|\bm F^{-1}\|$. Here $\tilde{\bm Q}_k\succeq s_{Q,k-1}q_{\min}\bm A_k\succeq q_-\bm I$ uses $\bm A_k\succeq\bm I$.
\par\noindent\textbf{Step~3.} For the lower bound, $\tilde\Pm^-_k\succeq\tilde{\bm Q}_k\succeq q_-\bm I$, $\|\bm H\|=1$, and the information form imply $(\Pm^+_k)^{-1}\preceq(q_-^{-1}+r_-^{-1})\bm I$. Hence for $k\ge1$, $\Pm^+_k\succeq(q_-^{-1}+r_-^{-1})^{-1}\bm I$.
\par\noindent\textbf{Step~4.} For the upper bound at $k\ge2$, substitute $\bm x_{k-1}=\tilde{\bm F}_k^{-1}(\bm x_k-\bm w_k)$ into the last two measurements to obtain
\begin{equation}
\begin{aligned}
\bm Y_k&=\begin{bmatrix}\bm y_k\\ \bm y_{k-1}\end{bmatrix}=\bm O_k\bm x_k+\bm\epsilon_k,\qquad
\bm O_k=\begin{bmatrix}\bm H\\ \bm H\tilde{\bm F}_k^{-1}\end{bmatrix},\\
\bm\epsilon_k&=\begin{bmatrix}\bm v_k\\ \bm v_{k-1}-\bm H\tilde{\bm F}_k^{-1}\bm w_k\end{bmatrix}.
\end{aligned}
\label{supp:eq-twostep}
\end{equation}
Independence of $\bm v_k$, $\bm v_{k-1}$, and $\bm w_k$ and \eqref{supp:eq-noisebounds} give $\operatorname{Cov}\bm\epsilon_k\preceq c_\epsilon\bm I$, with $c_\epsilon=r_++\|\bm F^{-1}\|^2q_+$. The data-only estimator $\bm O_k^{-1}\bm Y_k$ has error $\bm O_k^{-1}\bm\epsilon_k$. The posterior mean minimizes error covariance among all such estimators, so
\begin{equation*}
\Pm^+_k\preceq\bm O_k^{-1}\operatorname{Cov}(\bm\epsilon_k)\bm O_k^{-\mathsf T}\preceq\frac{c_\epsilon}{\sigma_{\min}^2(\bm O_k)}\bm I .
\end{equation*}
It remains to bound $\sigma_{\min}(\bm O_k)$. From the block structure of $\bm F$, $\bm H$, and $\bm A_k$, we obtain $\bm O_k$ as the Kronecker product of the following $2\times2$ matrix with $\bm I_2$, preserving singular values up to multiplicity,
\begin{equation}
\begin{gathered}
\begin{bmatrix}1&0\\ \alpha_{p,k}^{-1/2}&-\Delta t\,\alpha_{v,k}^{-1/2}\end{bmatrix},\\
\sigma_{\min}(\bm O_k)\ge\frac{|\det|}{\|\cdot\|_F}\ge\frac{\Delta t}{\sqrt{\bar\alpha(2+\Delta t^2)}},
\end{gathered}
\label{supp:eq-ok}
\end{equation}
using $\sigma_{\min}\sigma_{\max}=|\det|=\Delta t\,\alpha_{v,k}^{-1/2}\ge\Delta t/\sqrt{\bar\alpha}$, $\sigma_{\max}\le\|\cdot\|_F$, and $\|\cdot\|_F^2\le2+\Delta t^2$ since $\alpha\ge1$. Thus $\Pm^+_k\preceq c_\epsilon\bar\alpha(2+\Delta t^2)\Delta t^{-2}\bm I$.
\par\noindent\textbf{Step~5.} Include the initial steps and collect constants. At $k=0$ use the eigenvalues of $\Pm^+_0$. At $k=1$, $\Pm^+_1\preceq\tilde\Pm^-_1\preceq(\bar\alpha\|\bm F\|^2\|\Pm^+_0\|+q_+)\bm I$. Choose
\begin{equation*}
\begin{aligned}
p_1&=\min\bigl\{\lambda_{\min}(\Pm^+_0),\ (q_-^{-1}+r_-^{-1})^{-1}\bigr\},\\
p_2&=\max\bigl\{\bar\alpha\|\bm F\|^2\|\Pm^+_0\|+q_+,\ c_\epsilon\bar\alpha(2+\Delta t^2)\Delta t^{-2}\bigr\}
\end{aligned}
\end{equation*}
Since $\|\bm F\|\ge1$ and $\bar\alpha\ge1$, the first term in $p_2$ already bounds $\|\Pm^+_0\|$ from above. Both constants depend only on the bounds in (a) and (b), $\Delta t$, and $\Pm^+_0$. Bounds on $\Pm^{\mathrm{rep}}_k=\bm\Gamma_k^{1/2}\Pm^+_k\bm\Gamma_k^{1/2}$ follow from $\underline\gamma\bm I\preceq\bm\Gamma_k\preceq\bar\gamma\bm I$.\hspace*{\fill}\nobreakspace\IEEEQEDhere
\end{IEEEproof}

\textbf{Relation to the Deyst--Price theorem.} In Step 4, $\bm O_k\T\diag\bigl((\bm R^{\mathrm{eff}}_k)^{-1},(\bm R^{\mathrm{eff}}_{k-1})^{-1}\bigr)\bm O_k$ is the observability Gramian over the last $N=2$ measurements,
\begin{equation}
\sum_{j=k-N+1}^{k}\Phi_{j,k}\T\bm H\T(\bm R^{\mathrm{eff}}_j)^{-1}\bm H\Phi_{j,k},
\label{supp:eq-gramian}
\end{equation}
where $\Phi_{j,k}$ is the transition matrix from step $k$ to step $j$ under $\tilde{\bm F}$ ($\Phi_{k-1,k}=\tilde{\bm F}_k^{-1}$). Steps 2 and 4 give sequence-independent bounds through the lower bound $\sigma_{\min}^2(\bm O_k)/r_+$ and upper bound $(2+\Delta t^2)/r_-$. The inequality $\tilde{\bm Q}_k\succeq q_-\bm I$ ensures uniform complete controllability. Together with the bounds on $\|\tilde{\bm F}_k\|$ and $\|\tilde{\bm F}_k^{-1}\|$, these satisfy the Deyst--Price theorem~\citep{deyst1968conditions} (original (2-12), (2-13) and Sections III and IV), which also implies this proposition. Their sum starts at $k-N$ and covers $N+1$ measurements. We count measurements and start at $k-N+1$, a difference only in window notation. For an analogous result in robust KFs, see~\citep[Prop.~3]{huang2021similarity}: when both the prior-side and measurement-side auxiliary weights have positive lower and upper bounds, the modified predicted covariance is upper-bounded, the modified measurement noise covariance is lower-bounded, and the posterior covariance has lower and upper bounds (original Eq.~(33)).

\paragraph{Properties derived for PolicyKF}
\label{supp:sec-ours}\label{supp:scale}

We derive three properties of the complete PolicyKF architecture. Proposition~\ref{supp:prop-scale} establishes exact equivariance of the recursion under joint scaling of states, measurements, and noise. Proposition~\ref{supp:prop-bayes} bounds MSE under the training prior and decomposes the trained policy's gap to this bound, citing related results for (i) and (ii). Proposition~\ref{supp:prop-lamstar} gives the Bayes-optimal measurement weight under scale mixtures and conditions for executing it at the current step.

\textbf{Motivation.} Section~{\mbox  {III-B}} of the main text attributes exact equivariance under global noise scaling to normalization by nominal noise. Training need not span overall amplitudes. Proposition~\ref{supp:prop-scale} specifies the required joint scaling of states, measurements, biases, initial conditions, and covariances along with noise. Intuitively, uniformly enlarging a robot preserves its dimensionless sensor readings and controller actions while scaling its motion. Likewise, joint scaling preserves policy inputs and actions and scales estimates and covariances accordingly.

\begin{suppprop}{Equivariance under amplitude scaling}
\label{supp:prop-scale}
Assume exact arithmetic and no fixed dimensional floors in the implementation, such as clipping variances at a fixed minimum. For the same trajectory and $\kappa>0$, apply a joint change of units.
\begin{suppitems}
\item[(a)] Multiply true states, measurements, true biases, all realized noise samples, and initial filter state and bias estimates by $\kappa$.
\item[(b)] Multiply true noise covariances, $\bm Q_0$, $\bm R_0$ (thus scaling $\sigma_R$ by $\kappa$), the initial filter covariance, and the following effective prior covariance reference by $\kappa^2$,
\begin{equation}
\Pm_{\mathrm{ref,eff}}=\Pm_{\mathrm{ref,train}}\,\frac{\sigma_R^2}{\sigma_{R,\mathrm{train}}^2};
\label{supp:eq-prefeff}
\end{equation}
\item[(c)] Keep policy parameters, sampling period, $\bm F$, $\bm H$, guardrail threshold $c$, and initial memory (GRU hidden and evidence states) fixed.
\end{suppitems}
At every step policy inputs and dimensionless actions remain invariant. Estimates scale with states by $\kappa$ and covariances by $\kappa^2$.
\begin{suppitems}
\item[(i)] The 23-dimensional input, hidden state, and executed actions $\bm\lambda^{\mathrm{act}}$, $\bm\alpha$, $\Delta\bm b/\sigma_R$, $s_Q$, $s_R$, and $\bm\gamma$ remain unchanged.
\item[(ii)] $\xh^\pm_k$ and $\bm b_k$ scale by $\kappa$, and $\Pm^\pm_k$, $\tilde\Pm^-_k$, and $\Pm^{\mathrm{rep}}_k$ by $\kappa^2$.
\item[(iii)] On samplewise paired scaled copies, ARMSE scales by $\kappa$ and NEES remains invariant.
\end{suppitems}
Changing the $\bm Q/\bm R$ ratio or noise distribution shape alone falls outside this scaling.
\end{suppprop}

\textbf{Proof sketch.} Classify quantities by units. Length quantities scale like $\sigma_R$ by $\kappa$, covariance quantities like $\sigma_R^2$ by $\kappa^2$, and dimensionless quantities remain invariant. Induction on $k$ verifies that each operation preserves these scaling rules and that the policy reads only dimensionless quantities.
\begin{IEEEproof}
\par\noindent\textbf{Step~1.} Conditions (a)--(c) establish the initial correspondence. Assume it at step $k-1$ and consider step $k$.
\par\noindent\textbf{Step~2.} Prediction and input invariance. The predicted state scales as length, and its covariance and $\bm S^{\mathrm{feat}}$ scale as covariances. Uniqueness of the positive-diagonal Cholesky factor implies that it scales by $\kappa$, preserving whitened innovation, NIS $d$, and the evidence recursion driven solely by $d$. Both covariance ratios have numerator and denominator scaled by $\kappa^2$ (effective reference in \eqref{supp:eq-prefeff}). The compensated difference and $\sigma_R$ both scale by $\kappa$, preserving their ratio. Previous actions are invariant by induction. Thus the 23-dimensional input is unchanged. The deterministic network produces identical hidden states and actions with identical smoothing.
\par\noindent\textbf{Step~3.} The guardrail preserves dimensionless actions. In \eqref{supp:eq-guard}, the residual scales by $\kappa$ and the comparison variances by $\kappa^2$, leaving $d_i$ and triggering unchanged. The resulting measurement variance scales by $\kappa^2$, preserving executed $\bm\lambda^{\mathrm{act}}$.
\par\noindent\textbf{Step~4.} Update and reporting preserve the correspondence. Multiplying covariance quantities on both sides by diagonal factors preserves their scaling. Restoring bias units via $\sigma_R\Delta\tilde{\bm b}$ and clipping relative to $\sigma_R$ both preserve length scaling. Thus $\bm S^{\mathrm{upd}}$ scales by $\kappa^2$, the gain remains invariant, and posterior and reported covariances scale accordingly. This completes induction for (i) and (ii).
\par\noindent\textbf{Step~5.} The metrics in (iii) follow directly because errors scale by $\kappa$ and covariances by $\kappa^2$.\hspace*{\fill}\nobreakspace\IEEEQEDhere
\end{IEEEproof}

\textbf{Motivation.} Section~{\mbox  {III-E}2} of the main text describes amortizing Bayesian inference under a noise prior into the policy. Proposition~\ref{supp:prop-bayes} identifies the best MSE attainable and explains the trained policy's shortfall. A robot relying on proprioception alone can at best optimize control given its own information, at a disadvantage relative to one with ground-truth terrain information. Likewise, with only measurements, the nominal model, and initial conditions, the posterior mean attains a population MSE lower bound. The gap consists of an approximation gap due to the bounded-action KF architecture and finite capacity, and within-class excess error due to finite data, optimization, and other loss terms. Revealing scenario parameters measures the value of privileged information.

\begin{suppprop}{MSE lower bound under the training prior}
\label{supp:prop-bayes}
Let $E_{\mathrm{tr}}$ denote expectation under the joint training distribution of scenarios, states, and measurements. Let $\mathcal I_k$ comprise measurements through step $k$, the nominal model, and initial conditions. Assume the following.
\begin{suppitems}
\item[(a)] The horizon is finite, $k=1,\ldots,T$, with $E_{\mathrm{tr}}\|\bm x_k\|^2<\infty$ at each step.
\item[(b)] The scenario variable $\vartheta$ (noise family, within-family parameters, and initial state) takes values in a standard Borel space, including real vectors and finite categories, ensuring that the conditional distributions below exist.
\item[(c)] Each estimator $f_k$ uses only $\mathcal I_k$ and satisfies $E_{\mathrm{tr}}\|f_k\|^2<\infty$. Artificial offsets in perturbation sample training and perturbation-recovery tests lie outside $\mathcal I_k$, excluding recursions with these offsets.
\end{suppitems}
Write $\bm\mu_k=E_{\mathrm{tr}}[\bm x_k\mid\mathcal I_k]$ for the posterior mean. Every estimator's MSE equals an estimator-independent lower bound plus its mean squared distance to the posterior mean. The trained policy's excess splits into approximation and within-class terms.
\begin{suppitems}
\item[(i)] By the classical result~\citep[Th.~1-a]{kalman1960}\citep[Sec.~5.2.1]{barshalom2001}, any classical or learned estimator $f_k$ satisfying (c) obeys
\begin{equation}
\begin{gathered}
E_{\mathrm{tr}}\|\bm x_k-f_k\|^2=B_k+E_{\mathrm{tr}}\|f_k-\bm\mu_k\|^2,\\
B_k=E_{\mathrm{tr}}\|\bm x_k-\bm\mu_k\|^2 .
\end{gathered}
\label{supp:eq-mse-decomp}
\end{equation}
Thus the posterior mean minimizes MSE even under time weighting and constant scaling. No estimator with the same prior and information can improve on $B_k$.
\item[(ii)] Let $\mathcal F_A$ contain all causal estimators representable by PolicyKF (KF with bounded actions, specified network size and guardrail). For time weights $w_k>0$, define $\mathcal E(f)=\sum_kw_kE_{\mathrm{tr}}\|f_k-\bm\mu_k\|^2$ and $d_A=\inf_{f\in\mathcal F_A}\mathcal E(f)$. On fresh trajectories the weighted MSE of the trained $\hat f\in\mathcal F_A$ is
\begin{equation}
\sum_kw_kB_k+d_A+\bigl[\mathcal E(\hat f)-d_A\bigr],
\label{supp:eq-risk}
\end{equation}
the sum of the lower bound, approximation gap, and within-class excess MSE. Both excess terms are nonnegative. The last is the MSE analogue of the amortization gap~\citep{cremer2018inference}. The decomposition pools the effects of finite data, optimization, and other loss terms.
\item[(iii)] If $\vartheta$ is also known, write $\bm\mu_k(\vartheta)=E_{\mathrm{tr}}[\bm x_k\mid\mathcal I_k,\vartheta]$. The lower bound decreases by
\begin{equation}
B_k-E_{\mathrm{tr}}\|\bm x_k-\bm\mu_k(\vartheta)\|^2=E_{\mathrm{tr}}\|\bm\mu_k(\vartheta)-\bm\mu_k\|^2\ge0 ,
\label{supp:eq-reveal}
\end{equation}
This quantifies the value of revealing scenario parameters under a fixed prior and makes no comparison across prior widths.
\end{suppitems}
\end{suppprop}

\textbf{Proof sketch.} Part (i) uses posterior-mean orthogonality. The error component orthogonal to $\mathcal I_k$ is uncorrelated with the component depending only on $\mathcal I_k$. For (ii), sum (i) with weights and add and subtract the infimum $d_A$. For (iii), reapply (i) with information $(\mathcal I_k,\vartheta)$.
\begin{IEEEproof}
\par\noindent\textbf{Step~1.} For (i), expand $\|\bm x_k-f_k\|^2=\|\bm x_k-\bm\mu_k\|^2+\|\bm\mu_k-f_k\|^2+2(\bm x_k-\bm\mu_k)\T(\bm\mu_k-f_k)$. Since $\bm\mu_k-f_k$ depends only on $\mathcal I_k$ and $E[\bm x_k-\bm\mu_k\mid\mathcal I_k]=\bm0$, the cross term has zero expectation. Conditions (a) and (c) and Cauchy--Schwarz ensure integrability. If $f$ also minimizes MSE, then $E\|f_k-\bm\mu_k\|^2=0$, proving almost sure uniqueness. By the tower property, $\bm\mu_k$ averages scenario-specific posterior means $\bm\mu_k(\vartheta)$ under the scenario posterior.
\par\noindent\textbf{Step~2.} For (ii), summing (i) with weights $w_k$ gives $\sum_kw_kB_k+\mathcal E(\hat f)$. Add and subtract $d_A$. We have $d_A\ge0$ since $\mathcal E\ge0$, and $\mathcal E(\hat f)\ge d_A$ since $\hat f\in\mathcal F_A$. The infimum need not be attained.
\par\noindent\textbf{Step~3.} For (iii), apply (i) to $(\mathcal I_k,\vartheta)$. The conditional mean is $\bm\mu_k(\vartheta)$, and $\bm\mu_k$ depends only on $\mathcal I_k$. Taking $f_k=\bm\mu_k$ gives the result.\hspace*{\fill}\nobreakspace\IEEEQEDhere
\end{IEEEproof}

\textbf{Motivation.} Proposition~\ref{supp:prop-bayes} identifies the posterior mean as MSE-optimal. PolicyKF adjusts the KF update only through bounded actuators. Under heavy-tailed or contaminated noise, can a single-step measurement weight $\bm\lambda$ represent the Bayes-optimal update and survive the guardrail? Proposition~\ref{supp:prop-lamstar} answers this for scale mixtures. Section~\ref{supp:sec-bayesref} uses the result to construct the Bayes reference for comparison with the learned effective gate in Section~{\mbox  {V-C}1} of the main text.

\begin{suppprop}{Optimal measurement weights under scale mixtures}
\label{supp:prop-lamstar}
Fix the history $\mathcal H$ preceding this step and the measurement scale $s_{R,k}$. Set $\bm b=\bm0$, $\bm\alpha=\bm1$, and write $\Pm=\tilde\Pm^-_k$, $\bm\nu_k=\bm z_k-\bm H\xh^-_k$, $R_i=(s_{R,k}\bm R_0)_{ii}$. Assume the following.
\begin{suppitems}
\item[(a)] Conditional on channel variances $\bm D_\sigma=\diag(\sigma_i^2)$ with $0<\sigma_i^2<\infty$, the model is linear Gaussian,
\begin{equation}
\begin{aligned}
\bm x_k\mid(\mathcal H,\bm D_\sigma)&\sim\mathcal N(\xh^-_k,\Pm),\\
\bm v_k\mid(\bm x_k,\mathcal H,\bm D_\sigma)&\sim\mathcal N(\bm0,\bm D_\sigma),
\end{aligned}
\label{supp:eq-scalemix}
\end{equation}
where the $\sigma_i^2$ are random and may be correlated. This includes Student-$t$ noise and joint or channelwise two-component contamination.
\item[(b)] $\bm H\Pm\bm H\T=\diag(a_i)$ with $a_i>0$, as for our two decoupled axes.
\end{suppitems}
Let $c_i=E[(a_i+\sigma_i^2)^{-1}\mid\mathcal H,\bm\nu_k]$. The posterior mean $E[\bm x_k\mid\mathcal H,\bm z_k]$ equals a weighted KF update. PolicyKF can execute it at this step if the required effective variances remain attainable after the guardrail.
\begin{suppitems}
\item[(i)] The posterior mean equals the KF update in \textup{(5d)} of the main text with measurement weights
\begin{equation}
\lambda^*_i=\frac{R_ic_i}{1-a_ic_i}>0
\label{supp:eq-lamstar}
\end{equation}
requiring effective variances $R^*_i=R_i/\lambda^*_i=c_i^{-1}-a_i$.
\item[(ii)] The posterior covariance is $\succeq\Pm^+_k(\bm\lambda^*)$, the covariance obtained with $\bm\lambda^*$ in \textup{(5d)} of the main text.
\item[(iii)] If $R_i/\bar\lambda<R^*_i<10^3R_i$ for each channel and $R^*_i\ge u_i^2/c^2-a_i$ whenever the guardrail triggers ($d_i>c^2$), nominal weights $\bm\lambda\in(10^{-3},\bar\lambda)$ exist such that $\bm\lambda^{\mathrm{act}}=\bm\lambda^*$ after the guardrail.
\end{suppitems}
\end{suppprop}

\textbf{Proof sketch.} Conditional on scales, the model is linear Gaussian and the posterior mean is the ordinary KF update. Averaging over the scale posterior replaces $(a_i+\sigma_i^2)^{-1}$ in the gain by its conditional expectation $c_i$. Matching the KF gain gives $\lambda^*_i$. The law of total covariance yields the covariance bound. Executability follows by comparing $R^*_i$ with the effective variances allowed by the action head and guardrail.
\begin{IEEEproof}
\par\noindent\textbf{Step~1.} Condition on scales. Write $\bm B=\Pm\bm H\T$ and $\bm M_\sigma=(\bm H\Pm\bm H\T+\bm D_\sigma)^{-1}=\diag\bigl((a_i+\sigma_i^2)^{-1}\bigr)$. Gaussian conditioning~\citep{barshalom2001} gives the posterior mean $\xh^-_k+\bm B\bm M_\sigma\bm\nu_k$ given $\bm D_\sigma$.
\par\noindent\textbf{Step~2.} Average over scales and solve for $\lambda^*_i$. The tower property gives $E[\bm x_k\mid\mathcal H,\bm z_k]=\xh^-_k+\bm B\diag(c_i)\bm\nu_k$, where $0<c_i<1/a_i$. The KF gain for $\bm\lambda$ is $\bm B\diag\bigl((a_i+R_i/\lambda_i)^{-1}\bigr)$. Setting $(a_i+R_i/\lambda_i)^{-1}=c_i$ yields the unique positive solution \eqref{supp:eq-lamstar}, proving (i).
\par\noindent\textbf{Step~3.} For (ii), the law of total covariance gives
\begin{equation*}
\begin{aligned}
\operatorname{Cov}(\bm x_k\mid\mathcal H,\bm z_k)&=E\bigl[\Pm-\bm B\bm M_\sigma\bm B\T\bigm|\mathcal H,\bm z_k\bigr]\\
&\quad+\operatorname{Cov}(\bm B\bm M_\sigma\bm\nu_k\mid\mathcal H,\bm z_k),
\end{aligned}
\end{equation*}
The first term is $\Pm-\bm B\diag(c_i)\bm B\T=\Pm^+_k(\bm\lambda^*)$ and the second is positive semidefinite.
\par\noindent\textbf{Step~4.} For (iii), nominal weights span $(10^{-3},\bar\lambda)$ with $\bar\lambda=\exp(e^{-5}\ln1000)\approx1.0476$ (Section~\ref{supp:sec-actuators}). Thus proposed measurement variances $R_{\mathrm{net},i}=R_i/\lambda_i$ span $(R_i/\bar\lambda,10^3R_i)$. For $s_R=1$ the gate can reduce variance by at most about 4.55\%. Without triggering, the executed variance equals $R_{\mathrm{net},i}$, so set $R_{\mathrm{net},i}=R^*_i$. When triggered, \eqref{supp:eq-guard} gives executed variance $\max\{R_{\mathrm{net},i},\,u_i^2/c^2-a_i\}$. If $R^*_i\ge u_i^2/c^2-a_i$, choosing $R_{\mathrm{net},i}=R^*_i$ again gives $R^*_i$, hence $\lambda^{\mathrm{act}}_i=\lambda^*_i$.\hspace*{\fill}\nobreakspace\IEEEQEDhere
\end{IEEEproof}
The proposition establishes existence of an executable optimum for one step. Training determines how closely policy weights approach it over histories. Section~{\mbox  {V-C}1} of the main text compares the learned effective gate with the resulting reference. Conversely, if the guardrail variance floor exceeds $R^*_i$, the posterior mean is unattainable at that step. For example, on one axis with $a_i=R_i=\sigma_i^2=1$ and $u_i=200$, $\lambda^*_i=1$ but the guardrail requires variance at least 3.

\subsection{Training}
\label{supp:sec-training}

This subsection gives the nominal model, losses, and perturbation-sample settings used for training in Section~{\mbox  {III-E}} of the main text. The nominal training model is the $\Delta t=1\,\mathrm s$ continuous white-noise acceleration model:
\begin{equation}
\begin{gathered}
\bm F=\begin{bmatrix}\bm I&\Delta t\,\bm I\\ \bm 0&\bm I\end{bmatrix},\qquad
\bm Q_0=q\begin{bmatrix}\frac{\Delta t^3}{3}\bm I&\frac{\Delta t^2}{2}\bm I\\[0.5ex] \frac{\Delta t^2}{2}\bm I&\Delta t\,\bm I\end{bmatrix},\\
\bm R_0=\sigma_{R,\mathrm{train}}^2\bm I,
\end{gathered}
\label{supp:eq-nominal}
\end{equation}
where $q=0.5$ and $\sigma_{R,\mathrm{train}}=10$\,m. The initial state is $\bm x_0=[0,0,10,10]\T$ and the initial estimate is $\xh_0\sim\mathcal N(\bm x_0,\Pm_0)$; with probability 25\%, $\Pm_0$ is the training reference $\Pm_{\mathrm{ref,train}}=\diag(10^4,10^4,100,100)$, and with probability 75\% it is built from log-uniform draws $\sigma_p\in[3,300]$\,m and $\sigma_v\in[1,30]$\,m/s. Training data are sampled online on the GPU from the family prior, without the guardrail. The optimizer is AdamW~\citep{loshchilov2019adamw} (weight decay 0.01, learning rate $10^{-3}$ with cosine annealing, gradients of the policy network and the calibration head clipped separately to 1.0), with batch size 2048 (microbatch 1024), $T=400$, TBPTT length 100, and 6400 updates; the network runs in FP32 and the KF in FP64.

\paragraph{Loss}
Let $\bm e_k=\bm x_k-\xh^+_k$. The trajectory loss is
\begin{equation}
\mathcal L=\mathcal L_{\mathrm{nll}}+\mathcal L_{\mathrm{mse}}+0.5\mathcal L_{\mathrm{lab}}+0.1\mathcal L_{\mathrm{reg}}+0.5\mathcal L_s+\mathcal L_{\mathrm{cal}},
\label{supp:eq-loss}
\end{equation}
where the primary loss is the Student-$t$ negative log-likelihood ($\nu=5$, which bounds the gradients of outlier trajectories):
\begin{equation}
\mathcal L_{\mathrm{nll}}=\sum_k\Bigl[\frac{\nu+n}{2}\log\Bigl(1+\frac{\bm e_k\T(\Pm^+_k)^{-1}\bm e_k}{\nu}\Bigr)+\frac12\log\det\Pm^+_k\Bigr].
\label{supp:eq-lnll}
\end{equation}

$\mathcal L_{\mathrm{nll}}$ supervises both the estimate and $\Pm^+$. The other primary loss, $\mathcal L_{\mathrm{mse}}=\sum_k\|\bm e_k\|^2/100$, is scaled by $100=\sigma_{R,\mathrm{train}}^2$, and its population minimizer is the posterior mean (Proposition~\ref{supp:prop-bayes}(i)).

$\mathcal L_{\mathrm{lab}}$ is the binary cross-entropy against the simulated contamination indicators, with predicted probabilities converted from the action: $p_i$ per measurement channel and $p$ for the process,
\begin{equation}
\begin{aligned}
p_i&=\epsilon+(1-2\epsilon)\,\mathrm{clip}(1-\lambda_i,0,1),\\
p&=\epsilon+(1-2\epsilon)\,\mathrm{clip}\Bigl(1-\frac{1}{\max(\alpha_p,\alpha_v)},0,1\Bigr),
\end{aligned}
\label{supp:eq-llab}
\end{equation}
where $\epsilon=10^{-3}$; for $\lambda_i>1$ this term has zero gradient with respect to $\lambda_i$. $\mathcal L_{\mathrm{reg}}$ penalizes $\|\log\bm\lambda\|^2+\|\log\bm\alpha\|^2$ on clean steps.

$\mathcal L_s$ supervises the slowly varying scales on uncontaminated steps only:
\begin{equation}
\begin{aligned}
\mathcal L_s&=\sum_k c^{\mathrm{v}}_k\sum_{i=1}^2\bigl(\log s_{R,k}-\log r^{\mathrm{scale}}_{k,i}\bigr)^2\\
&\quad+\sum_{k<T} c^{\mathrm{w}}_{k+1}\Bigl(\log s_{Q,k}-\frac{1}{4}\sum_{j=1}^4\log q^{\mathrm{scale}}_{k+1,j}\Bigr)^2,
\end{aligned}
\label{supp:eq-lscale}
\end{equation}
where the clean indicators $c^{\mathrm{v}}_k=1$ and $c^{\mathrm{w}}_{k+1}=1$ mark an uncontaminated measurement at step $k$ and uncontaminated process noise at step $k+1$, respectively. $\mathcal L_{\mathrm{cal}}$ trains only $\bm\gamma$ on stop-gradient ($\mathrm{sg}$) errors and covariances, excluding trajectories of family F5. For an unconstrained shared scalar $\bm\gamma$, the optimum sets mean NEES to $n$ (\eqref{supp:eq-gamma}). This motivates our design. In practice $\bm\gamma$ comprises two bounded block coefficients (Section~\ref{supp:sec-actuators}), with loss

\begin{equation}
\begin{aligned}
\mathcal L_{\mathrm{cal}}&=\frac{1}{2}\sum_k\Bigl(\mathrm{sg}(\bm e_k)\T(\Pm^{\mathrm{rep}}_k)^{-1}\mathrm{sg}(\bm e_k)\\
&\qquad\qquad+\log\det\Pm^{\mathrm{rep}}_k\Bigr),\\
\Pm^{\mathrm{rep}}_k&=\bm\Gamma_k^{1/2}\,\mathrm{sg}(\Pm^+_k)\,\bm\Gamma_k^{1/2}.
\end{aligned}
\label{supp:eq-lcal}
\end{equation}

\paragraph{Perturbation-sample training}
\label{supp:sec-counterex}
The 15 families include measurement bias but no estimate perturbations. With probability $p_{\mathrm{push}}=0.03$ ($p_{\mathrm{bias}}=0$), PolicyKF adds an offset to the posterior position after the update at step $t_p\sim U[50,350]$; the offset has a uniform direction and a log-uniform magnitude in $[2,20]\sigma_R$, and the true state is unchanged. With probability 0.5, $\Pm^+$ is also multiplied by a log-uniform factor in $[0.01,1]$. For 20 steps after the estimate perturbation, $\mathcal L_{\mathrm{lab}}$, $\mathcal L_{\mathrm{reg}}$, and $\mathcal L_s$ are masked, leaving only NLL and MSE as supervision (Section~\ref{supp:sec-push}; Section~{\mbox  {V-C}2} of the main text).

\subsection{Definitions of the Bayes References}
\label{supp:sec-bayesref}

This subsection defines the three numerical Bayes references used as error references in Section~{\mbox  {IV-C}} of the main text and Section~\ref{supp:sec-gap}, together with the analytic references used in Section~\ref{supp:sec-gate} to explain the shape of the measurement weight. All three numerical Bayes references use only PolicyKF's causal inputs $\mathcal I_k$ (measurements up to step $k$, the nominal model, and the initial values) and approximate the conditional mean $E[\bm x_k\mid\mathcal I_k]$, the MSE-optimal estimate (Proposition~\ref{supp:prop-bayes}(i)); they differ in how much noise information is known:
\begin{suppitems}
\item[$\bullet$] GPB-$\ell$ keeps the branch history of the last $\ell$ steps and moment-matches older history at each step ($\ell=0,1$ give GPB1 and GPB2). The GPB2 of the main text is built on the i.i.d.\ two-sided mixture subclass with a $3\times3$ grid over $p\times\kappa$; the multiple-model bank on the 15 families does not specify family labels.
\item[$\bullet$] R-prior approximates $E_C[\bm x_k\mid\mathcal I_k]$ on the same subclass $C$ with a $5\times5$ grid and finite look-back.
\item[$\bullet$] R-gen approximates $E_{P_{\mathrm{gen}}}[\bm x_k\mid\mathcal I_k,\vartheta_{\mathrm{gen}}]$ with the known generator parameters $\vartheta_{\mathrm{gen}}$.
\end{suppitems}

\paragraph{Conditional Bayesian gate and parameter-marginalized reference}
Consider a Gaussian prediction $\mathcal N(\xh^-,\Pm^-)$ with $\bm H\Pm^-\bm H\T=a\bm R$ and whole-measurement contamination independent of the state,
\begin{equation}
\bm v\sim(1-p)\,\mathcal N(\bm 0,\bm R)+p\,\mathcal N(\bm 0,\kappa\bm R).
\label{supp:eq-contam}
\end{equation}
Let $r$ be the norm of the innovation whitened by the clean branch ($r=\sqrt d$ under the identity action). The posterior probability of the clean branch is
\begin{equation}
\begin{gathered}
\pi_c(r)=\Bigl[1+\frac{p}{1-p}\,t^{-m/2}\exp\Bigl\{\frac{(1-t^{-1})\,r^2}{2}\Bigr\}\Bigr]^{-1},\\
t=\frac{a+\kappa}{a+1}.
\end{gathered}
\label{supp:eq-pic}
\end{equation}
The posterior mean of the two branches is the posterior-weighted sum of the branch KF corrections (Gaussian-sum filtering~\citep{barshalom2001}). By Proposition~\ref{supp:prop-lamstar}, this sum equals the correction of a single KF with measurement covariance $\bm R/\lambda_B$:
\begin{equation}
\lambda_B=\frac{g}{1-ag},\qquad g=\frac{\pi_c}{a+1}+\frac{1-\pi_c}{a+\kappa}.
\label{supp:eq-lamB}
\end{equation}
The reference curves use the steady state $a=0.456534$, $m=2$, $p\in\{0.01,0.05,0.20\}$, and $\kappa\in\{50,1000,2000\}$; the half-value points of the nine curves are 3.08--4.79. The parameter-marginalized reference draws $p$ and $\kappa$ from the F1 prior ($p\sim U[0.01,0.20]$, $\bar p=0.105$; $\log\kappa\sim U[\log 50,\log 2000]$) and does not update it with history. Let
\begin{gather*}
L_c=e^{-d/2},\qquad L_o=t_\kappa^{-m/2}e^{-d/(2t_\kappa)},\\
J_0=E_\kappa[L_o],\qquad J_1=E_\kappa[L_o/(a+\kappa)],
\end{gather*}
where $E_\kappa$ uses Simpson quadrature over 512 intervals; then
\begin{equation}
\begin{aligned}
g_{\mathrm{F1}}&=\frac{(1-\bar p)L_c/(a+1)+\bar pJ_1}{(1-\bar p)L_c+\bar pJ_0},\\
\lambda_B^{\mathrm{F1}}&=\frac{g_{\mathrm{F1}}}{1-ag_{\mathrm{F1}}},
\end{aligned}
\label{supp:eq-lamF1}
\end{equation}
and both references are compared with the effective gate in Section~\ref{supp:sec-gate}.

\section{Evaluation Protocol}
\label{supp:sec-setup}
This section details data, model sizes, metrics, baseline tuning, and perturbations for Section~{IV} of the main text.

\subsection{Data}
\label{supp:sec-scenarios}
The main datasets of Table~{III} of the main text are given by Table~\ref{supp:tab-families} and Table~\ref{supp:tab-scenarios}. The former lists the 15 training-prior families, each with 1024 runs and $T=400$; the latter lists the eight benchmark scenarios, each with 1000 tuning runs and 1000 evaluation runs on disjoint seeds.

\begin{table*}[!t]
\centering
\caption{The 15 noise families of the training prior and their sampling weights}
\label{supp:tab-families}
\footnotesize
\setlength{\tabcolsep}{4pt}
\begin{notetabular}{@{}l>{\raggedright\arraybackslash}p{0.23\linewidth}>{\raggedright\arraybackslash}p{0.42\linewidth}>{\raggedright\arraybackslash}p{0.15\linewidth}r@{}}
\toprule
Family & Mechanism & Parameter range & Source & Wt.\\
\midrule
\multicolumn{5}{@{}l}{\emph{Mechanisms targeted by individual published filters}}\\
F1 & Gaussian-mix.\ meas.\ outliers & $p\in[0.01,0.2]$, $\kappa\in[50,2000]$ & \citep{huang2017rstkf,huang2021similarity} & 4.5\\
F2 & Same as F1, process noise & Same as F1 & \citep{huang2019kld,bai2022aorse} & 4.5\\
F3 & Per-channel meas.\ outliers & Independent per channel, same as F1 & \citep{huang2022morkf} & 4.5\\
F4 & Piecewise two-sided rates & 3--4 seg., $p\in[0,0.3]$, $\kappa\in[50,1000]$ & \citep{huang2019gstm} & 4.5\\
F5 & Meas.\ bias steps and ramps & 1--3 changes, amplitude $[0.5,5]\sigma_R$ & \citep{huang2020lspbias} (steps) & 4.5\\
F6 & Colored heavy-tailed meas. & AR(1) $[0.2,0.8]$, driving noise replaced by F1 Gaussian mixture (Student-$t$ in original) & \citep{huang2017colored} & 4.5\\
F7 & Slow $Q$, $R$ scales & Cosine-mod., mean $[0.1,10]$, depth $\le0.5$ & \citep{huang2018novel} & 2.25\\
F12 & Same as F7, wider range & Mean multiplier $[0.05,100]$ & \citep{huang2018novel} & 2.25\\
F8 & Occasional skewed outliers & $p\in[0.05,0.2]$, $|\delta|\le3\sigma_R$, dof $[3,10]$ & \citep{bai2022nsm} & 4.5\\
\midrule
\multicolumn{5}{@{}l}{\emph{Temporal unfolding or superposition of these mechanisms}}\\
F10 & Two-sided outliers + F5, F6, or F7 & Two-sided outliers as F1; added component as above & -- & 4.5\\
F10m & Same as F10 in main training mixture & Same as F10 & -- & 10\\
F11 & Within-run rate switching & 2--3 seg., $p=0$ (40\%) or $[0.002,0.2]$ & -- & 13.5\\
F13 & Persistent burst contam. & $p\in[0.02,0.2]$, mean len.\ 2--40 steps & -- & 13.5\\
F14 & $Q$, $R$ scale steps & Multiplier $[2,32]$, up or down & -- & 4.5\\
\midrule
\multicolumn{5}{@{}l}{\emph{Clean noise}}\\
F9 & Nominal Gaussian noise & -- & -- & 18\\
\bottomrule
\end{notetabular}
\tabnote{Wt.: sampling weight (\%). $p$: contamination rate; $\kappa$: outlier variance multiplier (log-uniform); ``two-sided'': process and measurement noise. F12 is a wider-range version of F7 and is therefore listed right after it. When F10m is specified alone, it contains only two-sided outliers.}
\end{table*}

\begin{table*}[!t]
\centering
\caption{Benchmark scenarios and the filters published with them}
\label{supp:tab-scenarios}
\footnotesize
\setlength{\tabcolsep}{4pt}
\begin{notetabular}{@{}l>{\raggedright\arraybackslash}p{0.29\linewidth}r>{\raggedright\arraybackslash}p{0.46\linewidth}@{}}
\toprule
ID & Filter published with the scenario & $T$ & Noise mechanism\\
\midrule
B1 & ASTF~\citep{huang2019kld}; RSTKF & 100 & process (5\%) and meas.\ (5\%) outliers, $\times1000$\\
B2 & SSMKF, SSMKF-S~\citep{huang2021similarity} & 200 & process (5\%, $\times100$) and meas.\ (5\%, $\times500$) outliers\\
B3 & AORSE~\citep{bai2022aorse} & 200 & process (5\%) and meas.\ (10\%) outliers, $\times1000$\\
B4 & RSTKF, fixed/adaptive~\citep{huang2017rstkf} & 100 & process (5\%, $\times100$) and meas.\ (10\%, $\times100$) mixture outliers\\
B5 & SWRKF~\citep{zhu2022swrkf} & 5000 & process and meas.\ outliers (10\% each, $\times100$), long horizon\\
B6 & MORKF~\citep{huang2022morkf} & 1000 & proc./meas.\ (3\% each, $\times300$/$\times500$), then per-axis rates\\
B7 & mixture KF (``mixSTKF'')~\citep{bai2021htm}; STKF & 1000 & as B4, piecewise nominal ($\bm Q\times20/50,\bm R\times10/15$), public code\\
B8 & GSM (GHSST/GHVG)~\citep{huang2019gsm} & 100 & proc.\ (10\%, $\times100$); per-step skewed-mixture meas.\ (mean +1.9\,m, OOD)\\
\bottomrule
\end{notetabular}
\tabnote{Names match tables; citations give source/generator; $T$: original horizon; $\times$: nominal covariance multipliers.}
\end{table*}

The temporal structure set has 10 conditions at two horizons ($T\in\{200,1000\}$), 20 units in total, with 1000 runs per unit (row names of Fig.~{5} of the main text in parentheses):
\begin{suppitems}
\item[$\bullet$] C1a--C1d (Persistent): F13 persistent contamination, on long measurement, short measurement, long process, and short two-sided bursts, $p=0.10$, mean burst length 5/20 steps, $\kappa\in\{100,1000\}$, one-sided/two-sided;
\item[$\bullet$] C2a--C2c (AR(1) noise): F6, AR(1) coefficient $0.5$/$0.8$, $p\in\{0.01,0.10\}$, $\kappa\in\{50,1000\}$;
\item[$\bullet$] C3a--C3c (Scales): C3a and C3c are cosine scales of F7/F12, $c_0+c_1\cos(\pi(k+1)/T)$ (Cosine, Wide cos.), with $Q$ at $3\pm1.5$/$50\pm10$ and $R$ at $0.3\pm0.15$/$0.1\pm0.02$; C3b is the asynchronous step of F14 (Async.\ step), $Q:1\to16$ and $R:8\to1$.
\end{suppitems}
The out-of-family set has 12 conditions and 24 units ($T\in\{200,1000\}$, 1000 runs per unit; figure group and row names in parentheses):
\begin{suppitems}
\item[$\bullet$] O1a/b (Heavy tails: Student-t, Infinite var.): Student-$t$ noise, measurement dof 3/1.5, process dof 3;
\item[$\bullet$] O2a/b (Correlated: 0.7, 0.95): correlated outliers, correlation 0.7/0.95, $p=0.1$, $\kappa=300$;
\item[$\bullet$] O3a/b (Turns: Mild, Hard): coordinated turns, $\omega\in[0.02,0.05]$ or $[0.08,0.15]$\,rad/s, 2/6 segments of 20--60 steps each;
\item[$\bullet$] O4a/b (Range R: Mild, Strong): range-dependent $R$, multiplied by $1+\|\bm p\|/d_0$, $d_0=2000/500$\,m;
\item[$\bullet$] O5a/b (Ghost: Mild, Strong): ghost multipath, probability 0.02, duration 5/20 steps, offset 100/300\,m;
\item[$\bullet$] O6a/b (Sequential, 2 families or 3 families) feature sequential switching, F13$\to$F6, optionally followed by F7.
\end{suppitems}
The long-horizon set runs F1, F2, F11, and F13 for $10^4$ and $10^5$ steps, with 64 runs each.

The data are split into training, tuning, and evaluation sets (Table~{III} of the main text), and online training shares no seeds with evaluation. The tuning sets serve baseline tuning and fine-tuning: each benchmark is split into 800 training and 200 held-out runs, 15-family tuning uses 64 runs for each family, and WoLF uses 256 runs per scenario.

\subsection{Composite Noise Set}
\label{supp:sec-composite}
The composite noise set (Table~{III} of the main text) combines multiple mechanisms per trajectory. Its main part comprises 11 conditions at two horizons ($T\in\{200,1000\}$) yielding 22 units, plus 6 units of version O below, for 28 units in total of 1000 trajectories each. We designed this set after completing the evaluation set, retaining all frozen parameters for PolicyKF and the 54 baseline configurations. We generated separate trajectories with fresh seeds and evaluated once. The first five conditions use fixed combinations.
\begin{suppitems}
\item[$\bullet$] U1 (sequential) divides time into thirds with O1a Student-$t$ measurement noise (3 degrees of freedom), O2a correlated contamination, and O3a mild turns, respectively. Turns occur only in the last third.
\item[$\bullet$] U2 (sequential) applies F13 persistent measurement contamination, O4a range-dependent $R$, then O1b Student-$t$ process and measurement noise (3 and 1.5 degrees of freedom).
\item[$\bullet$] U3 (simultaneous) schedules hard turns as in O3b throughout, adding F6 process noise and colored measurement noise.
\item[$\bullet$] U4 (simultaneous) generates O2a correlated measurement contamination (correlation 0.7, $p=0.1$, $\kappa=300$), then multiplies measurement variance by $(1+\|\bm p\|/2000)^2$ as in O4a.
\item[$\bullet$] U5 (simultaneous) combines F7 slowly varying process and measurement noise with F13 persistent measurement contamination, multiplying measurement noise by $\sqrt{1000}$ at contaminated steps.
\end{suppitems}
The last three conditions draw mechanisms randomly per trajectory from a mechanism library: S contains 8 training-family mechanisms F1, F2, F5, F6, F7, F8, F13, and F14; A adds 5 out-of-family mechanisms O1a, O1b, O2a, O3a, and O4a; and O contains only 8 out-of-family mechanisms O1a, O1b, O2a, O2b, O3a, O3b, O4a, and O4b (definitions as in Section~\ref{supp:sec-scenarios}). Version O was added after evaluating S and A, with parameters likewise frozen and evaluated once.
\begin{suppitems}
\item[$\bullet$] U6 (random sequencing) draws 4--6 mechanisms uniformly and assigns them to segments in random order. Each segment lasts at least $T/10$ steps. Random cuts allocate the remaining steps. Adjacent segments overlap randomly by up to 20\% of the shorter length.
\item[$\bullet$] U7 (continuous superposition) draws 4 mechanisms without replacement and applies all throughout. Version A redraws if all belong to training families.
\item[$\bullet$] U8 (random switching) draws 6 mechanisms without replacement. Independent two-state Markov chains switch each mechanism on and off (initial on probability 1/3, off transition $8/T$, on transition $4/T$). If more than 4 are on, we randomly deactivate the excess. All may be off.
\end{suppitems}
Mechanisms retain the formulas and parameter ranges of the training prior families and out-of-family set. We draw parameters independently per mechanism and trajectory and apply them only at active steps. Mechanisms on the same side (process or measurement) scale noise jointly by multiplying variance factors. F6 colored and F8 skewed measurement noise each replace the Gaussian base. When both are active, F6 supplies the base and F8 only the variance factor. F5 adds measurement bias after scaling. O2a transforms the current measurement base to induce correlation, so replacing the base can shift the actual correlation from 0.7. O3a places turns lasting 20--60 steps in each continuous active window. O4a multiplies measurement variance by the range factor after propagating the true state. We seed with \texttt{SeedSequence([0x4F4F464556414C30, 0xD2, $c$, $T$, $j$])}. Condition index $c$ runs from 0--4 for U1--U5 and 5--10 for U6-S, U6-A, U7-S, U7-A, U8-S, U8-A. Index $j$ identifies blocks of 64 trajectories (16 blocks per unit, 40 trajectories in the last); the three conditions of version O use separate independent seeds.

\subsection{Model Sizes and Reporting Conventions}
\label{supp:sec-conventions}
The three PolicyKF model sizes in Section~{\mbox  {IV-C}} of the main text are W16-L2, W32-L2, and W64-L2. They retain $b$ and train with estimate perturbation samples at rate 0.03 (Section~\ref{supp:sec-counterex}). Each uses 5 seeds (1101--1501) and guardrail $c=100$ at inference. Other sizes and versions of these three sizes trained without perturbation samples use two seeds (1101, 1201). Ranges $a$--$b$ span seeds and, where indicated, scenarios or families. Benchmark results use the evaluation set.

\subsection{Metrics and Statistical Conventions}
\label{supp:sec-selection}
This subsection matches Section~{\mbox  {IV-A}} of the main text. Let $\bm e^{p}_{j,k}$ be the position error of run $j$ at step $k$ and $N$ the number of runs. Position ARMSE is the time average of the cross-run RMSE:
\begin{equation}
\mathrm{ARMSE}=\frac1T\sum_{k=1}^T\Bigl(\frac1N\sum_{j=1}^N\|\bm e^{p}_{j,k}\|^2\Bigr)^{1/2}.
\label{supp:eq-armse}
\end{equation}
Consistency is computed from the position block of the reported covariance $\Pm^{\mathrm{rep}}$, reporting ANEES/2 (position NEES averaged over trajectories and time, divided by its dimension 2; ideal 1) and 95\% coverage. A run diverges if its state becomes non-finite or its position RMSE over the last 50 steps exceeds 100\,m; diverged runs are retained, with non-finite values counted as infinite. The recovery criterion is given in Section~\ref{supp:sec-push-protocol}; wins and losses compare seed-mean ARMSE with PolicyKF.

Baseline parameters are tuned on the tuning sets and then frozen. Every method runs once on the evaluation data, after which the minimum and median ARMSE of the 54 baseline configurations are taken per unit. The ARMSE ratios in Figs.~{3}, {4}, and~{5} of the main text all use that unit's minimum as denominator. Retrospective selection favors the baselines while PolicyKF remains fixed. Both the minimum and median retain finite divergent trajectories, while any non-finite trajectory excludes that entire configuration on that unit. Qualifying configurations are equally weighted, averaging the two middle values when their count is even. Intervals are paired per-run bootstrap 95\% percentile intervals of seed-mean ARMSE ratios ($B=10^4$, equal weights, no multiple-comparison correction).

\subsection{Baselines and Their Tuning}
\label{supp:sec-baseline-scope}
\paragraph{VB filters}
Tuning uses multi-fidelity TPE warm-started from the authors' defaults and previously tuned parameters: candidates are screened on a few runs and then evaluated on the full tuning set; when the top 5 are statistically indistinguishable, the one closest to the defaults is chosen. The budget is at most 600 trials (at most 200 for B5 SWRKF and the B7 heavy-tailed mixture KF; tuning stops early once 200 trials are reached and the last 100 improve by less than $0.5\%$), and the objective is position ARMSE. The authors' code has 21 default-parameter entries, two of which share the same recursion, giving 20 distinct default recursions; tuning yields one parameter set per filter, 18 in total.

\paragraph{Huber-KF}
Huber-KF applies IRLS to whitened residuals with threshold $1.345$ and at most 50 iterations~\citep{huber1964,karlgaard2007huber}.

\paragraph{NUV-OIKF and MCKF}
\label{supp:sec-oikf-mckf}
OIKF uses the official code (AM with 9 inner iterations by default; EM results are listed separately). MCKF defaults to $\sigma=2$, tolerance $10^{-6}$, and at most 1000 iterations, with numerical failures counted as non-finite; only the number of inner iterations or the kernel bandwidth is tuned.

\paragraph{Tuning against the 15 training-prior families (15-family tuning)}
\label{supp:sec-prior-tuned}
The 8 best per-scenario tuned VB filters, NUV-OIKF, and MCKF are tuned on the 15 training-prior families (64 runs per family, $T=400$, fresh seeds); the objective is the geometric mean of the ARMSE ratio to the nominal KF under stratified bootstrap. Each method runs 200--600 TPE trials. The tuned methods are evaluated once, with results in Table~\ref{supp:tab-prior}, Table~{V} of the main text, and Section~\ref{supp:sec-ood}.

\paragraph{Learned and closed-form baselines}
\label{supp:sec-learned}
The three learned baselines in Table~{V} of the main text keep the authors' code and are trained with PolicyKF's sampler for up to 6400 updates per seed (3 seeds, learning rate chosen in a pilot, best checkpoint of the main phase). Adaptive KalmanNet does not converge, and one KalmanNet seed stops early at update 4534 on non-finite gradients, using its best checkpoint before stopping. WoLF~\citep{duran2024wolf} uses 256 runs per scenario and tunes only $c$ over 32 candidates (31 log-spaced points in 0.5--200\,m plus the example value $c=2$ from the official code) (Section~\ref{supp:sec-learned-res}).

\paragraph{Excluded learned filters}
\label{supp:sec-baseline-excluded}
RKFNet~\citep{hao2024rkfnet} and NDR-SHKF~\citep{majewski2026ndrshkf}, which also modulate robust filtering with neural networks, are excluded from the comparison. Searches of the paper page, authors' homepages, and GitHub as of 2026-12 found no public code for NDR-SHKF, preventing reproduction from the authors' implementation. RKFNet embeds a network inside a VB filter for heavy-tailed measurement noise; the public code found in the same search contains only trajectory generation for a Singer maneuver model and cannot be applied as-is to our scenarios.

\subsection{Perturbation-Recovery and Bias-Step Protocols}
\label{supp:sec-push-protocol}
Perturbation-recovery tests run paired 200-step trajectories with identical random numbers and apply a perturbation after step 100. There are three noise backgrounds, N0 (Gaussian), N1 (measurement contamination $p=0.05,\kappa=1000$), and N2 (process contamination 0.05, measurement contamination 0.10), and five perturbations: P1a/b scale the process noise by $\sqrt{100}$ or $\sqrt{1000}$, P2a/b offset the estimated position by 50 or 200\,m with the true state unchanged, and P3 likewise offsets it by 50\,m and shrinks the covariance to 1\%. Their combinations give 15 units with 256 runs each. A run is unrecovered if, within 100 steps, its paired excess squared error never stays below 10\% of the peak for 3 consecutive steps. Bias-step tests add a 50 or 200\,m bias from step 100 and report the ARMSE over the following 101 steps.

\section{Supplementary Experiments and Mechanisms}
\label{supp:sec-impl}
\subsection{Results Under the Training Prior and Per-Step Timing}
\label{supp:sec-prior}
The 15 families of Fig.~{3} of the main text are defined in Table~\ref{supp:tab-families}, with 1024 runs per family and $T=400$; Table~\ref{supp:tab-prior} gives the exact values. The comparator is the per-family best of the 54 baseline configurations, selected once post hoc by ARMSE: 21 default VB filters (20 distinct), 18 tuned VB filters, 13 NUV-OIKF and MCKF configurations, the nominal KF, and Huber-KF. In the divergence columns, ``Best'' is this comparator, ``Median'' is the median over the 54 configurations, and PolicyKF takes the maximum five-seed mean across the three sizes. The ``15-fam.\ tuned'' column gives the lowest ARMSE per family among the 10 comparators retuned on the 15 families (Section~\ref{supp:sec-prior-tuned}). The source filters of F4--F6 and F8 are not in the pool, so the gaps on F5 and F6 include model mismatch.

\begin{table}[!t]
\centering
\caption{Position ARMSE and divergence rate on the 15 training-prior families}
\label{supp:tab-prior}
\scriptsize
\setlength{\tabcolsep}{1.0pt}
\begin{notetabular}{@{}llcccccccc@{}}
\toprule
& \multicolumn{2}{c}{Per-family best} & \multicolumn{3}{c}{PolicyKF, $L=2$} & \multicolumn{3}{c}{Div. (\%)} & 15-fam.\\
\cmidrule(lr){2-3}\cmidrule(lr){4-6}\cmidrule(lr){7-9}
Fam. & Method & ARMSE & W16 & W32 & W64 & Best & Med. & PolicyKF & tuned\\
\midrule
F1 & \TD{tab-prior}{F1} & \TD{tab-prior}{F1pt}\\
F2 & \TD{tab-prior}{F2} & \TD{tab-prior}{F2pt}\\
F3 & \TD{tab-prior}{F3} & \TD{tab-prior}{F3pt}\\
F4 & \TD{tab-prior}{F4} & \TD{tab-prior}{F4pt}\\
F5 & \TD{tab-prior}{F5} & \TD{tab-prior}{F5pt}\\
F6 & \TD{tab-prior}{F6} & \TD{tab-prior}{F6pt}\\
F7 & \TD{tab-prior}{F7} & \TD{tab-prior}{F7pt}\\
F8 & \TD{tab-prior}{F8} & \TD{tab-prior}{F8pt}\\
F9 & \TD{tab-prior}{F9} & \TD{tab-prior}{F9pt}\\
F10 & \TD{tab-prior}{F10} & \TD{tab-prior}{F10pt}\\
F10m & \TD{tab-prior}{F10m} & \TD{tab-prior}{F10mpt}\\
F11 & \TD{tab-prior}{F11} & \TD{tab-prior}{F11pt}\\
F12 & \TD{tab-prior}{F12} & \TD{tab-prior}{F12pt}\\
F13 & \TD{tab-prior}{F13} & \TD{tab-prior}{F13pt}\\
F14 & \TD{tab-prior}{F14} & \TD{tab-prior}{F14pt}\\
\midrule
\multicolumn{3}{@{}l}{Wins vs.\ best (fam.)} & \TD{tab-prior}{winsall} & \multicolumn{4}{c}{}\\
\multicolumn{3}{@{}l}{Wins vs.\ median (fam.)} & 15 & 15 & 15 & \multicolumn{4}{c}{}\\
\multicolumn{3}{@{}l}{Divergences over 15 families} & \TD{tab-prior}{divtot} & \multicolumn{4}{l}{Baseline min.\ \TD{tab-prior}{divmin}}\\
\bottomrule
\end{notetabular}
\tabnote{ARMSE is in m. PolicyKF values average five seeds. $^{\ddagger}$ marks benchmark tuning and bold marks minima. Wins count families where ARMSE is lower than the per-family minimum or median of the 54 configurations. Divergence columns give the baseline at left, the median over 54 configurations, and the maximum across three sizes. Totals over all 15 families show ranges across PolicyKF seeds and the smallest total for any single configuration among the 54 baselines.}
\end{table}

For the three model sizes, all five seeds achieve lower median trajectory RMSE than the per-family best of 54 configurations on 12, 14, and 14 families, respectively. Against the per-family best VB filter with the authors' default parameters, all three sizes win 14 families, of which 13, 14, and 14 are significant under paired per-run bootstrap.

\paragraph{Per-step timing}
\label{supp:sec-timing}
The timings in Table~{IV} of the main text come from three batches covering different methods and scenarios. C implementations of VB filters agree with FP64 references within relative error $10^{-10}$; all batches include initialization, machine load stays $<30\%$, interrupted blocks are retimed in full, and MACs are instrumented (closed form in Eq.~\eqref{supp:eq-mac}). The main batch times the three PolicyKF model sizes interleaved with all default-parameter baselines over the 15 families: on the first 4 trajectories per family, methods run in shuffled order for 7 rounds of 7 repetitions, taking the median per trajectory and then medians over the 4 trajectories and 15 families. By this protocol, the three sizes run faster than 14, 4, and 0 of the 20 default VB recursions, respectively. The tuned batch separately times the 18 scenario-tuned VB configurations for 2 rounds of 7 repetitions per trajectory under the same protocol; repeated anchor timings differ from the main batch by at most 0.53\%, and the three sizes run faster than 6, 2, and 1 of them, respectively. The Bayes-reference batch separately times both types of Bayes references on benchmarks B1--B3 and B5, and the table reports their range across those four scenarios.

Points in Fig.~{4}(b) of the main text likewise come from these three batches: the three model sizes use the main batch's 15-family timings, sharing one value across all four scenarios; the remaining model sizes and both types of Bayes references use the Bayes-reference batch on B1--B3 and B5, excluding B5 for R-prior (B5 uses a 3-step lookback for accuracy and 4 for timing); and the best tuned VB filters use the tuned batch. Each VB filter's runtime and ARMSE correspond to the same parameter set, and the ARMSE ratio uses the same denominator as panel (a). The nominal KF (0.14\,$\mu$s, ARMSE ratio 3.5) and default RSTKF (15\,$\mu$s, ARMSE ratio 6.6) lie outside the plot.

For width $H$ and $L$ layers, per-step multiply-accumulates (MACs, matrix operations only) total
\begin{equation}
3H(23+H)+6(L-1)H^2+8H+32(H+25)+333,
\label{supp:eq-mac}
\end{equation}
where the terms correspond to the first GRU layer, remaining GRU layers, four control heads, calibration head, and KF update plus input features. For $L\ge2$, add $LH$ for LayerNorm. Counts from \eqref{supp:eq-mac} match C instrumentation for all three sizes.

\paragraph{Why small models suffice}
\label{supp:sec-small-model}
This paragraph expands the last paragraph of Section~{\mbox  {V-A}} of the main text. Two factors explain why PolicyKF matches or beats iterative VB filters at comparable cost. Primarily, offline training amortizes inference (main Section~{\mbox  {III-E}2}): the compared VB and statistical-similarity filters iterate online at every step to compute the noise-parameter posterior or auxiliary weights, whereas PolicyKF performs this inference during training and runs one forward pass per step at run time. Second, retaining the analytic KF means the network does not perform fusion itself and needs only to output bounded actions that rescale noise covariances; learning the gain directly degrades every scenario (main Section~{\mbox  {V-C}3}). A small network thus suffices: W32-L2 has about 1/36 as many parameters as Recursive KalmanNet (14{,}058 versus 506{,}538) yet outperforms all learned filters across the board (main Section~{\mbox  {V-B}} and Table~\ref{supp:tab-learned}). This addresses the computational concern raised in the Introduction.

\subsection{Benchmark Scenarios and Gap to the Bayes References}
\label{supp:sec-bench}
Table~\ref{supp:tab-main} gives the values for Fig.~{4}(a) of the main text, and the interval convention is given in Section~\ref{supp:sec-selection}. The per-scenario best baselines on B2, B3, and B6 were tuned on B4, B1, and B5, respectively. The guardrail never triggers on the eight scenarios.

\begin{table*}[!t]
\centering
\caption{Position ARMSE on the eight benchmark scenarios}
\label{supp:tab-main}
\footnotesize
\begin{notetabular}{@{}lrrrrrrrrrrr@{}}
\toprule
& \multicolumn{2}{c}{54 configs} & & \multicolumn{2}{c}{VB} & \multicolumn{3}{c}{PolicyKF, $L=2$} & \multicolumn{3}{c}{Bayes ref.}\\
\cmidrule(lr){2-3}\cmidrule(lr){5-6}\cmidrule(lr){7-9}\cmidrule(l){10-12}
 & Min. & Med. & KF & def. & tun. & W16 & W32 & W64 & GPB2 & R-pr. & R-gen\\
\midrule
B1 & 13.83 & 72.45 & \TD{tab-main}{r01}\\
B2 & 11.33 & 37.62 & 40.29 & 15.00 & 13.20 & 11.21$^{\dagger}$ & 10.97 & \textbf{10.80} & 10.67 & 10.52 & 10.41\\
B3 & 17.09 & 100.52 & \TD{tab-main}{r03}\\
B4 & 12.70 & 26.59 & \TD{tab-main}{r04}\\
B5 & 11.95 & 25.99 & \TD{tab-main}{r05}\\
B6 & 15.36 & 38.48 & \TD{tab-main}{r06}\\
B7 & 16.37 & 50.50 & \TD{tab-main}{r07}\\
B8 & 2.52 & 4.61 & \TD{tab-main}{r08}\\
\midrule
\multicolumn{6}{@{}l}{Wins vs.\ best (scen.)} & 3 & 5 & 6 & \multicolumn{3}{c}{}\\
\multicolumn{6}{@{}l}{Wins vs.\ median (scen.)} & 8 & 8 & 8 & \multicolumn{3}{c}{}\\
\bottomrule
\end{notetabular}
\tabnote{In m; PolicyKF: five-seed mean. Fig.~{4} of the main text normalizes by the per-scenario minimum of the 54 configurations. The last two rows report the numbers of scenarios where PolicyKF beats the best and median. The two VB columns compare only filters published with each scenario. $^{\dagger}$ indicates that the 95\% interval relative to the per-scenario best includes 1. $^{\ast}$: mismatched; --: undefined; bold: best without noise-family knowledge. Better of NUV-OIKF and MCKF: as KF except B2 (27.22).}
\end{table*}

\paragraph{Gap to the Bayes references}
\label{supp:sec-gap}
This paragraph supports the gaps to R-prior across model sizes in Section~{\mbox  {V-A}} and the within- vs.\ outside-prior discussion in Section~{\mbox  {V-B}} of the main text; the three Bayes references are defined in Section~\ref{supp:sec-bayesref}. Table~\ref{supp:tab-gap} lists the steps from the best per-scenario tuned VB to R-gen on the two hardest scenarios. Training-prior breadth has a cost: a scenario-specific W32-L2 model trained only on each scenario's generator closes most of the gap (the geometric-mean ARMSE of the unified model over the eight scenarios is 12.8\% higher) yet beats the unified model in only 4 of 56 cross-scenario comparisons. A longer mode history also helps: extending the mode history of the causal Bayes filter from one to four steps lowers the ARMSE on B1 and B3 by 4.4\% and 5.2\%. The narrow-prior model in the table, trained only on the GPB2 prior subclass, beats GPB2 on 2 of 5 matched scenarios and is within $0.2\%$ on another 2 (development-pool values; see the table note).

\begin{table}[!htbp]
\centering
\caption{Steps from the best per-scenario tuned VB to the known-generator reference on the two hardest scenarios}
\label{supp:tab-gap}
\footnotesize
\begin{notetabular}{lrr}
\toprule
Step & B1 & B3\\
\midrule
Best per-scenario tuned VB & \TD{tab-gap}{r01}\\
PolicyKF W32-L2 (wide prior) & \TD{tab-gap}{r08}\\
PolicyKF W256-L2 (wide prior) & \TD{tab-gap}{r02}\\
Narrow-prior model (single-layer W256, raw diff.)$^{a}$ & \TD{tab-gap}{r03}\\
GPB-$\ell$, $\ell=1$ (GPB2) & \TD{tab-gap}{r04}\\
W32-L2 specialist (scenario's own generator) & \TD{tab-gap}{r09}\\
GPB-$\ell$, $\ell=2$ & \TD{tab-gap}{r05}\\
GPB-$\ell$, $\ell=4$ (R-prior) & \TD{tab-gap}{r06}\\
R-gen (known generator parameters) & \TD{tab-gap}{r07}\\
\bottomrule
\end{notetabular}
\tabnote{ARMSE in m. $^{a}$: development-pool values, i.e., same-scenario data used during development before the evaluation set was sealed; this model was not run on the evaluation set.}
\end{table}

Among the five matched scenarios, the gap between PolicyKF and GPB2 is largest on B1. Among the mismatched scenarios, PolicyKF beats GPB2 significantly only on B7, where the GPB2 subclass is mismatched. B8's per-step skewed measurement noise lies outside the training prior and its dedicated VB filter is close to R-gen, so none of the three sizes beats GPB2 there; on B3, the mixture tails mismatch the Student-$t$ tails assumed by its VB filter, and PolicyKF leads by the largest margin. On B8 all sizes stay 60.3\%--64.6\% above R-gen; this gap comes from prior coverage.

R-prior is unavailable for the 15 families in the training prior. Section~{\mbox  {V-A}} of the main text therefore uses multiple-model banks with a 1- or 4-step look-back that require no family labels (Section~\ref{supp:sec-bayesref}). W32-L2 stays within 3.3\% of the 1-step bank in ARMSE on 13 families. Its largest deficit relative to the 4-step bank occurs on the standalone F10m family (which contains only two-sided outliers), where ARMSE is up to 9.7\% higher. On F10, where multiple mechanisms overlap, W32-L2 achieves 30\% lower ARMSE than the 4-step bank.

\subsection{Cross-Scenario Transfer, Learned Baselines, and Fine-Tuning}
\paragraph{Single parameter set across scenarios}
\label{supp:sec-transfer-cross}
This paragraph supports Table~{V} of the main text. The default and tuned parameter sets of the 18 VB filters are transferred unchanged to the remaining 7 benchmark scenarios and the 15 families, with only the nominal model replaced. Normalized by the lowest ARMSE among the 54 configurations on the target scenario, each transferred parameter setting takes the median over 126 comparisons, and PolicyKF takes the median over 8 scenarios; wins and losses compare ARMSE on shared runs.

\paragraph{Learned and closed-form baselines}
\label{supp:sec-learned-res}
This paragraph supports Table~{V} of the main text, with the training and tuning of these baselines in Section~\ref{supp:sec-learned}. As Table~\ref{supp:tab-learned} shows, all four baselines have a higher ARMSE than W32-L2 on all eight benchmark scenarios, every difference is significant (no per-scenario paired 95\% interval contains 1; Section~\ref{supp:sec-selection}), and the smallest ARMSE ratio, 1.07, belongs to Recursive KalmanNet; all three learned baselines also leave more unrecovered runs than W32-L2 in perturbation-recovery tests.

\begin{table}[!t]
\centering
\caption{Benchmark ARMSE, perturbation recovery, and long runs of learned and closed-form baselines relative to W32-L2}
\label{supp:tab-learned}
\scriptsize
\setlength{\tabcolsep}{3pt}
\begin{notetabular}{@{}lrcccc@{}}
\toprule
Method & Params & ARMSE ratio & Sig. & Recov. & Long\\
\midrule
KalmanNet & 29{,}088 & 1.24--2.36 & 8/8 & 36--43 & 0.98--1.75\\
Adaptive KalmanNet & 7{,}053 & 1.89--4.54 & 8/8 & 44--59 & 0.84--1.37\\
Recursive KalmanNet & 506{,}538 & 1.07--1.35 & 8/8 & 2--19 & 1.04--1.59\\
WoLF (closed-form) & -- & 1.31--2.66 & 8/8 & 8 & --\\
W32-L2 & 14{,}058 & 1 & -- & 0--1 & 0.98--1.05\\
\bottomrule
\end{notetabular}
\tabnote{ARMSE ratio: min--max over eight benchmarks vs.\ W32-L2 five-seed mean; Sig.: scenarios with paired 95\% CI excluding 1; Recov.: perturbation-recovery tests, unrecovered runs/seed across 15 units (of 3840); Long: $10^5/10^4$-step ratio (F1, F2, F11, F13). Learned: 3 seeds; WoLF: deterministic, global recovery threshold, no long-horizon run; Adaptive KalmanNet includes 1{,}537 hypernetwork params.}
\end{table}

\begin{figure*}[!t]
\centering
\includegraphics[width=\textwidth]{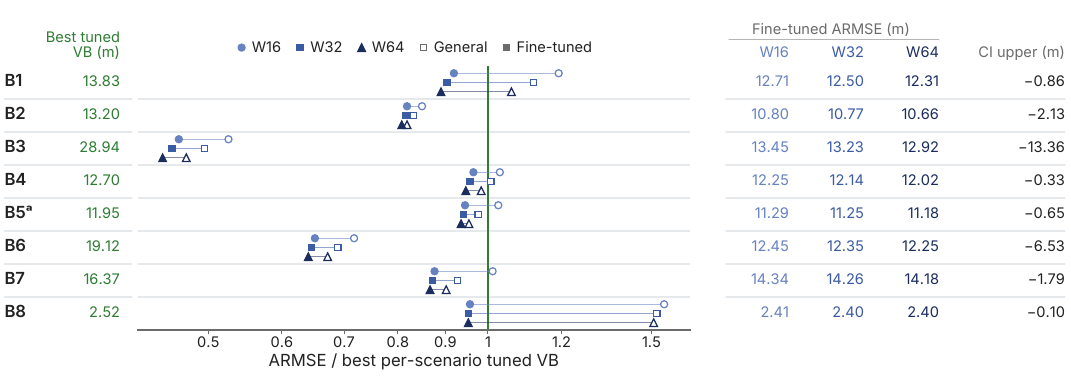}
\caption{Per-scenario fine-tuning on the same tuning set. Position ARMSE of the general (open) and fine-tuned (filled) models at all three PolicyKF model sizes divided by that of the best per-scenario tuned VB; that VB's ARMSE is printed at left and the fine-tuned ARMSE of each model size at right (m). CI upper: upper bound of the paired 95\% interval of fine-tuned minus the best per-scenario tuned VB, maximum over the three model sizes. 1000 evaluation trajectories; five-seed means; general-model ARMSE in Table~\ref{supp:tab-main}. $^{a}$: modified protocol (Section~\ref{supp:sec-finetune}).}
\label{supp:fig-finetune}
\end{figure*}

\paragraph{Per-scenario fine-tuning}
\label{supp:sec-finetune}
This paragraph supports the fine-tuning results in Section~{\mbox  {V-B}} of the main text. Fine-tuning gives PolicyKF the same data used to tune the VB baselines: the 1000 tuning runs of each benchmark scenario. For each of the 15 models across three sizes, we try 6 combinations of learning rate and update limit. We use held-out ARMSE for early stopping and selection, freeze the selected model, and evaluate it once on the evaluation set. Because B5 has 5000-step sequences, training uses one fixed 400-step segment of each tuning run, while selection and evaluation use the full length. Fig.~\ref{supp:fig-finetune} gives the per-scenario results; the interval upper bound is below 0 on every scenario, so all three fine-tuned model sizes significantly beat the best per-scenario tuned VB.

\subsection{Beyond the Training Prior and Long-Horizon Runs}
\label{supp:sec-ood}
This subsection summarizes the units won by each PolicyKF model size in Fig.~{5} of the main text (five-seed means). On the strong ghost multipath unit (Ghost, Strong in the figure), PolicyKF diverges on 639--654 of 1000 runs and every comparator (per-unit best of the 54 configurations, GPB2, nominal KF, Student-$t$, Huber, WoLF, and the 15-family-tuned filters) on 653--680 (Table~\ref{supp:tab-ood}). Larger models trained without perturbation samples (W64-L4, W256-L1, W256-L2, two seeds) likewise diverge on at least 5\% of trajectories in this unit. Their ARMSE ratios to the per-unit best range from 0.98 to 1.03.

\begin{table}[!htbp]
\centering
\caption{PolicyKF beyond the training prior}
\label{supp:tab-ood}
\footnotesize
\setlength{\tabcolsep}{2pt}
\begin{notetabular}{@{}lccc@{}}
\toprule
Units won & W16-L2 & W32-L2 & W64-L2\\
\midrule
Temporal structure (20) vs.\ best & 12 & 13 & 13\\
Temporal structure (20) vs.\ median & 20 & 20 & 20\\
Temporal structure (20) vs.\ GPB2 & 17 & 20 & 20\\
Out-of-family (24) vs.\ best & 10 & 11 & 11\\
Out-of-family (24) vs.\ median & 24 & 24 & 23\\
Out-of-family (24) geom.\ ratio$^{a}$ & 1.00 & 0.96 & 0.98\\
Out-of-family (24) vs.\ GPB2 & 11 & 14 & 14\\
Temporal (20) vs.\ 15-fam.\ tuned & 15 & 17 & 17\\
Out-of-family (24) vs.\ 15-fam.\ tuned & 12 & 16 & 14\\
Composite (28) w/t/l vs.\ best & 16/4/8 & 17/4/7 & 18/3/7\\
Composite (28) vs.\ median & 28 & 28 & 28\\
Composite (28) w/t/l vs.\ GPB2 & 27/0/1 & 27/0/1 & 27/1/0\\
Composite (28) w/t/l vs.\ default VB & 22/0/6 & 23/0/5 & 23/0/5\\
Ghost/Strong divergences & 653.6/651.6 & 652.2/651.2 & 638.8/643.2\\
\midrule
Composite mechanism source & \multicolumn{3}{@{}l@{}}{Condition IDs (main Fig.~{5}, right)}\\
\midrule
\textbf{All out-of-family} & \multicolumn{3}{@{}l@{}}{\textbf{U1, U4, U6-O, U7-O, U8-O}}\\
Mixed & \multicolumn{3}{@{}l@{}}{U2, U3, U6-A, U7-A, U8-A}\\
Training-family only & \multicolumn{3}{@{}l@{}}{U5, U6-S, U7-S, U8-S}\\
\bottomrule
\end{notetabular}
\tabnote{Units where five-seed mean ARMSE beats the retrospective per-unit best or median of 54 configurations, GPB2, or per-unit best 15-family-tuned baseline (Section~\ref{supp:sec-prior-tuned}); on the composite noise set (Section~\ref{supp:sec-composite}), ``vs.\ default VB'' compares against the per-unit best of 21 default VB configurations. Ghost/Strong: divergences/seed out of 1000 runs ($T=1000$/$T=200$). $^{a}$Geom.\ mean ARMSE ratio to per-unit best over 24 units. Composite (28 units: 22 from S, A, U1--U5 + 6 from O): w/t/l by paired per-trajectory bootstrap 95\% CI (upper $<1$: win, lower $>1$: loss, else tie; uncorrected); ``vs.\ median'' uses five-seed mean. Grouping is by fixed combination or candidate library; mixed trajectories may hold one class. All three sizes significantly trail per-unit best on both horizons of U4, U7-O, U8-O and short U1; version-A mechanism breakdown is in Table~\ref{supp:tab-composite-mech}.}
\end{table}

\begin{table*}[!t]
\centering
\caption{W64-L2 error ratios on version A of the composite noise set, grouped by inclusion of correlated contamination O2a and range-dependent $R$ (O4a)}
\label{supp:tab-composite-mech}
\footnotesize
\setlength{\tabcolsep}{4pt}
\begin{notetabular}{@{}lcccccc@{}}
\toprule
& \multicolumn{2}{c}{U6-A (random seq.)} & \multicolumn{2}{c}{U7-A (continuous superpos.)} & \multicolumn{2}{c}{U8-A (random switching)}\\
\cmidrule(lr){2-3}\cmidrule(lr){4-5}\cmidrule(l){6-7}
Included mechanisms & $T=200$ & $T=1000$ & $T=200$ & $T=1000$ & $T=200$ & $T=1000$\\
\midrule
Both O2a and O4a & 0.813 (133) & 0.612 (131) & 0.884 (82) & 1.554 (95) & 0.823 (184) & 0.879 (199)\\
O4a only & 0.825 (267) & 0.656 (251) & 0.811 (286) & 1.016 (243) & 0.822 (266) & 0.851 (278)\\
O2a only & 0.842 (257) & 0.498 (249) & 0.937 (234) & 0.819 (263) & 0.839 (271) & 0.669 (252)\\
Neither & 0.848 (343) & 0.590 (369) & 0.907 (398) & 0.710 (399) & 0.843 (279) & 0.598 (271)\\
\bottomrule
\end{notetabular}
\tabnote{Group median per-trajectory error ratio (trajectory count in parentheses); $<1$ means W64-L2 is more accurate. Each ratio divides W64-L2's five-seed mean time-averaged 2-D position error norm by that of the unit's best baseline (chosen among 54 configurations by full-unit ARMSE without group re-selection) on the same trajectory, differing in aggregation order from Table~\ref{supp:tab-ood}. Grouping uses drawn mechanisms regardless of active intervals; ``only'' distinguishes O2a and O4a while allowing other mechanisms. In U6/U8, active intervals of both may stagger; in U7 other mechanisms also vary, so differences cannot be attributed solely to their interaction.}
\end{table*}

\begin{figure*}[!t]
\centering
\includegraphics[width=\textwidth]{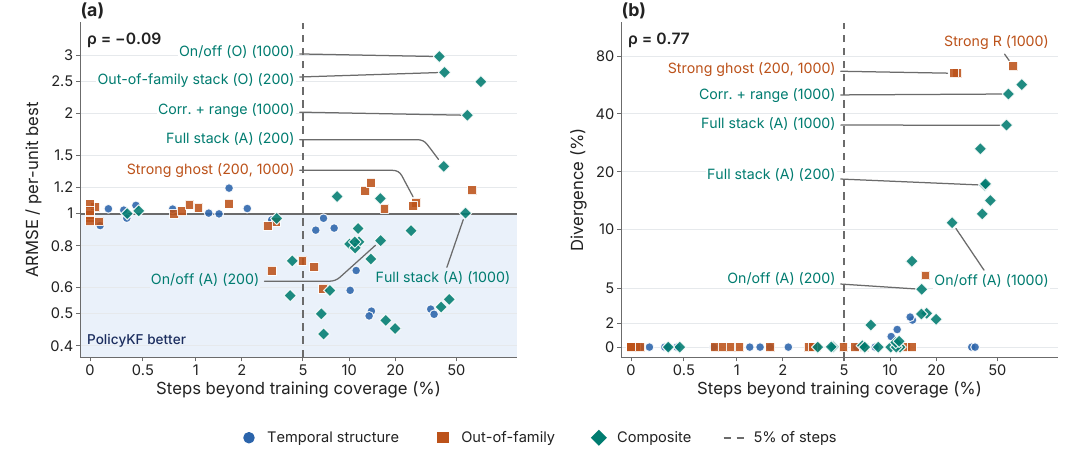}
\caption{W32-L2 performance versus the fraction of steps outside training coverage in each unit. (a)~ARMSE ratio to the per-unit best of 54 baseline configurations. (b)~Divergence rate. The horizontal axis gives the fraction of steps at which the mean distance from the policy input to its 10 nearest neighbors in the reference set exceeds the 95\% quantile of held-out distances. Each point represents one unit, with $T$ in parentheses. The dashed line marks 5\%.}
\label{supp:fig-coverage}
\end{figure*}

\paragraph{Training coverage and divergence}
\label{supp:sec-coverage}
This paragraph supports Section~{\mbox  {V-B}6} of the main text. We measure how far each unit lies outside training coverage using the 23-dimensional policy inputs recorded at each closed-loop step for one W32-L2 seed. We generate 2560 additional 400-step trajectories from the training prior, using 2048 as a reference set and holding out 512 entire trajectories. Starting at step 21, we sample an input every 10 steps, standardize each component using the reference set, and compute the mean Euclidean distance to its 10 nearest neighbors in that set. A step falls outside coverage if this distance exceeds the 95\% quantile of the held-out distances. We estimate the fraction of out-of-coverage steps using 64 trajectories per unit on the temporal structure set and out-of-family set and all 1000 trajectories per unit on the composite noise set. Across the 72 units in these three sets (Fig.~\ref{supp:fig-coverage}), this fraction has a rank correlation of 0.77 with the W32-L2 divergence rate, rising to 0.82 at the 99\% quantile. Nearly all units with divergences fall in the group above 5\%: 26 of the 28 divergent units lie in this group, alongside 14 non-divergent units (40 in total); the remaining 2 are $T=200$ of U2 and U6-A, with fractions around 4\% and divergence rates of 0.02\% each. The fraction exceeds 26\% for strong multipath ghosts, long U4 trajectories, and U7-A. Its rank correlation with the ARMSE ratio to the per-unit best is only $-0.09$, showing that it signals divergence risk rather than determining relative accuracy. Once the filter loses track in closed loop, its inputs can move even farther outside coverage.

\paragraph{Long-horizon operation}
\label{supp:sec-long}
This paragraph supports Section~{\mbox  {V-B}} of the main text. On the 8 long-horizon units (F1, F2, F11, and F13 at $10^4$ and $10^5$ steps), the three PolicyKF model sizes beat the best VB on 6, 8, and 8 units and all beat GPB2 on 4. The normalized median of the raw difference grows from 3.1$\sigma_R$ to 60$\sigma_R$, while the compensated difference stays at 1.10--1.12$\sigma_R$ (Section~\ref{supp:sec-inputs}). Across all model sizes, only one W256-L1 seed and one W32-L4 seed degrade on F11 (ratios 1.23 and 1.08).

\begin{table*}[!t]
\centering
\caption{Perturbation-recovery and bias-step tests and hidden-state probes under three training setups}
\label{supp:tab-push}
\footnotesize
\setlength{\tabcolsep}{4pt}
\begin{notetabular}{@{}lccccccccc@{}}
\toprule
& \multicolumn{4}{c}{Perturbation recovery: unrecovered runs} & \multicolumn{2}{c}{Bias step: ARMSE (m)} & Accuracy & \multicolumn{2}{c}{Hidden-state probe}\\
\cmidrule(lr){2-5}\cmidrule(lr){6-7}\cmidrule(lr){8-8}\cmidrule(l){9-10}
Model & N0/P2a & N0/P3 & N1/P2b & 15 units & 50\,m & 200\,m & $\Delta$ARMSE & Bias $R^2$ & Sep.\ (rand.)\\
\midrule
\multicolumn{10}{@{}l}{\emph{Main models: trained with estimate perturbation samples (3\% per trajectory; 5 seeds, min--max)}}\\
W16-L2 & \TD{tab-push}{m01}\\
W32-L2 & \TD{tab-push}{m02}\\
W64-L2 & \TD{tab-push}{m03}\\
\midrule
\multicolumn{10}{@{}l}{\emph{Ablation: trained without any perturbation samples (2 seeds, per seed)}}\\
W16-L2 & \TD{tab-push}{b01}\\
W32-L2 & \TD{tab-push}{b02}\\
W64-L2 & \TD{tab-push}{b03}\\
\midrule
\multicolumn{10}{@{}l}{\emph{Ablation: retrained without $b$ (without perturbation samples; 2 seeds, per seed)}}\\
W16-L2 & \TD{tab-push}{k01}\\
W32-L2 & \TD{tab-push}{k02}\\
W64-L2 & \TD{tab-push}{k03}\\
\bottomrule
\end{notetabular}
\tabnote{N0/P2a, N0/P3, N1/P2b: unrecov.\ (/256, Section~\ref{supp:sec-push-protocol}); 15 units: sum/seed; step: post-onset 101-step ARMSE (m); $\Delta$ARMSE: eight-benchmark change vs.\ the same-width model trained without perturbation samples; Bias $R^2$: $R^2$ of the true measurement bias read from the hidden state after a bias step, a different readout target from the error direction (Section~\ref{supp:sec-hidden-probe}); Sep.: balanced accuracy (\%) of estimate perturbation versus bias within 20 steps after onset (random network in parentheses). The accuracy interval for No $b$ in Table~{VI} of the main text is the union of the ranges for the three sizes. Another ablation (W64-L4 additionally trained with bias-step samples) is not listed here; see Section~{\mbox  {V-C}2} of the main text.}
\end{table*}

\begin{table*}[!t]
\centering
\caption{Sensor and actuator ablations of W32-L2}
\label{supp:tab-structure}
\footnotesize
\begin{notetabular}{@{}lrrrr@{}}
\toprule
 & Full & KalmanNet inputs & KalmanNet inputs + nominal scaling & Learned gain\\
\midrule
ARMSE mean (m) & 12.18 & 19.88 & 12.55 & 12.95\\
\quad seed range & 12.14--12.24 & 19.61--20.05 & 12.49--12.62 & 12.66--13.32\\
CI (w/l/t) & -- & 0/8/0 & 2/6/0 & 0/8/0\\
Benchmark unit wins (/8) & 5 & 1 & 5 & 5\\
Temporal structure unit wins (/20) & 13 & 5 & 14 & 10\\
Out-of-family unit wins (/24) & 11 & 4 & 11 & 8\\
Temporal div./seed & 68--77 & 278--312 & 91--104 & 80--88\\
Long $10^5/10^4$ & 0.98--1.05 & 0.96--1.88 & 1.00--1.30 & 0.98--1.05\\
Perturb.\ unrecov. & 0.2 & 35.2 & 5.8 & 1.4\\
ANEES/2 $\Pm^{\mathrm{rep}}$ & 0.16--2.22 & 0.28--3.62 & 0.22--1.71 & 1.32--22.50\\
ANEES/2 $\Pm^+$ & 1.01--2.72 & 1.04--23.69 & 1.08--2.44 & 1.32--22.50\\
\bottomrule
\end{notetabular}
\tabnote{ARMSE is averaged over 8 scenarios and 5 seeds. Ranges span seeds and scenarios or families. Confidence intervals (CI) compare each model with the full model ($B=10^4$). The baseline is the best per-scenario tuned VB on benchmarks and the per-unit best of 54 configurations on the temporal structure and out-of-family sets. Divergence counts on the temporal structure set are out of 20000 runs. Unrecovered estimate perturbations sum the means over 15 units (/3840). ANEES/2 divides mean position NEES by the position dimension, 2, and ideally equals 1. Table~{VI} of the main text reports this metric for $\Pm^+$. In that table, ``worse'' indicates a significant loss according to paired bootstrap intervals (CI row here). Brackets in the two inference-time rows span the median retention values for the three sizes.}
\end{table*}

\subsection{Effective Gate, Perturbation Attribution, and Hidden-State Probes}
\label{supp:sec-gate}
This subsection supports Sections~{\mbox  {V-C}1}--{\mbox  {V-C}2} and {\mbox  {V-C}4} and Fig.~{6}(a) of the main text. On held-out states from 11 diagnostic cases (clean, single shock, sporadic outliers, persistent contamination, AR correlation, slow drift, 50/200\,m bias steps and estimate perturbations, and P3; 256 runs each, $T=200$), a piecewise-linear function of the normalized innovation $r$ fits $\log\lambda$ with a held-out $R^2$ (mean over the two components) of 0.70--0.82 for the three model sizes and 0.67--0.74 for the other 8 models. Temporal evidence rescales measurement weights only slightly, leaving the half-weight point nearly unchanged.

Compared with the untruncated analytic references of Section~\ref{supp:sec-bayesref} (Fig.~{6}(a)), the half-weight points of the effective gates of the three sizes (3.63--3.68) nearly coincide with that of the F1-marginalized reference $\lambda_B^{\mathrm{F1}}$ ($r=3.68$); at $r=30$ the effective gates are 0.0041--0.0053 and the reference is 0.0020. The reference has a steeper transition: at $r=6$ it has already dropped to 0.0094, whereas the effective gates are 0.16--0.18, because the effective gate pools several mechanisms. With standard parameters, the Huber weight $\min(1,c_{\mathrm H}/r)$ ($c_{\mathrm H}=1.345$) and Student-$t$ weight $(\nu+2)/(\nu+r^2)$ ($\nu=5$) reach half weight at 2.69 and 3.00, respectively, farther from the reference (3.68) than the learned gates (3.63--3.68).

\paragraph{Probing the closed-loop effective weight}
\label{supp:sec-probe}
The effective gate describes the measurement weight at a single step. The closed-loop effective weight in Fig.~{6}(b) of the main text measures how history changes the filter's response to a new measurement. After three consecutive measurement outliers or a single process shock, we inject a probe measurement with innovation $r$. We project the resulting state correction onto the innovation direction and divide by the corresponding projection for the nominal KF on the same measurement. This ratio captures the joint effect of all actuators, including $\lambda$. We repeat the probe at the same $r$ after a clean history and divide the first ratio by this clean-history ratio. A weight of 1 means that history leaves the response unchanged. A weight above 1 means that history makes the filter trust the measurement more. We normalize $r$ using the nominal KF's steady-state innovation covariance so that the same horizontal coordinate denotes the same probe across histories. In Fig.~{6}(a), the normalization uses the filter's current innovation covariance. We apply the same probe procedure to GPB2.

\paragraph{Perturbation recovery and attribution along unobservable directions}
\label{supp:sec-push}
Table~\ref{supp:tab-push} summarizes the perturbation-recovery, bias-step, and probe results for three PolicyKF model sizes under three training conditions, namely perturbation-sample training (5 seeds), training without perturbation samples, and without $b$ (2 seeds each, no guardrail). On the 15 perturbation-recovery units, the three model sizes beat the best VB on 8, 8, and 10 units.

\begin{figure}[!htbp]
\centering
\includegraphics[width=\columnwidth]{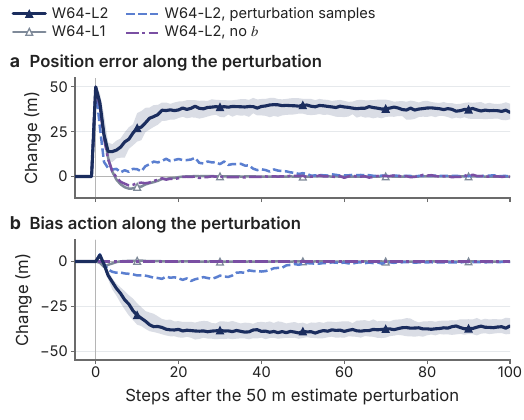}
\caption{A 50\,m estimate perturbation in clean N0 (perturbed minus unperturbed run): (a)~pos.\ error along the perturbation, (b)~bias action. Median (IQR, 2 seeds) over the 95 pairs on which W64-L2 fails to recover.}
\label{supp:fig-mechanism}
\end{figure}

\paragraph{How an estimate perturbation is absorbed into bias}
This paragraph supports the absorbed fraction of the estimate perturbation in Section~{\mbox  {V-C}2} of the main text. Fig.~\ref{supp:fig-mechanism} takes the trajectories on which W64-L2 trained without perturbation samples fails to recover from a 50\,m estimate perturbation in the clean background N0, 95 trajectory--seed pairs in total, and compares the change of each model on these trajectories relative to the unperturbed run with identical random numbers. The absorbed fraction is the change of the bias action along the perturbation direction at step 100, $-\Delta b$, divided by the 50\,m perturbation, with the median taken over each seed's unrecovered pairs; it is 66\% and 78\% for the two seeds. On the same trajectories, W64-L1 recovers. A separately trained W64-L2 with estimate-perturbation samples (2 seeds, no guardrail, distinct from the five-seed W64-L2 in PolicyKF) still briefly absorbs part of the perturbation: the median is about 10\,m around steps 23--24 and returns within 1\,m by step 52, while 5 of the 95 pairs remain unrecovered; retraining without $b$ recovers all of them.

\begin{figure*}[!t]
\centering
\includegraphics[width=\textwidth]{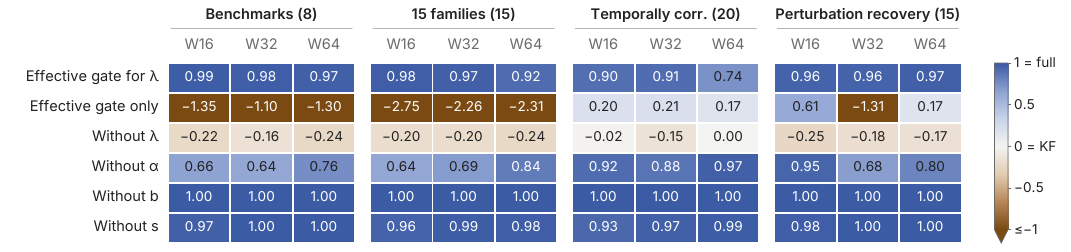}
\caption{Inference-time actuator ablations for the three PolicyKF model sizes show median gain retention $\rho_X$ (Eq.~\eqref{supp:eq-retain}) over the units of each suite (number of units in parentheses). Effective gate for $\lambda$: replaces $\lambda$ with the distilled gate for $\lambda$ while keeping the policy for all other actuators. A value of 1 matches full PolicyKF. Where full PolicyKF beats the nominal KF, values below 0 indicate performance worse than the nominal KF. Color saturates at $-1$. The ratio can be large on units where the full PolicyKF is worse than the nominal KF (F9 and 2--3 perturbation-recovery units in N0).}
\label{supp:fig-actuator}
\end{figure*}

\paragraph{Hidden-state probes}
\label{supp:sec-hidden-probe}
This paragraph supports the probe result in Section~{\mbox  {V-C}2} of the main text. Probes are ridge linear models with intercept, with the regularization chosen on held-out trajectories; they read the concatenated GRU states of frozen models, and no PolicyKF weights are updated. Trajectory identifiers are split into training, model-selection, and test sets shared across the 11 diagnostic situations, and scores are reported on test identifiers. The probed models are W16-L2, W32-L2, W64-L2, W64-L1, W64-L4, and W256-L2 trained without perturbation samples and W64-L4 with estimate-perturbation samples, two seeds each; we separately probe models trained with perturbation samples and models without $b$ at all three sizes using the same code and protocol (Table~\ref{supp:tab-push}). There are two readout targets. The first is the position part of the estimation error $\bm e=\xh^+-\bm x$: its magnitude $\|\bm e\|$ is readable, whereas both components of its direction $\bm e/\|\bm e\|$ give $R^2<0.09$ for every model and situation. The second is the true measurement bias, which is readable after a bias-step event; the ``Bias $R^2$'' column of Table~\ref{supp:tab-push} reports this quantity.

\subsection{Structural and Actuator Ablations}
\label{supp:sec-ablation}
\paragraph{Sensor and actuator structure}
\label{supp:sec-structure}
In Table~{VI} of the main text, the two sensor rows correspond to Section~{\mbox  {V-B}6} and the actuator rows to Section~{\mbox  {V-C}3}. All ablations in Table~\ref{supp:tab-structure} retrain W32-L2 (5 seeds). During evaluation, the full model and the two KalmanNet-input models use the guardrail with $c=100$; the learned-gain model has no $\lambda$ channel and is compared with the full model without the guardrail, which leaves the full model's results unchanged in these evaluations.

``KalmanNet inputs'' normalizes the difference features of each sample by their L2 norm; ``KalmanNet inputs + nominal scaling'' divides the measurement-space difference by $\sigma_R$ and the state-space difference by the effective reference, then compresses both with asinh; the learned-gain model uses an unbounded, zero-initialized gain correction $\bm K=\bm K_{\mathrm{nom}}+\Delta\bm K$, propagates the covariance in Joseph form under the nominal $\bm R_0$, and reports $\Pm^{\mathrm{rep}}=\Pm^+$. All three keep the previous action as an input.

As Table~\ref{supp:tab-structure} shows, ``KalmanNet inputs'' and the learned-gain model are significantly worse than the full model on all 8 scenarios; ``KalmanNet inputs + nominal scaling'' is significantly better on two scenarios and significantly worse on the other six. Its 29 unrecovered runs and the 1 unrecovered run of the full model all follow shocks under the N2 background.

\paragraph{Inference-time actuator ablation}
\label{supp:sec-actuator}
Section~{\mbox  {V-C}3} of the main text reports the effects of removing $\bm\lambda$ or using only the effective gate at inference. Fig.~\ref{supp:fig-actuator} sets each actuator to identity at inference without retraining (three model sizes, five seeds, guardrail on). The entries are the median across units of the gain retention
\begin{equation}
\rho_X=\frac{\mathrm{KF}-X}{\mathrm{KF}-\mathrm{PolicyKF}}
\label{supp:eq-retain}
\end{equation}
where each term is the ARMSE of the unit, first averaged over seeds. The effective gate averages the first-order effective gates of the five models of each width, and the distilled-gate-only variant fixes $\alpha\equiv1$, $b\equiv0$, and $s\equiv1$.

\FloatBarrier
\bibliographystyle{IEEEtranN}
\bibliography{refs}